\documentclass[11pt,letterpaper]{article}
\usepackage{amsmath,amsthm}
\usepackage[textwidth=6in,textheight=8.5in,centering,headheight=14pt]{geometry}
\usepackage[authoryear,round]{natbib}
\usepackage{fancyhdr}
\usepackage[T1]{fontenc}
\usepackage{lmodern}
\usepackage{amssymb}
\usepackage{mathtools,bm}
\usepackage{booktabs,array,tabularx}
\usepackage{longtable}
\usepackage{microtype}
\usepackage{enumitem}
\usepackage{float}
\usepackage{flafter}
\usepackage[ruled]{algorithm}
\usepackage{algpseudocode}
\usepackage{graphicx}
\usepackage{caption}
\usepackage{tikz}
\usetikzlibrary{arrows.meta}
\usepackage[hidelinks]{hyperref}
\usepackage{placeins}
\usepackage[all]{hypcap}
\usepackage[capitalise,nameinlink,noabbrev]{cleveref}
\hypersetup{hidelinks,
  pdftitle={Multiscale Learning Can Reduce Sample Complexity},
  pdfauthor={Amir R. Asadi}}
\setlist{nosep}
\makeatletter
\providecommand*{\toclevel@algorithm}{1}
\providecommand*{\theHALG@line}{}
\renewcommand*{\theHALG@line}{\arabic{algorithm}.\arabic{ALG@line}}
\makeatother
\renewenvironment{abstract}
  {\begin{center}\bfseries Abstract\end{center}\small\noindent\ignorespaces}
  {\par\medskip}
\newenvironment{keywords}
  {\par\small\noindent\textbf{Keywords: }\ignorespaces}
  {\par\medskip}
\newtheorem{theorem}{Theorem}
\newtheorem{lemma}[theorem]{Lemma}
\newtheorem{proposition}[theorem]{Proposition}
\newtheorem{corollary}[theorem]{Corollary}
\theoremstyle{definition}
\newtheorem{definition}[theorem]{Definition}

\newtheorem{remark}[theorem]{Remark}

\newcommand{\E}{\mathbb E}
\newcommand{\Pp}{\mathbb P}
\newcommand{\KL}{D}
\newcommand{\cX}{\mathcal X}

\newcommand{\cL}{\mathcal L}
\newcommand{\1}{\mathbf 1}
\newcommand{\Unif}{\operatorname{Unif}}
\newcommand{\Bern}{\operatorname{Bern}}
\DeclareRobustCommand{\Learn}{\ensuremath{\mathsf{Learner}}}
\DeclareRobustCommand{\LocalLearner}{\ensuremath{\mathsf{LocalLearner}}}
\newcommand{\TV}{\operatorname{TV}}

\title{\bfseries\mbox{Multiscale Learning Can Reduce Sample Complexity}\vspace{0.5em}}
\author{\textbf{Amir R. Asadi}\\[0.4em]
  {\small School of Computer Science}\\
  {\small University of Birmingham}\\[0.3em]
  {\small\href{mailto:a.r.asadi@bham.ac.uk}{\texttt{a.r.asadi@bham.ac.uk}}}}
\date{}

\begin{document}
\maketitle
\thispagestyle{plain}

\begin{abstract}
Multiscale generative models learn from transformed versions of the training
data along a path of intermediate representations, such as different noise
levels in diffusion models or spatial resolutions in multiresolution models.
Can learning along such paths
reduce the sample complexity of generative modeling? We investigate this
question while holding the original training samples and a local learning
algorithm fixed. For binary coordinates arranged on a cycle with an Ising
distribution, the learner uses neighboring triples to estimate an
interaction parameter $\kappa$, which controls the strength of dependence
between neighboring coordinates. We compare
learning only from the original samples followed by Gibbs sampling at
stationarity, multiresolution learning by repeatedly retaining every
other coordinate, and discrete
diffusion through independent coordinate flips. For fixed dimension $N$
and finite $\kappa$, we derive the leading $1/n$ coefficients
of expected KL risk for the Gibbs and multiresolution samplers.
Our analysis shows that multiresolution learning has the smaller
coefficient when dependence between coordinates is sufficiently strong.
As $\kappa\to\infty$, the ratio of Gibbs to
multiresolution coefficients approaches $(N-1)/\log_2 N$, which grows
without bound with $N$. By contrast, we prove that the discrete diffusion path
destroys nearest-neighbor locality. For each fixed positive finite
terminal time and sufficiently strong interaction, the resulting reverse sampler based on learned Ising distributions has nonvanishing KL risk uniformly over training sample size. These results show that
multiscale learning can substantially reduce sample complexity, but the
advantage depends on choosing a path suited to the learning algorithm and
the target distribution's dependence structure, as well as on the strength of that
dependence.
\end{abstract}


\clearpage 
\tableofcontents
\clearpage
\section{Introduction}

Modern generative models often require large training datasets, with
associated costs for storage and processing. Their sample complexity is
therefore an important consideration alongside computational cost and
generation quality. The number of training samples needed to attain a given
generation accuracy depends on the learning algorithm and its model's architecture,
such as a U-Net \citep{ronneberger2015}, as well as the data representations used
for training. Many generative models, including diffusion models, learn
through a sequence of intermediate representations, and have achieved strong empirical performance in generation quality. However, their success in generating accurate samples does not necessarily imply that learning through intermediate representations requires fewer training samples than applying the same learning algorithm directly to the original data, or explain how this requirement depends on the chosen path. In this paper, we study when learning through
intermediate representations can reduce the number of training samples
needed for accurate generation.

\subsection{Motivation}

Generative modeling aims to learn a probability distribution from a finite set of training samples and generate new samples from the learned distribution. Many modern
models approach this task through intermediate representations whose
distributions form a path
\citep{song2021,lipman2022}, as in denoising diffusion models, where
training uses corrupted versions of the original samples at different
noise levels and generation progressively reverses the corruption
\citep{sohldickstein2015,ho2020}. Some models instead learn across spatial resolutions, generating a coarse representation before adding finer detail. Wavelet score-based models, for example, generate fine-scale
wavelet coefficients conditional on coarser representations
\citep{guth2022wavelet}, while \citet{masuki2026} develop
generative models that learn local transformations across successively
coarser representations and generate samples from coarse to fine scales.
We refer to both approaches as \emph{multiscale learning}: the intermediate representations differ in noise level or spatial resolution.

Real-world data often contain structure at several scales:
images combine overall composition, object shapes, and fine textures,
with dependencies within and across resolutions
\citep{guth2022wavelet,kadkhodaie2023}. Multiresolution models explicitly represent these spatial scales, while denoising diffusion models learn to recover structure under different amounts of corruption without necessarily changing spatial resolution. These approaches motivate studying how the choice of intermediate representations affects the dependencies a learning algorithm can capture.

Intermediate distributions also have a computational motivation. In annealed
sampling, beginning with a smoother distribution can help a sampler move
between regions that would be difficult to reach by sampling directly from
the target distribution \citep{songermon2019}. However, when the distributions along the
path must themselves be learned from a \emph{finite} set of training data,
computational benefits do not by themselves establish that fewer training
samples suffice for a given generation accuracy. Intermediate representations
may simplify the learning task at each step, but generation combines models
that each carry estimation error. A statistical advantage therefore depends
on whether these representations help the learning algorithm use the data
effectively enough to offset the errors accumulated during generation.
This tradeoff matters especially when training data are limited or costly
to obtain or store.

\begin{samepage}
To determine whether learning along a path of intermediate distributions
provides a statistical advantage, we must specify what remains fixed in the
comparison.
Any multiscale learning procedure can itself be viewed as an algorithm
acting on the original samples, with the transformations and intermediate
learning steps performed internally. Hence, comparing it against all unrestricted
learners would include the procedure itself among the
alternatives. To isolate the effect of the path, we hold a learning algorithm
and the original training samples fixed, compare applying it only to those samples with applying it along the path, and ask:

\begin{center}
\emph{Can applying the same learning algorithm to transformed versions
of the original samples and combining the learned models during
generation reduce sample complexity?}
\end{center}
\end{samepage}

We show that the answer is yes and use a binary local model to exemplify how the statistical advantage depends on the path, its compatibility with the learning algorithm, and the structure and strength of dependence in the target distribution.

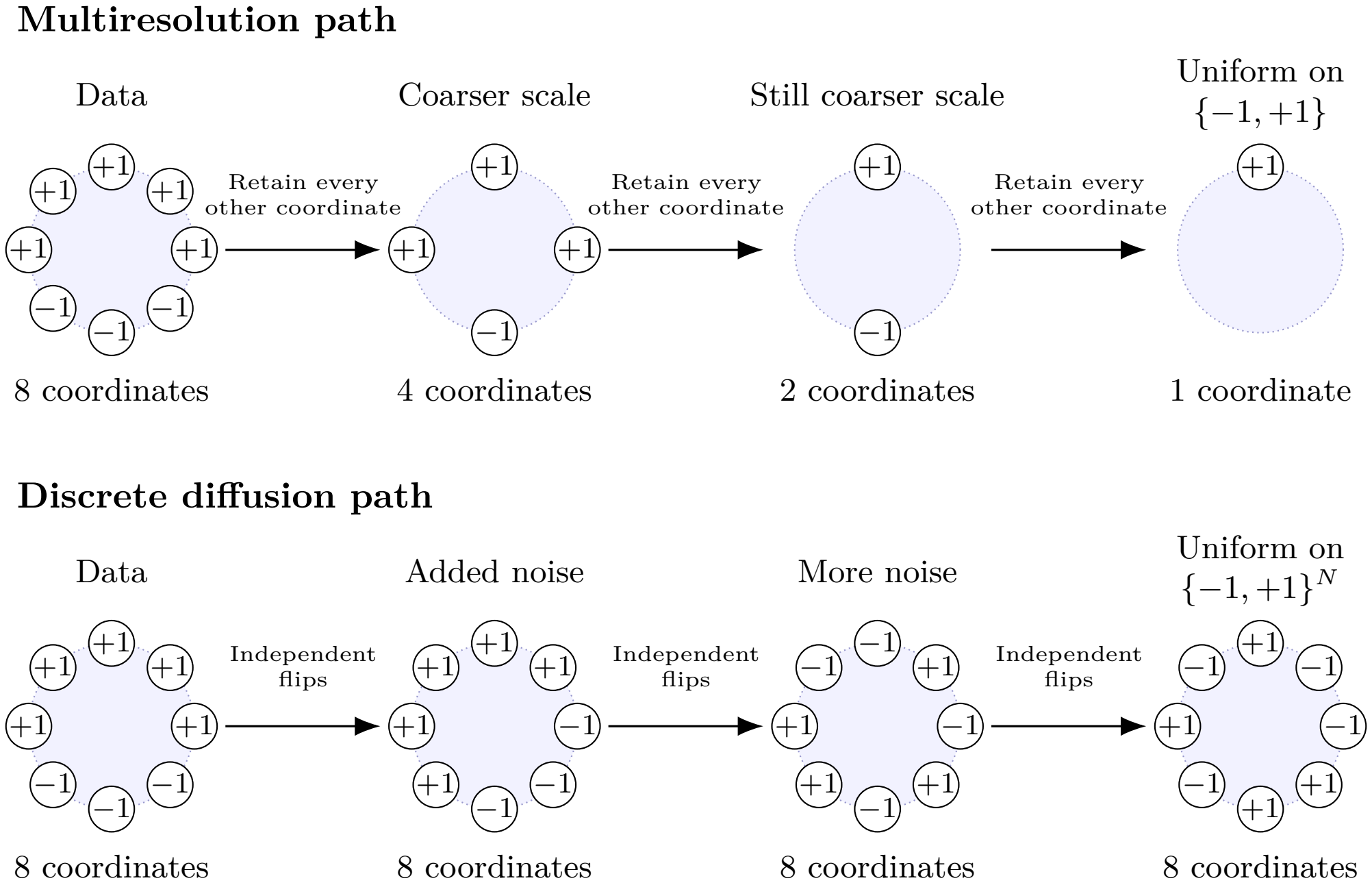
\begin{figure}[!t]
\centering
\begin{tikzpicture}[
  font=\small,
  coord/.style={circle, draw, fill=white,
    minimum size=4.4mm, inner sep=0pt, font=\scriptsize},
  forward/.style={-{Latex[length=2.5mm]}, semithick},
  heading/.style={anchor=west, font=\small\bfseries},
  annotation/.style={align=center, font=\footnotesize},
  arrowlabel/.style={annotation, font=\tiny, text width=2.0cm,
    inner sep=1pt, anchor=south}
]
\newcommand{\completepathconfiguration}[3]{%
  \begin{scope}[shift={(#1,#2)}]
    \draw[densely dotted, draw=blue!35!gray!60, fill=blue!5]
      (0,0) circle (0.8);
    \foreach \j/\s in {#3}{
      \node[coord] at ({90-45*\j}:0.8) {$\s$};
    }
  \end{scope}
}

\node[heading] at (-1.05,2.2) {Multiresolution path};
\node[annotation] at (0,1.5) {Data};
\node[annotation] at (3.7,1.5) {Coarser scale};
\node[annotation] at (7.4,1.5) {Still coarser scale};
\node[annotation] at (11.1,1.5) {Uniform on\\$\{-1,+1\}$};
\completepathconfiguration{0}{0}
  {0/+1,1/+1,2/+1,3/-1,4/-1,5/-1,6/+1,7/+1}
\completepathconfiguration{3.7}{0}
  {0/+1,2/+1,4/-1,6/+1}
\completepathconfiguration{7.4}{0}
  {0/+1,4/-1}
\completepathconfiguration{11.1}{0}
  {0/+1}
\foreach \x in {0,3.7,7.4}{
  \draw[forward] ({\x+1.1},0) -- ({\x+2.6},0);
  \node[arrowlabel] at ({\x+1.85},0.3)
    {Retain every\\other coordinate};
}
\node[annotation] at (0,-1.35) {$8$ coordinates};
\node[annotation] at (3.7,-1.35) {$4$ coordinates};
\node[annotation] at (7.4,-1.35) {$2$ coordinates};
\node[annotation] at (11.1,-1.35) {$1$ coordinate};

\begin{scope}[yshift=-4.6cm]
\node[heading] at (-1.05,2.2) {Discrete diffusion path};
\node[annotation] at (0,1.5) {Data};
\node[annotation] at (3.7,1.5) {Added noise};
\node[annotation] at (7.4,1.5) {More noise};
\node[annotation] at (11.1,1.5)
  {Uniform on\\ $\{-1,+1\}^{N}$};
\completepathconfiguration{0}{0}
  {0/+1,1/+1,2/+1,3/-1,4/-1,5/-1,6/+1,7/+1}
\completepathconfiguration{3.7}{0}
  {0/+1,1/+1,2/-1,3/-1,4/-1,5/+1,6/+1,7/+1}
\completepathconfiguration{7.4}{0}
  {0/-1,1/+1,2/-1,3/+1,4/-1,5/+1,6/+1,7/-1}
\completepathconfiguration{11.1}{0}
  {0/+1,1/-1,2/-1,3/+1,4/+1,5/-1,6/+1,7/-1}
\foreach \x in {0,3.7,7.4}{
  \draw[forward] ({\x+1.1},0) -- ({\x+2.6},0);
  \node[arrowlabel] at ({\x+1.85},0.3) {Independent\\flips};
}
\foreach \x in {0,3.7,7.4,11.1}{
  \node[annotation] at (\x,-1.35) {$8$ coordinates};
}
\end{scope}
\end{tikzpicture}
\caption{Two multiscale paths starting from the same Ising target distribution defined in \cref{sec:threeway}, illustrated on a cycle of length
$N=8$. Both paths simplify the distribution, but in different ways:
the multiresolution path removes coordinates, eventually reaching one
uniformly distributed coordinate, whereas the discrete diffusion path
retains all coordinates and approaches the uniform distribution on
$\{-1,+1\}^N$ as $T\to\infty$.
The multiresolution path preserves locality: a coordinate's two neighbors
contain all the information needed to predict it from the remaining
coordinates. However, we show that for positive interactions, the diffusion path destroys this locality, which is
restored only in the limit of complete randomization
(\cref{sec:isotropic-pop}).
Generation follows these paths in reverse, using the learned models.}
\label{fig:corruption-paths}
\end{figure}

\subsection{Contributions}
\label{sec:contributions}

To investigate when intermediate representations can help, we consider a learning algorithm with restricted capabilities: changing the representation may make dependencies accessible that the algorithm cannot learn effectively from the original samples alone. An algorithm with unrestricted
capabilities could already perform the entire multiscale procedure
internally, whereas a restricted learner may capture different statistical
relationships when applied to different representations. We therefore
fix the learner's capabilities while varying the representations on which
it learns. 

This comparison is made concrete using binary data
arranged on a cycle and a learner that uses each selected coordinate
together with its two neighbors. The restriction to local observations is
motivated by convolutional neural networks, including U-Net architectures,
which apply shared filters to local neighborhoods \citep{ronneberger2015,kamb2025}.
Our learner provides a simple setting in which we can analyze how changing
resolution affects the information available through such neighborhoods.
The binary cycle setting also captures a feature of spatial data: local
interactions can produce strong correlations between distant coordinates. As we will see, the
locality and symmetry assumptions lead to the one-dimensional Ising
family, whose interaction parameter controls the strength of dependence.
The learner estimates this parameter from local triples and returns a
distribution in the same family. To measure how accurately it generates samples, we use the Kullback--Leibler (KL) divergence from the target distribution to the generated distribution, averaged over the training samples and any randomness in the learning procedure. We call this quantity the KL risk.

We apply this common learner along three paths. The static path leaves
the training samples unchanged, while the multiresolution and discrete
diffusion paths introduce intermediate representations. Along the static
path, the learner is trained once on the original samples, and Gibbs
sampling generates configurations from the learned distribution. The multiresolution path applies the same learner at
successive resolutions obtained by retaining every other coordinate, a
transformation called \emph{decimation} that, as we will see, preserves the form of local
dependence. Generation proceeds from coarse to fine, using the learned
models to sample the removed coordinates. The discrete diffusion path applies the same learner to versions of the training samples corrupted by
independent coordinate flips. Generation uses the learned models to
progressively remove noise while retaining the original dimension.
Figure~\ref{fig:corruption-paths} illustrates the multiresolution and
discrete diffusion paths starting from the same data configuration.

Our contributions are a general framework for comparing learning along
different paths and a sample-complexity analysis of the three paths
in the Ising setting.

\begin{enumerate}[label=(\roman*)]

\item
\textit{A framework for comparing paths with a common learner.}
We formulate a framework that holds the learning algorithm and original
training samples fixed while varying the path. At each level, the same
learning algorithm receives the dataset obtained by transforming the
original samples to that level and returns a probability distribution
on the space of those transformed samples. Generation starts from the
learned terminal distribution and uses the models learned along the
path to determine the reverse transitions. The framework includes
static learning as a special case (\cref{sec:framework}).

\item
\textit{Reduced sample complexity through the multiresolution path.}
We compare the static and multiresolution paths using the same local learner and the same
$n$ independent configurations from an Ising cycle of length $N=2^L$, $L\ge2$.
For fixed $N$ and finite interaction strength $\kappa\ge0$, the static path
has KL risk $C_{\mathrm{stat}}(\kappa)/n+o(n^{-1})$, while the multiresolution path has KL risk
$(\log_2 N)/(2n)+o(n^{-1})$, whose leading coefficient is independent of
$\kappa$. We then show that $C_{\mathrm{stat}}(\kappa)$ is a continuous function and is strictly
increasing in $\kappa$, with
\[
C_{\mathrm{stat}}(0)=\frac12<\frac{\log_2N}{2},
\qquad
\lim_{\kappa\to\infty}C_{\mathrm{stat}}(\kappa)
=\frac{N-1}{2}>\frac{\log_2 N}{2}.
\]
Therefore, the multiresolution path has the smaller leading KL risk
coefficient when $\kappa$ is above an interaction threshold $\kappa_N^*$, while the static path has the smaller coefficient below it. Thus, above the interaction threshold, learning at multiple additional
levels reduces sample complexity despite estimating additional parameters.
We further determine how the interaction threshold $\kappa_N^*$ scales
with dimension $N$, showing that $\kappa_N^*\sim\tfrac12\log\log N$.
Hence, maintaining the advantage
as dimension increases requires stronger interactions; however, the
threshold grows only doubly logarithmically in $N$.
Above this threshold, the advantage can be substantial: as $\kappa\to\infty$,
the ratio between the static and multiresolution paths' leading KL risk coefficients
approaches $(N-1)/\log_2 N$, which grows without bound with dimension $N$ (\cref{sec:finite-n}).
Beyond the Ising example, we derive a Fisher information criterion for
lower sample complexity in a class of deterministic hierarchies with scalar-parameter models,
under the assumptions of Section~\ref{sec:abstract-hierarchical-risk}.

\item
\textit{Loss of locality and nonvanishing KL risk under discrete diffusion.}
One of our main results is that, for $\kappa>0$, adding noise along the discrete diffusion path introduces
dependence beyond the two neighbors; this dependence disappears only at
complete randomization.
We use conditional mutual information to quantify the loss of locality
and establish a lower bound at every noise level
(\cref{sec:isotropic-pop}). Then, a separate argument establishes
a positive lower bound on the KL risk of the discrete diffusion sampler. For each fixed finite terminal
time $T$ and sufficiently strong interaction $\kappa$, this bound holds uniformly
over training sample size $n$. Consequently, for sufficiently strong interaction and sufficiently
large training sample size, the discrete diffusion path has higher
KL risk than both the static and multiresolution paths (\cref{sec:isotropic-endpoint}).

\end{enumerate}

Table~\ref{tab:three-procedures} summarizes the Ising risk results.
\begin{table}[h]
\centering
\small
\setlength{\tabcolsep}{4pt}
\renewcommand{\arraystretch}{1.18}
\begin{tabularx}{\linewidth}{@{}
>{\raggedright\arraybackslash}p{0.25\linewidth}
>{\raggedright\arraybackslash}X
>{\raggedright\arraybackslash}p{0.14\linewidth}@{}}
\toprule
Path & KL risk $R(n)$ & Result \\
\midrule
\textbf{Static}\par Train only on original samples
& $\dfrac{C_{\mathrm{stat}}(\kappa)}{n}+o(n^{-1})$
& \Cref{thm:static-risk}\par (Sec.~\ref{sec:gibbs-risk}) \\
\addlinespace[6pt]
\textbf{Multiresolution (multiscale)}\par Retain every other coordinate at each level
& $\dfrac{\log_2 N}{2n}+o(n^{-1})$
\par\smallskip
The multiresolution path has a smaller leading risk coefficient
precisely when $\kappa>\kappa_N^*$. The ratio of the static coefficient $C_{\mathrm{stat}}(\kappa)$
to the multiresolution coefficient $\tfrac12\log_2 N$ approaches
$(N-1)/\log_2 N$ as $\kappa\to\infty$.
& \Cref{thm:dec-risk,cor:static-dec-criterion}\par (Sec.~\ref{sec:decimation-kl-risk}) \\
\addlinespace[6pt]
\textbf{Discrete diffusion (multiscale)}\par Flip coordinates independently
& For each fixed terminal time $T>0$ and sufficiently large $\kappa$,
the learned reverse sampler's KL risk is bounded away from zero uniformly over $n$.
& \Cref{thm:Bpositive}\par (Sec.~\ref{sec:isotropic-endpoint}) \\
\bottomrule
\end{tabularx}
\caption{KL risk comparison for the common local learner in the Ising example.}
\label{tab:three-procedures}
\end{table}

These results suggest the following interpretation:
Although transforming the same training samples does not create additional
information about the target distribution, it can produce representations
from which a restricted learner learns more effectively. Multiscale learning
can therefore reduce sample complexity substantially, but the advantage
depends on choosing a path suited to the learning algorithm and the
target's dependence structure, as well as on the strength of that
dependence.

\FloatBarrier

\subsection{Related Work}
\label{sec:related}

This work relates to research on multiscale generative modeling, local
generative models, and the statistical analysis of multiscale supervised
learning.

\emph{Multiscale generative modeling and renormalization group.}
The renormalization group is a method in statistical physics that describes how distributions change as fine-scale
detail is removed \citep{wilson1983,bauerschmidt2023}.
\citet{masuki2025,masuki2026} use this connection to construct generative
paths through inverse renormalization-group flows and renormalization group
flow matching. Their 2026 work establishes conditions under which local
velocity fields accurately approximate the generative flow. 
Other constructions organize generation across spatial scales through
wavelets and hierarchical conditional distributions.
\citet{guth2022wavelet} introduce wavelet score-based generative modeling,
while \citet{lempereur2024}, \citet{guth2023cslc}, and
\citet{kadkhodaie2023} study hierarchical flows, conditional log-concavity,
and multiscale local image models. \citet{rissanen2023} learn to
reverse heat dissipation, using progressive blurring to remove fine
spatial detail. \citet{hoogeboom2023blurring} show this method is equivalent to
Gaussian diffusion with non-isotropic noise and introduce blurring diffusion
models that combine blurring with additive noise. These works motivate paths that reflect the spatial
structure of the data. Our contribution is a sample-complexity analysis:
we focus on when training across paths reduces the leading KL
risk while holding the learning algorithm and the finite set of original training samples fixed.

\emph{Local generative modeling.}
In our Ising example, the learning algorithm is trained on local triples
and returns a distribution with nearest-neighbor conditional dependence. This connects the analysis to
methods that learn or generate through local image patches, including works by
\cite{wang2023patch} and \cite{ding2024patch}. Several studies also examine why trained
diffusion models exhibit local behavior and how this relates to
generalization. \citet{kamb2025} analyze locality and equivariance
constraints in convolutional diffusion models. \citet{niedoba2025} use
local empirical denoisers to explain the behavior of trained networks,
while \citet{lukoianov2025} show how locality can arise from pixel
correlations in image datasets. Conditional mutual information also provides a
way to assess the information missed by local predictions.
\citet{masuki2026} assume that conditional mutual information decays with
distance, expressing that distant observations provide little additional
information about a latent variable once a local neighborhood is observed.
\citet{hu2025local} use conditional mutual information to establish sufficient conditions for accurate local denoising along diffusion paths. In contrast, in our Ising setting, we derive an explicit \emph{lower bound} on the
conditional mutual information between a coordinate and distant coordinates
given its two neighbors, quantifying the loss of locality along the discrete
diffusion path. We then establish a separate lower bound on the
generated distribution's KL risk, since a positive locality loss alone does not
establish that the final distribution differs from the target.

\emph{Hierarchical supervised learning.}
Related questions about the benefits of 
exploiting hierarchical structure have been studied in supervised learning.
\citet{cornacchia2023curriculum} show that appropriately chosen training
distributions can reduce the computational cost of learning parity functions
with stochastic gradient descent. \citet{cagnetta2024hierarchy} study how
neural networks learn compositional data, relating the emergence of
hierarchical representations to the number of training examples required.
\citet{abbe2021staircase} identify a structural property of functions that
enables hierarchical learning by neural networks. From an information-theoretic
perspective, \citet{asadiabbe2020chaining} derive multilevel generalization
and excess-risk bounds and develop an entropic training procedure.
\citet{asadi2024hierarchical} introduces an entropy-based hierarchical
learning model whose multiscale risk bounds can improve on conventional
uniform-convergence bounds. These two works compare upper bounds on
supervised-learning risks, but a smaller upper bound does not necessarily
imply a smaller actual risk. In contrast, we study generative learning and
compare the actual KL risks under a common learner applied along different
paths. We derive their exact leading coefficients and show that
the multiresolution path has a strictly smaller leading KL risk term than the
static path when the target interaction exceeds the identified threshold.

\subsection{Paper Organization}

The rest of the paper is organized as follows.
In \cref{sec:preliminaries}, we introduce notation and tools from
information theory and statistics, and review Markov random fields. \cref{sec:framework} formulates the comparison across paths for a common learner and the
same original training samples, then specifies the three paths and their
samplers for the Ising example. In \cref{sec:finite-n}, for the Ising example, we identify the interaction threshold above which the multiresolution
path has a smaller leading KL risk coefficient than the static path. We then
give a Fisher information criterion for this advantage in a class of
deterministic hierarchies with scalar-parameter models. \cref{sec:population} examines how
the discrete diffusion path breaks nearest-neighbor locality and proves a nonvanishing
lower bound on the KL risk of the diffusion path. We conclude
in \cref{sec:discussion} by discussing the implications of the results and possible extensions.

\section{Preliminaries}
\label{sec:preliminaries}
In this section, we introduce notation and the information-theoretic
and statistical tools used in our analysis, and review conditional
independence in Markov random fields. We use standard asymptotic notation throughout the paper.

\begingroup
\renewcommand{\arraystretch}{1.15}
\begin{longtable}{@{}>{\raggedright\arraybackslash}p{0.24\linewidth}>{\raggedright\arraybackslash}p{\dimexpr0.76\linewidth-2\tabcolsep\relax}@{}}
\toprule
\textbf{Notation} & \textbf{Meaning} \\
\midrule
\endhead
\bottomrule
\endfoot
$[N]$ & Index set $[N]:=\{1,\ldots,N\}$ for a positive integer $N$. \\
$X_A$, $X_{-i}$
& For a random vector $X=(X_1,\ldots,X_N)$ and $A\subseteq[N]$, $X_A$ is the subvector indexed by $A$, and $X_{-i}:=X_{[N]\setminus\{i\}}$. \\
$\1\{A\}$
& Indicator of an event $A$: one when $A$ occurs and zero otherwise. \\
$\otimes$ & Product of probability measures. \\
$X\leftrightarrow Y\leftrightarrow Z$
& Markov chain: $X$ and $Z$ are conditionally independent given $Y$. \\
$\Bern(p)$ & Bernoulli distribution on $\{0,1\}$ with success probability $p$. \\
$\operatorname{Binomial}(k,p)$
& Binomial distribution: the number of successes in $k$ independent trials, each with success probability $p$. \\
$\Unif(A)$ & Uniform distribution on a finite nonempty set $A$. \\
$\mathcal N(\mu,\sigma^2)$
& Normal (Gaussian) distribution with mean $\mu$ and variance $\sigma^2$. \\
$a_n\sim b_n$
& Asymptotic equivalence: $a_n/b_n\to1$ as $n\to\infty$. \\
$\xrightarrow{d}$, $\xrightarrow{\mathbb P}$
& Convergence in distribution and convergence in probability, respectively. \\
$x\downarrow a$, $x\uparrow a$
& Limits as $x$ approaches $a$ from above and below, respectively, for $x,a\in\mathbb R$. \\
$a_+$ & Positive part: $a_+:=\max\{a,0\}$. \\
$\cosh x$, $\tanh x$
& Hyperbolic functions: $\cosh x:=(e^x+e^{-x})/2$ and $\tanh x:=(e^x-e^{-x})/(e^x+e^{-x})$. \\
\end{longtable}
\addtocounter{table}{-1}
\endgroup

For a discrete distribution $P$, we write $P(x):=P(\{x\})$.
If $P$ is continuous and admits a density, we also use $P(x)$ for that density when
the meaning is clear.
We omit expectation subscripts when the distribution is evident.

A \emph{Markov kernel} $K(\cdot|x)$ specifies a probability distribution
over output states for each input state $x$. For a probability
distribution $P$ and a Markov kernel $K$, $PK$ denotes
the resulting output distribution; on finite state spaces,
$(PK)(y)=\sum_x P(x)K(y| x)$.

\subsection{Information-Theoretic Tools}
\label{sec:information-tools}

We use KL divergence to measure generation accuracy, conditional mutual
information to quantify conditional dependence, and Fisher information to
analyze estimation and its effect on KL risk. Unless a base is indicated, logarithms are natural, and all information
measures are in nats.

\subsubsection*{KL Divergence and Mutual Information}

 For discrete probability distributions $P$ and $Q$ defined on a set $A$, the
\emph{KL divergence}, also called relative entropy, is
\[
\KL(P\,\|\,Q)
:=
\sum_{x\in A} P(x)\log\frac{P(x)}{Q(x)}.
\]
We use the standard information-theoretic conventions that a summand with $P(x)=0$ is zero,
including when $Q(x)=0$, and that a summand with $P(x)>0$ and $Q(x)=0$
is $+\infty$. For general probability measures,
$\KL(P\,\|\,Q):=\int\log\!\left(\frac{\mathrm{d}P}{\mathrm{d}Q}\right)\,\mathrm{d}P$
when $P$ is absolutely continuous with respect to $Q$, where
$\mathrm{d}P/\mathrm{d}Q$ is the Radon--Nikodym derivative, and
$\KL(P\,\|\,Q):=\infty$ otherwise.
Absolute continuity means that, for every measurable set $A$,
$Q(A)=0$ implies $P(A)=0$.

For $p,q\in[0,1]$, the \emph{binary KL divergence} is defined as
\[
d(p\,\|\,q):=\KL(\Bern(p)\,\|\,\Bern(q))=p\log\frac{p}{q}+(1-p)\log\frac{1-p}{1-q},
\]
with the same conventions for zero probabilities as above. 

For conditional distributions $P_{Y|X}$ and $Q_{Y|X}$ on the same output space,
and the distribution $P_X$ of the conditioning random variable $X$, we define the
\emph{conditional KL divergence} (conditional relative entropy) by
\begin{equation*}
\KL(P_{Y|X}\,\|\,Q_{Y|X}| P_X)
:=\E_{x\sim P_X}\!\left[
\KL(P_{Y|X=x}\,\|\,Q_{Y|X=x})
\right].
\end{equation*}
Thus the distribution after the final conditioning bar specifies how the
pointwise divergences are averaged. For Markov kernels $K=P_{Y|X}$ and
$\widetilde K=Q_{Y|X}$, we also write this quantity as
$\KL(K\,\|\,\widetilde K| P_X)$.

The \emph{total variation distance} is defined as $\TV(P,Q):=\sup_A|P(A)-Q(A)|$, where
the supremum is over measurable sets. For discrete distributions defined on a set $A$, total variation
equals $\TV(P,Q)=\frac12\sum_{x\in A}|P(x)-Q(x)|$. We use the following
standard inequality in our analysis; see \citet[Theorem~7.10]{polyanskiywu2025} for a proof.

\begin{lemma}[Pinsker's Inequality]
\label[lemma]{lem:pinsker}
For probability distributions $P$ and $Q$ on the same measurable space,
\[
\KL(P\,\|\,Q)\ge 2\TV(P,Q)^2.
\]
\end{lemma}

The KL chain rule compares two joint distributions of random variables
$X$ and $Y$ by first comparing the distributions of $X$, then the
conditional distributions of $Y$ given $X$.
For a statement and proof, see
\citet[Theorem~2.15]{polyanskiywu2025}.

\begin{lemma}[KL Chain Rule]
\label[lemma]{lem:reverse-kl-chain}
Let $P_{XY}$ and $Q_{XY}$ be two joint distributions of finite-valued random
variables $X$ and $Y$, with respective marginals $P_X$ and $Q_X$. Then
\[
\KL(P_{XY}\,\|\,Q_{XY})
=\KL(P_X\,\|\,Q_X)
 +\KL(P_{Y|X}\,\|\,Q_{Y|X}|P_X).
\]
In particular, if $Y$ is the same deterministic function of $X$ under
both distributions, then $\KL(P_{XY}\,\|\,Q_{XY})=\KL(P_X\,\|\,Q_X)$.
\end{lemma}

Let $P$ and $Q$ be joint distributions under which
\[
X^{(L)}\leftrightarrow X^{(L-1)}
\leftrightarrow\cdots\leftrightarrow X^{(0)}
\]
is a Markov chain of finite-valued random variables.
Let $K_\ell$ and $\widetilde K_\ell$ denote the conditional
distributions of $X^{(\ell)}$ given $X^{(\ell+1)}$ under
$P$ and $Q$, respectively, and let $P_\ell$ and $Q_\ell$
denote their respective marginals at level $\ell$.
Repeated application of the KL chain rule gives
\begin{equation}
\KL(P\,\|\,Q)
=\KL(P_L\,\|\,Q_L)+\sum_{\ell=0}^{L-1}
\KL\bigl(K_\ell\,\|\,\widetilde K_\ell| P_{\ell+1}\bigr).
\label{eq:sequence-kl-chain}
\end{equation}
If $(X^{(1)},\ldots,X^{(L)})$ is the same deterministic function of
$X^{(0)}$ under $P$ and $Q$, the deterministic case of the lemma applies
with $X=X^{(0)}$ and $Y=(X^{(1)},\ldots,X^{(L)})$.
Hence $\KL(P\,\|\,Q)=\KL(P_0\,\|\,Q_0)$.

Let $X$, $Y$, and $Z$ be random variables. \emph{Mutual information} is defined by
$I(X;Y):=\KL(P_{XY}\,\|\,P_X\otimes P_Y)$ and measures the dependence between $X$ and $Y$.
\emph{Conditional mutual information} measures the dependence between $X$ and
$Y$ remaining after conditioning on $Z$ and is defined by
\[
I(X;Y|Z)
:=\KL\left(
P_{XY|Z}
\,\middle\|\,
P_{X|Z}\otimes P_{Y|Z}
\middle|P_Z
\right).
\]
We have $I(X;Y|Z)=0$ if and only if $X$ and $Y$ are conditionally
independent given $Z$, equivalently, $X\leftrightarrow Z\leftrightarrow Y$ is a Markov chain.

\subsubsection*{Fisher Information}

Fisher information describes both the accuracy with which a parameter
can be estimated and the local sensitivity of a distribution to changes
in that parameter. Its connection to KL divergence allows us to relate parameter
estimation error to KL risk in our analysis; see
\citet{kullback1959} for a classical reference.

Let $\{P_t:t\in\Theta\}$ be a family of distributions on a finite set
$\mathcal X$, where the parameter set $\Theta\subseteq\mathbb R$ is open.
Fix $\theta\in\Theta$, and suppose
that $P_t(x)$ is positive and twice continuously differentiable in $t$
near $\theta$ for every $x\in\mathcal X$. For $X\sim P_\theta$, the \emph{Fisher information} in $X$ about $\theta$ is defined by
\begin{equation}
J_X(\theta):=\E_{X\sim P_\theta}\left[
\left(\left.\frac{\partial}{\partial t}
\log P_t(X)\right|_{t=\theta}\right)^2\right].
\label{eq:local-fisher}
\end{equation}

Consider a joint family $P_{X,Y;t}$ satisfying the same positivity and
smoothness assumptions. Here the subscripts identify the random variables,
and the parameter appears after the semicolon.
For each $x$ with $P_{X;\theta}(x)>0$, the Fisher
information of the conditional distribution of $Y$ given $X=x$ is
\[
J_{Y|X=x}(\theta)
:=\E_{Y\sim P_{Y|X=x;\theta}}\!\left[
  \left(\left.\frac{\partial}{\partial t}
  \log P_{Y|X=x;t}(Y)\right|_{t=\theta}\right)^2
\right].
\]
Averaging over $X\sim P_{X;\theta}$ gives the \emph{conditional Fisher
information},
\[
J_{Y|X}(\theta)
:=\E_{x\sim P_{X;\theta}}\!\left[J_{Y|X=x}(\theta)\right]
=\sum_x P_{X;\theta}(x)\,J_{Y|X=x}(\theta).
\]
If the joint family factorizes as $P_{X,Y;t}=P_{X;t}\otimes P_{Y;t}$,
then $J_{Y|X}(\theta)=J_Y(\theta)$.

The Fisher information in $(X,Y)$ decomposes into the information
in $X$ and the conditional information in $Y$ given $X$.
This identity is called the Fisher information chain rule
\citep[Lemma~1]{zamir1998}.

\begin{lemma}[Fisher Information Chain Rule]
\label[lemma]{lem:fisher-chain}
Let $P_{X,Y;t}$ be a joint family satisfying the positivity and smoothness
assumptions above. Then
\begin{equation}
J_{X,Y}(\theta)=J_X(\theta)+J_{Y|X}(\theta).
\label{eq:fisher-chain}
\end{equation}
\end{lemma}

Consider a differentiable change of parameter $u=g(t)$, with
$P_t=Q_{g(t)}$. Let $J_P$ and $J_Q$ denote Fisher information
about $t$ and $u$ in the respective parameterizations. Applying the chain rule for derivatives
to the logarithm in \eqref{eq:local-fisher} gives
\begin{equation}
J_P(\theta)=[g'(\theta)]^2 J_Q(g(\theta)).
\label{eq:fisher-reparameterization}
\end{equation}
For further discussion of Fisher information under
reparameterization, see \citet[Section~2.6.2]{polyanskiywu2025}.

Part~(a) of the following lemma is the standard quadratic expansion of KL
divergence; we omit its proof and refer to
\citet[Section~2.6.2, Eq.~(2.34)]{polyanskiywu2025}.
Part~(b) follows by averaging the conditional expansions, as shown below.

\begin{lemma}[Quadratic KL Expansion]
\label[lemma]{lem:local-kl-fisher}
\leavevmode
\begin{enumerate}[label=(\alph*),leftmargin=*]
\item Let $X\sim P_\theta$. Under the positivity and smoothness assumptions
stated before \eqref{eq:local-fisher}, as $t\to\theta$, we have
\begin{equation}
\KL(P_\theta\,\|\,P_t)
=\frac12 J_X(\theta)(t-\theta)^2+o((t-\theta)^2).
\label{eq:local-kl-fisher}
\end{equation}
\item Let $P_{X,Y;t}(x,y):=P_X(x)P_{Y|X;t}(y|x)$, where $X$ and $Y$ are
finite-valued random variables and $P_X$ is a probability distribution
that does not depend on $t$. Suppose the assumptions of part~(a)
hold for $P_{Y|X;t}(\cdot|x)$ on a fixed support for each $x$ with $P_X(x)>0$.
As $t\to\theta$, we have
\begin{equation}
\KL(P_{Y|X;\theta}\,\|\,P_{Y|X;t}|P_X)
=\frac12 J_{Y|X}(\theta)(t-\theta)^2+o((t-\theta)^2).
\label{eq:conditional-local-kl-fisher}
\end{equation}
\end{enumerate}
\end{lemma}
\begin{proof}[Proof of part~(b)]
For each $x$ with $P_X(x)>0$, part~(a) applies to $P_{Y|X;t}(\cdot|x)$.
By the definition of conditional KL divergence, writing the expectation
as a sum gives \[\KL(P_{Y|X;\theta}\,\|\,P_{Y|X;t}|P_X)
=\sum_{x:P_X(x)>0}P_X(x)\,\KL(P_{Y|X;\theta}(\cdot|x)\,\|\,P_{Y|X;t}(\cdot|x)).\]
Averaging the quadratic coefficients therefore gives
$\tfrac12\sum_x P_X(x)J_{Y|X=x}(\theta)=\tfrac12J_{Y|X}(\theta)$,
by the definition of conditional Fisher information. The sum has finitely
many terms; therefore its remainder is $o((t-\theta)^2)$, proving
\eqref{eq:conditional-local-kl-fisher}.
\end{proof}

\subsection{Statistical Tools}
\label{sec:statistical-tools}

Our estimation arguments in the forthcoming analysis first show that suitably normalized estimation
errors converge in distribution to a normal random variable, then
establish convergence of their moments. We collect three standard
statistical results used in these steps.

Slutsky's theorem allows us to determine the limiting distribution of a
ratio when its denominator converges in probability to a nonzero constant
\citep[Lemma~2.8]{vandervaart1998}.

\begin{lemma}[Slutsky]
\label[lemma]{lem:slutsky}
Let $A_n$, $A$, and $B_n$ be real-valued random variables, with
$B_n\ne0$ almost surely. If $A_n\xrightarrow{d}A$ and $B_n\to b$
in probability for a constant $b\ne0$, then
\[
\frac{A_n}{B_n}\xrightarrow{d}\frac{A}{b}.
\]
\end{lemma}
Note that independence between $A_n$ and $B_n$ is not required.

The delta method transfers asymptotic normality from an estimator to a
differentiable function of that estimator
\citep[Chapter~3]{vandervaart1998}.

\begin{lemma}[Delta Method]
\label[lemma]{lem:delta-method}
Let $\widehat u_n$ take values in an open interval $D\subseteq\mathbb R$,
and let $u\in D$. Suppose that
$\sqrt n(\widehat u_n-u)\xrightarrow{d}\mathcal N(0,\sigma^2)$.
If $g:D\to\mathbb R$ is differentiable at $u$, then
\[
\sqrt n\bigl(g(\widehat u_n)-g(u)\bigr)
\xrightarrow{d}\mathcal N\!\left(0,[g'(u)]^2\sigma^2\right).
\]
\end{lemma}

Convergence in distribution alone does not imply convergence of moments.
The following result gives a sufficient condition: a uniform bound on a
higher absolute moment ensures convergence of lower absolute moments
\citep[Example~2.21]{vandervaart1998}.

\begin{lemma}[Convergence of Moments]
\label[lemma]{lem:moment-convergence}
Let $Z_n$ and $Z$ be real-valued random variables such that
$Z_n\xrightarrow{d}Z$ as $n\to\infty$.
If $\sup_n\E|Z_n|^a<\infty$ for some $a>0$, then
\[
\E|Z_n|^q\rightarrow\E|Z|^q<\infty
\qquad\text{for every }0<q<a.
\]
\end{lemma}

\subsection{Markov Random Fields and Locality}
\label{sec:locality-mrf}

Markov random fields describe local conditional dependence through a
graph. For each random variable, conditioning on its neighbors makes it
independent of the remaining random variables.

Let $G=(V,E)$ be a finite undirected graph with vertex set $V$ and edge set
$E$. Assume that each vertex $i$ represents a random variable $X_i$, and $\partial_G i$
denotes the set of neighbors of $i$.

A random vector $X=(X_i)_{i\in V}$ is a \emph{Markov random field} with respect
to $G$ if, given its neighbors, each $X_i$ is conditionally independent
of all remaining random variables. This is called the \emph{local Markov property}.
Equivalently, using conditional mutual information, we have $I\bigl(X_i;X_{V\setminus(\{i\}\cup\partial_G i)}|X_{\partial_G i}\bigr)=0$
for every $i\in V$.

A \emph{clique} is a set of vertices in which every pair of distinct vertices
is connected by an edge. A clique is \emph{maximal} if it is not contained in
a larger clique. Let $\mathcal C(G)$ denote the collection of maximal
cliques of $G$. For strictly positive distributions, meaning that every
configuration of $X$ has positive probability, \citet{hammersleyclifford1971}
established the equivalence between the local Markov property and
factorization over the maximal cliques.

\begin{theorem}[Hammersley--Clifford]
\label{thm:hammersley-clifford}
Let $P$ be the joint distribution of $X=(X_i)_{i\in V}$ on a finite
product space, with $P(x)>0$ for every configuration $x$. Then $X$
satisfies the local Markov property with respect to $G$ if and only if
$P$ factorizes over the maximal cliques as
\[
P(x)=\frac{1}{Z}\prod_{C\in\mathcal C(G)}\psi_C(x_C),
\]
where each positive function $\psi_C$, called a clique potential,
depends only on the coordinates indexed by $C$, and $Z>0$ is the
normalizing constant.
\end{theorem}

In our Ising example, the graph is a cycle with at least four vertices ($N\geq 4$); thus its maximal cliques are exactly its edges. The theorem therefore expresses
any strictly positive joint distribution satisfying the nearest-neighbor
Markov property as a product of edge potentials, up to normalization.
This factorization provides the starting point for our derivation of the
Ising family in \cref{sec:threeway}.

\section{Problem Formulation: A Common Learner across Paths}
\label{sec:framework}

To isolate the effect of the path on sample complexity, we compare different
paths using the same learning algorithm and original training samples.
An unrestricted static learner could reproduce an entire path-based procedure
internally. The best unrestricted static learner therefore cannot be
outperformed by a path-based procedure, making such a comparison
uninformative about the benefit of introducing a path.

This comparison is particularly informative when the learning algorithm has restricted capacity, for example through a local model class or training on local examples. Transforming
the data can then expose structure that the same learner cannot use as
effectively at the original scale. Our framework specifies how we train the
common learner along each path and use the learned distributions for generation,
including static learning as a special case.

We present the general framework in \cref{sec:building-block} and specify
the static, multiresolution, and discrete diffusion paths for the Ising
example in \cref{sec:threeway}.

\subsection{General Framework}
\label{sec:building-block}

Let $\cX_0$ denote the space of possible original training samples, and let $P_0$
be the target distribution on $\cX_0$. The training dataset
$S_n=(X_0^{[1]},\ldots,X_0^{[n]})$ consists of $n$ independent samples
from $P_0$, where the superscript $[j]$ identifies the $j$th training sample.
The goal of generative modeling is to use $S_n$ to learn a
procedure for generating new samples whose distribution is close to $P_0$.

\subsubsection*{Paths}
A path transforms an original sample of $P_0$ through a sequence of
representations. For a path with $T$ steps, let $\cX_t$ denote
the space of representations at level $t$, with $\cX_0$ the
original sample space. These spaces may be discrete or continuous
and do not necessarily have the same dimension.
A finite-step \emph{path} is the collection of these spaces and known
Markov kernels (channels) $Q_t$ from $\cX_t$ to $\cX_{t+1}$, for
$t=0,\ldots,T-1$.
Let $X_t$ denote the random representation at level $t$.
Starting from $X_0\sim P_0$, each step samples $X_{t+1}$ from
$Q_t(\cdot|X_t)$. A deterministic transformation is the special case in
which $Q_t$ assigns probability one to a single output for each input.
Let $P_t$ denote the distribution of $X_t$. The forward transformations
give the Markov chain
\[
X_0\xrightarrow{Q_0}X_1\xrightarrow{Q_1}\cdots
\xrightarrow{Q_{T-1}}X_T,\qquad X_t\sim P_t.
\]
Thus $P_{t+1}=P_tQ_t$. We call a path \emph{static} when all its
forward channels are identity channels; therefore the training samples
remain at the original scale. We call it \emph{dynamic} when at least
one forward channel transforms the samples, for example by reducing spatial resolution or adding noise.

Given the target distribution $P_0$, the path also determines the conditional
distributions needed to reverse its transformations. We index each reverse
step by its forward input level $t$. Together, $P_t$ and $Q_t$
determine the joint distribution of $X_t$ and $X_{t+1}$. Under this joint
distribution, the conditional distribution of $X_t$ given $X_{t+1}=y$
is the \emph{Bayes reverse channel} $K_t^*(\cdot|y)$.\footnote{We assume
the state spaces are standard Borel, as are finite and Euclidean spaces.
This ensures the existence of the conditional distributions
$K_t^*(\cdot|y)$ used to define the Bayes reverse channels.}
Starting with $X_T\sim P_T$
and sampling successively from these conditional distributions for
$t=T-1,\ldots,0$ produces a sample from $P_0$.
When the forward marginals and kernels admit mass functions or densities,
Bayes' rule gives
\begin{equation}
K_t^*(x| y)
=\frac{P_t(x)Q_t(y| x)}{P_{t+1}(y)},
\qquad P_{t+1}(y)>0.
\label{eq:exactreversekernel}
\end{equation}

\subsubsection*{Learning and Generation along a Path}
The exact reverse channels depend on the unknown distributions $P_t$ along the
path. In the path-based approach for generative modeling, we approximate
these reverse channels by learning the distributions along the path
from transformed versions of the original training samples.

For each original training sample $X_0^{[j]}$, we obtain a representation
$X_t^{[j]}$ at each level $t$ by applying the forward transformations successively
or by sampling directly from the conditional distribution of $X_t$ given
$X_0=X_0^{[j]}$. Collecting the level-$t$ representations of all $n$ samples
gives the dataset
\[
S_{n,t}:=(X_t^{[1]},\ldots,X_t^{[n]}),
\]
with $S_{n,0}:=S_n$. If the transformations are randomized, they use
independent randomness across original samples. The datasets at all levels
derive from the same $n$ original samples.

In our framework, we fix a learning algorithm $\Learn$ that takes a dataset
and returns a probability distribution on the space of its training samples.
We assume that $\Learn$ is defined on all state spaces $\mathcal{X}_t$ encountered along the
path. The input dimension of $\Learn$ may change, but the method for learning a
distribution from the samples remains the same. For example, the local learner
introduced in the next subsection applies the same parameter-estimation formula
to neighboring triples centered at even-indexed coordinates, regardless of the
number of coordinates in each configuration.

We train on the initial dataset $S_n$ and apply $\Learn$ separately
to each subsequent dataset when it differs from the preceding one.
If a step leaves the dataset unchanged, we reuse the previous
learned distribution rather than call $\Learn$ again. This
\emph{model-reuse convention} also applies when $\Learn$ is
randomized: reusing the model retains the same realization of
its output.

Let $\widehat P^{\mathrm{learn}}_t$ denote the learned distribution
at level $t$. When training is required at level $t$ based on the model reuse convention, we set
\[
\widehat P^{\mathrm{learn}}_t:=\Learn(S_{n,t});
\]
otherwise, we set
$\widehat P^{\mathrm{learn}}_t:=\widehat P^{\mathrm{learn}}_{t-1}$.
The learned distributions can be dependent because the datasets $S_{n,t}$ are
derived from the same original samples $S_n$.

To reverse $Q_t$, we substitute the learned distribution of its input
for $P_t$ in \eqref{eq:exactreversekernel}. The sampling kernel
$\widehat K_t(\cdot|y)$ is the conditional distribution of $X_t$ given
$X_{t+1}=y$ under this joint model. In probability mass or density notation,
for each $y$ with $(\widehat P^{\mathrm{learn}}_tQ_t)(y)>0$,
\begin{equation}
\widehat K_t(x|y)
\propto \widehat P^{\mathrm{learn}}_t(x)Q_t(y|x),
\label{eq:learned-reverse-kernel}
\end{equation}
where proportionality is with respect to $x$.

Let $\widehat P_T:=\widehat P^{\mathrm{learn}}_T$ denote the model learned
at the terminal level. Generation starts with a sample
$\widehat X_T\sim\widehat P_T$, then uses the learned reverse channels
to sample the preceding states,
\[
\widehat X_t\sim\widehat K_t(\cdot|\widehat X_{t+1}),
\qquad t=T-1,\ldots,0.
\]
At each step, the input to $\widehat K_t$ is the generated representation
$\widehat X_{t+1}$. Conditional on training, we assume that the distribution of
$\widehat X_{t+1}$ is absolutely continuous with respect to
$\widehat P^{\mathrm{learn}}_tQ_t$, the distribution obtained by
applying $Q_t$ to a sample from $\widehat P^{\mathrm{learn}}_t$.
Thus the generated input to the reverse channel avoids sets
of probability zero under this learned forward output distribution.
We denote the distribution of the final sample
$\widehat X_0$, conditional on the learned distributions, by
$\widehat P$.

The model $\widehat P_0^{\mathrm{learn}}$ is learned directly from the
original samples, whereas $\widehat P$ is obtained by starting from the
learned terminal distribution and applying the learned reverse channels.
Because the models are learned separately at different levels,
applying $Q_t$ to the model at level $t$ does not necessarily give the
model learned at level $t+1$; that is,
$\widehat P_t^{\mathrm{learn}}Q_t$ does not necessarily equal
$\widehat P_{t+1}^{\mathrm{learn}}$.
Consequently, the resulting generated distribution $\widehat P$
does not necessarily equal $\widehat P_0^{\mathrm{learn}}$.

\subsubsection*{The Static Path: Identity Transformations}
The static path consists of identity channels. By the model-reuse
convention, additional identity steps leave both the learned model
and the generated distribution unchanged. It therefore suffices to
take $T=1$ and let $Q_0$ be the identity channel.
Then $X_1=X_0$, and the training dataset at both
levels is $S_n$.
By the model-reuse convention above, a single call to the learner
supplies the model for both levels,
\[
\widehat P^{\mathrm{learn}}_0:=\Learn(S_n).
\]
The learned terminal distribution is
$\widehat P_1=\widehat P^{\mathrm{learn}}_1=\widehat P^{\mathrm{learn}}_0$,
and the reverse channel of the identity returns its input with probability
one. A sample from the learned terminal model is therefore already the output.
When direct sampling from $\widehat P_1$ is difficult, we can use a Markov
chain Monte Carlo (MCMC) algorithm whose stationary distribution is
$\widehat P_1$. Under exact sampling, or when the MCMC chain is stationary, the generated
distribution is
\[
\widehat P=\widehat P^{\mathrm{learn}}_0.
\]
In the Ising example below, we use Gibbs sampling, which updates one
coordinate at a time from its conditional distribution under the learned model.

\subsubsection*{Continuous-Time Paths}
The finite-step reverse-channel generation procedure that we presented also has a continuous-time
counterpart for Markov chains on finite state spaces. Such a chain
changes state through jumps. We obtain its reverse jump rates by
applying Bayes' rule over a short interval and letting the interval
length tend to zero. For background on continuous-time Markov chains,
including jump rates and holding times, see \citet[Chapters~2--3]{norris1997}.
The time-reversal formula used here also appears in
\citet[Proposition~1]{campbell2022} in the context of discrete diffusion models.

Consider such a continuous-time Markov chain
with terminal time $T>0$, and let $P_s$ denote its distribution
at time $s\in[0,T]$. The \emph{transition probability}
$\Pp(X_{s+h}=y|X_s=x)$ gives the probability of being in state
$y$ at time $s+h$, conditional on being in state $x$ at time $s$.
For distinct states, the jump rate describes how this probability
behaves over a short time interval. The \emph{forward jump rate}
$a_s(x,y)$ from $x$ to $y$ is defined by
\[
\Pp(X_{s+h}=y|X_s=x)=h\,a_s(x,y)+o(h),
\qquad x\ne y,\quad h\downarrow0.
\]
Our continuous-time path specifies the rates $a_s(x,y)$,
similar to a finite-step path that specifies the Markov kernels $Q_t$.
For $P_s(y)>0$, $x\ne y$, and $0<h<s\le T$, Bayes' rule
\eqref{eq:exactreversekernel} expresses the probability of the preceding
state as
\[
\Pp(X_{s-h}=x|X_s=y)
=\frac{P_{s-h}(x)\,\Pp(X_s=y|X_{s-h}=x)}{P_s(y)}.
\]
If the forward jump rates are continuous in time, then the probability of moving from $x$ to $y$ over $[s-h,s]$
satisfies
$\Pp(X_s=y|X_{s-h}=x)=h\,a_s(x,y)+o(h)$ as $h\downarrow0$.
Since $P_{s-h}(x)\to P_s(x)$, dividing the Bayes formula above
by $h$ and taking the limit gives the \emph{reverse jump rate}
\begin{equation}
\begin{aligned}
r_s^*(y,x)
:=\lim_{h\downarrow0}
\frac{\Pp(X_{s-h}=x|X_s=y)}{h}=a_s(x,y)\frac{P_s(x)}{P_s(y)}.
\end{aligned}
\label{eq:bayes-reverse-rate}
\end{equation}

Let $S_{n,s}:=(X_s^{[1]},\ldots,X_s^{[n]})$ denote the dataset obtained by
running the original samples independently along the forward chain to time
$s$, with $S_{n,0}=S_n$. We train at $s=0$ and update the learned model
whenever the transformed training dataset changes, following the model-reuse
convention above. Let $\widehat P_s^{\mathrm{learn}}$ denote the model in
use at time $s$, learned from $S_{n,s}$. Substituting this model for the
marginal $P_s$ in \eqref{eq:bayes-reverse-rate} gives the
\emph{learned reverse jump rate}
\begin{equation}
\widehat r_s(y,x):=a_s(x,y)
\frac{\widehat P^{\mathrm{learn}}_s(x)}{\widehat P^{\mathrm{learn}}_s(y)},
\qquad x\ne y,\quad \widehat P^{\mathrm{learn}}_s(y)>0.
\label{eq:learned-reverse-rate}
\end{equation}
Starting from the learned terminal distribution $\widehat P_T=\widehat P^{\mathrm{learn}}_T$, generation follows these learned rates as $s$ decreases
from the terminal time $T$ to zero.

\begin{remark}
\label[remark]{rem:discrete-score-interpretation}
In discrete diffusion models, the probability ratios $P_s(x)/P_s(y)$ between
states connected by a possible jump play the role of a
\emph{discrete score}: together with the known forward jump rates, they determine
the reverse jump rates. \citet{lou2024} learn these ratios directly, whereas
\citet[Section~3.1]{campbell2022} construct reverse rates from a learned
conditional distribution of the original state given the noisy state.

Our framework applies $\Learn$ to the transformed data to learn a model for
the distribution at time $s$, and computes the ratios from the resulting
model $\widehat P_s^{\mathrm{learn}}$. The model class of $\Learn$ therefore
restricts the discrete scores to probability ratios derived from a single
distribution on the full configuration space. A related construction
appears in diffusion recovery likelihood: \citet{gao2021recovery} learn
energy-based models at successive noise levels through the conditional
likelihood of less noisy states given noisier ones. Here we leave the
learning algorithm unspecified and study the effect of applying a common
algorithm along different paths.
\end{remark}

\Cref{tab:scheme-comparison} summarizes learning and generation on the
static path and on dynamic paths in discrete or continuous time in this framework.

\begin{table}[h]
\centering
\small
\setlength{\tabcolsep}{4pt}
\renewcommand{\arraystretch}{1.18}
\begin{tabularx}{\linewidth}{@{}l
>{\raggedright\arraybackslash}p{0.18\linewidth}
*{2}{>{\raggedright\arraybackslash}X}@{}}
\toprule
& Static path & Finite-step path (dynamic) & Continuous-time path (dynamic) \\
\midrule
Learning
& Apply $\Learn$ once to $S_n$.
& Apply $\Learn$ to $S_{n,0}=S_n$, then whenever the transformed
dataset changes; otherwise reuse the previous model. $T$ steps give $T+1$ levels.
& Apply $\Learn$ at $s=0$, then whenever the transformed dataset
$S_{n,s}$ changes; reuse the model between changes. Here $T$ is the terminal time. \\
\addlinespace
Generation
& Sample from the learned model $\widehat P^{\mathrm{learn}}_0$.
& Start from $\widehat P_T$ and apply the learned reverse channels
$\widehat K_{T-1},\ldots,\widehat K_0$.
& Start from $\widehat P_T$ and run the chain backward to time zero
using the learned jump rates $\widehat r_s$. \\
\bottomrule
\end{tabularx}
\caption{Learning and generation on different paths with a common learner and the same original dataset.}
\label{tab:scheme-comparison}
\end{table}

For each path in \cref{tab:scheme-comparison}, let $\widehat P$
denote the generated distribution conditional on training.
We measure the discrepancy from the target to the generated
distribution using KL divergence, as in theoretical analyses
of diffusion models such as \citet{benton2024}.

\begin{definition}[KL Risk]
For a fixed path and learning algorithm, we define the KL risk as a function
of the number $n$ of original training samples by
\[
R(n):=\E[\KL(P_0\,\|\,\widehat P)],
\]
where the expectation is over the original training samples, the random
transformations along the path, and any randomness in the learning
algorithm. Subscripts on $R$ identify the path under consideration.
\end{definition}
For a target KL risk $\varepsilon>0$, we compare the sample complexities of different paths
through the number of independent training samples $n$ needed for each
to achieve $R(n)\le\varepsilon$.

\subsection{The Ising Example and the Local Learner}
\label{sec:threeway}

We illustrate the framework of \cref{sec:building-block} with binary
data arranged on a cycle. This example permits explicit calculations of leading KL risk terms and allows us to identify when intermediate representations
reduce sample complexity.

Both the target distribution and the learned model have
nearest-neighbor conditional dependence. Our common learning
algorithm estimates the interaction of an Ising model from triples
centered at even coordinates. We compare its use along different paths.

\subsubsection*{Locality and the Ising Family}
We motivate the choice of model family by asking which joint
distributions are compatible with local conditional dependence
and symmetry between positions on the cycle. The assumptions
below lead to the Ising family, which we use for both the target
distribution and the models returned by the common learner.

Let $X=(X_1,\ldots,X_N)$ be a vector of binary random variables arranged
on a cycle of length $N\ge4$. Indices are interpreted modulo $N$;
for example, $X_{N+1}:=X_1$. A \emph{configuration} is a realization
$x=(x_1,\ldots,x_N)\in\{-1,+1\}^N$.
Assume that every configuration has
positive probability and that the distribution of configurations is invariant under cyclic
shifts, meaning that rotating the coordinates does not change it.
Assume also that $X$ is a Markov random field on the cycle; thus
\begin{equation}
I\!\left(X_i;X_{[N]\setminus\{i-1,i,i+1\}}| X_{i-1},X_{i+1}\right)=0
\qquad i=1,\ldots,N.
\label{eq:target-locality}
\end{equation}
The following standard consequence of the Hammersley--Clifford theorem
(\cref{thm:hammersley-clifford}) characterizes these distributions.

\begin{proposition}
\label[proposition]{prop:local-binary-characterization}
A strictly positive binary distribution on a cycle of length $N\ge4$
is invariant under cyclic shifts and satisfies \eqref{eq:target-locality}
if and only if it has the form
\begin{equation}
P_{N,\eta,\theta}(x)
=\frac1{Z_N(\eta,\theta)}
\exp\!\left\{\eta\sum_{i=1}^N x_i+\theta\sum_{i=1}^N x_ix_{i+1}\right\},
\qquad \eta,\theta\in\mathbb R.
\label{eq:local-binary-general}
\end{equation}
Here $Z_N(\eta,\theta)$ is the normalizing constant.
Moreover, the distribution satisfies $P(x)=P(-x)$ for every $x$
if and only if $\eta=0$.
\end{proposition}

A proof is included in \cref{sec:ising-structure-proofs} for completeness.
The parameter $\eta$ controls the relative preference for $+1$ or $-1$,
and $\theta$ controls agreement between neighbors. To focus on
dependence between coordinates without favoring either value,
we impose the symmetry $P(x)=P(-x)$ for every $x$. By \cref{prop:local-binary-characterization}, this amounts to
setting $\eta=0$, giving the following one-parameter family.
We use $m$ for the cycle length in this definition because the same family
will describe both the original $N$-coordinate distribution and the shorter
cycles along the multiresolution path.

\begin{definition}[Ising family]
\label[definition]{def:ising-cycle-family}
For $m\ge2$, let $x=(x_1,\ldots,x_m)\in\{-1,+1\}^m$ be a configuration
on a cycle, where $x_{m+1}:=x_1$. The one-parameter Ising family consists of the distributions
\begin{equation}
P_{m,\theta}(x)
:=\frac{1}{Z_m(\theta)}
\exp\!\left\{\theta\sum_{i=1}^m x_ix_{i+1}\right\},
\qquad \theta\in\mathbb R,
\label{eq:ising}
\end{equation}
where $Z_m(\theta)$ is the normalizing constant.
\end{definition}

In the cycle shown in \cref{fig:corruption-paths}, each neighboring pair
contributes $+1$ to the sum in \eqref{eq:ising} when its values agree
and $-1$ when they disagree.

The Ising family has the energy-based form
$P_{m,\theta}(x)\propto e^{-E_\theta(x)}$, with
energy function $E_\theta(x):=-\theta\sum_i x_ix_{i+1}$.
For background on energy-based models, see \citet{lecun2006energy}. 

Only two terms in the nearest-neighbor energy function involve coordinate $i$. Consequently, the
conditional distribution of $X_i$ given its neighbors $X_{i-1}$ and $X_{i+1}$ is
\begin{equation}
q_\theta(x_i|x_{i-1},x_{i+1})
:=\frac{\exp\{\theta x_i(x_{i-1}+x_{i+1})\}}
{2\cosh\!\bigl(\theta(x_{i-1}+x_{i+1})\bigr)}.
\label{eq:ising-local-conditional}
\end{equation}
For any even $m$ and $X\sim P_{m,\theta}$, let $O:=(X_1,X_3,\ldots,X_{m-1})$ denote the odd-indexed coordinates
and $E:=(X_2,X_4,\ldots,X_m)$ denote the even-indexed ones. For any configuration $x$, let
$o=(x_1,x_3,\ldots,x_{m-1})$ be the corresponding value of $O$ and $e=(x_2,x_4,\ldots,x_m)$ be the corresponding value of $E$.
Thus $e_j=x_{2j}$, whose two neighbors are $o_j=x_{2j-1}$ and
$o_{j+1}=x_{2j+1}$, with cyclic indexing.
Every edge joins an odd coordinate to an even one.
Once $O=o$ is fixed, the exponent in \eqref{eq:ising} separates
into terms $\theta e_j(o_j+o_{j+1})$, for $j=1,\ldots,m/2$.
Each term depends on only one even-coordinate value $e_j$; thus the
even coordinates are conditionally independent, with joint
conditional distribution
\begin{equation}
P_{m,\theta}(E=e|O=o)
=\prod_{j=1}^{m/2} q_\theta(e_j|o_j,o_{j+1}),
\qquad o_{m/2+1}:=o_1.
\label{eq:ising-even-given-odd}
\end{equation}
This conditional independence makes the product of local conditional
probabilities equal to the full conditional distribution of $E$
given $O$. Viewed as a function of $\theta$ for observed values
$e$ and $o$, this product is the conditional likelihood.
This factorization underlies the conditional Fisher information expression
for the learner's leading estimation error derived later. It also permits independent
sampling of removed coordinates in the multiresolution sampler.

\subsubsection*{Target Distribution}
We assume that the target distribution is a member of the Ising family
(\cref{def:ising-cycle-family}) with $m=N$ and $\theta=\kappa\geq 0$. Therefore,
\[
P_0:=P_{N,\kappa}.
\]
Here $N$ is the data dimension and $\kappa$ is the finite
interaction parameter. We take $N=2^L$ with $L\ge2$.

At $\kappa=0$, $P_{N,0}=\Unif(\{-1,+1\}^N)$.
For every $\kappa$, the symmetry $P(x)=P(-x)$ keeps each
coordinate marginal uniform, but the coordinates need not be
independent. Despite nearest-neighbor conditional dependence,
distant coordinates can be strongly correlated.
Let $\rho:=\tanh\kappa$. For two coordinates $d$ edges apart,
their correlation is given by the classical formula
\citep[Eq.~(3)]{antal2004}
\begin{equation}
C_d:=\E_{P_{N,\kappa}}[X_1X_{1+d}]
=\frac{\rho^d+\rho^{N-d}}{1+\rho^N},
\qquad d=1,\ldots,N-1.
\label{eq:cycle-correlation-derived}
\end{equation}
At fixed $N$, this correlation tends to one as $\kappa\to\infty$, even
for opposite coordinates ($d=N/2$). In this limit, the target distribution
concentrates equally on the all $+1$ and all $-1$ configurations.

\subsubsection*{The Common Local Learner}
We now specify the common learning algorithm $\Learn$ for this
example. Within each Ising model, the same interaction parameter governs
all local conditional distributions in \eqref{eq:ising-even-given-odd}. Hence, estimating this parameter from local observations determines the
joint distribution.
We call this algorithm $\LocalLearner$
(Algorithm~\ref{alg:locallearner}).

Each call to $\LocalLearner$ takes a dataset
$S=\{x^{[s]}\}_{s=1}^n$ of configurations on a cycle of even length $m$.
Here $s$ indexes the training configurations, and
$x^{[s]}=(x_1^{[s]},\ldots,x_m^{[s]})$ lists their coordinates
in cyclic order. When the learner is applied to a shorter cycle obtained
by retaining every other coordinate, we relabel the retained coordinates
consecutively in cyclic order.

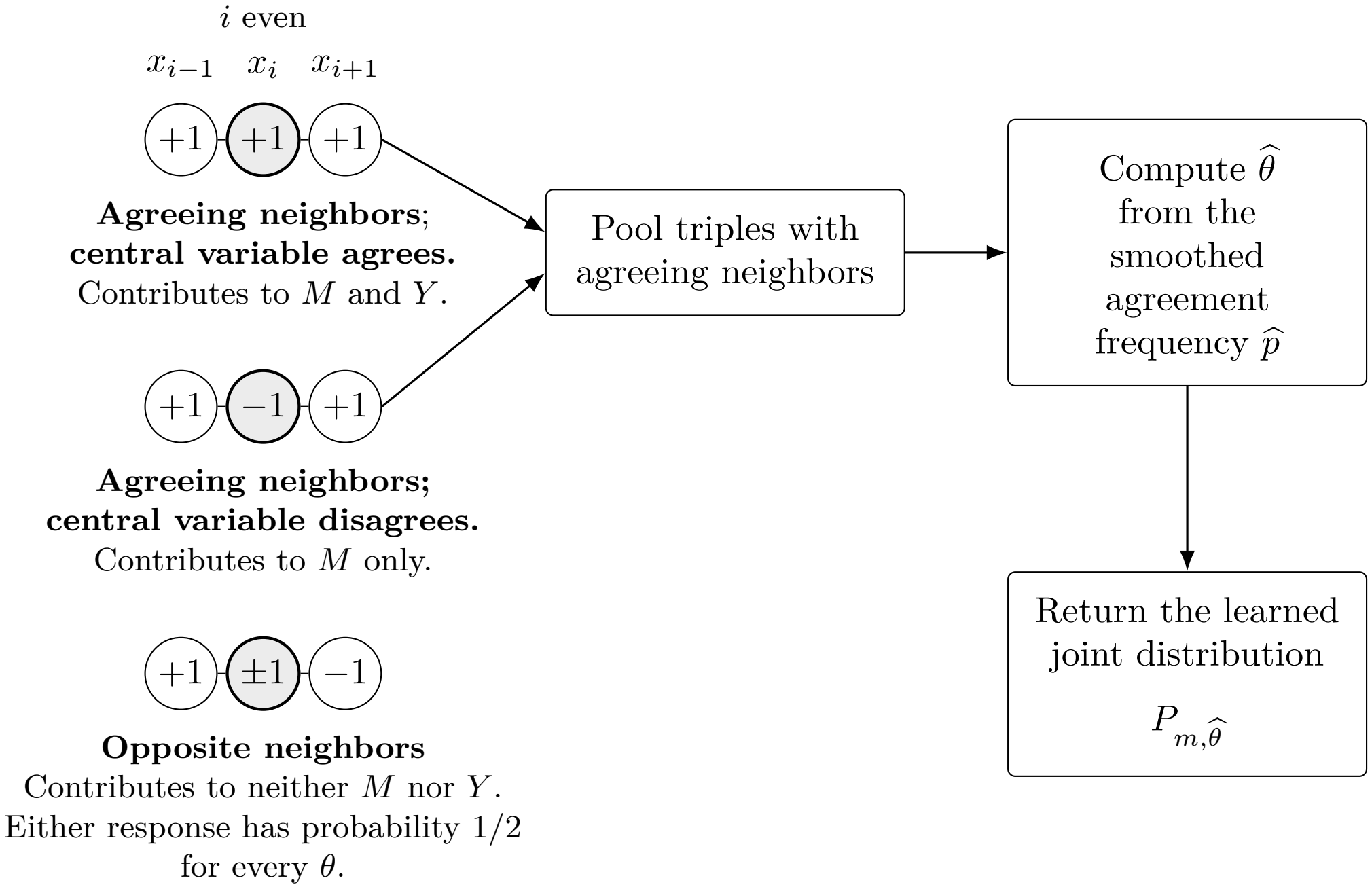
\begin{figure}[!htbp]
\centering
\begin{tikzpicture}[
  font=\small,
  varnode/.style={circle, draw, minimum size=7mm, inner sep=0pt},
  response/.style={varnode, thick, fill=gray!15},
  stage/.style={draw, rounded corners=2pt, align=center, text width=3cm, inner sep=7pt},
  arrow/.style={-{Latex[length=2mm]}, semithick},
  annotation/.style={font=\footnotesize, align=center}
]
\node[annotation] at (0,1.2) {$i$ even};
\node at (-0.8,0.7) {$x_{i-1}$};
\node at (0,0.7) {$x_i$};
\node at (0.8,0.7) {$x_{i+1}$};
\node[varnode] (a1) at (-0.8,0) {$+1$};
\node[response] (b1) at (0,0) {$+1$};
\node[varnode] (c1) at (0.8,0) {$+1$};
\draw (a1) -- (b1) -- (c1);
\node[annotation,anchor=north,yshift=-1mm] at (b1.south)
{\textbf{Agreeing neighbors};\\\textbf{central variable agrees.}\\Contributes to $M$ and $Y$.};
\node[varnode] (a2) at (-0.8,-2.6) {$+1$};
\node[response] (b2) at (0,-2.6) {$-1$};
\node[varnode] (c2) at (0.8,-2.6) {$+1$};
\draw (a2) -- (b2) -- (c2);
\node[annotation,anchor=north,yshift=-1mm] at (b2.south)
{\textbf{Agreeing neighbors;}\\\textbf{central variable disagrees.}\\Contributes to $M$ only.};
\node[varnode] (a3) at (-0.8,-5.2) {$+1$};
\node[response] (b3) at (0,-5.2) {$\pm1$};
\node[varnode] (c3) at (0.8,-5.2) {$-1$};
\draw (a3) -- (b3) -- (c3);
\node[annotation,anchor=north,yshift=-1mm] at (b3.south)
{\textbf{Opposite neighbors}\\
Contributes to neither $M$ nor $Y$.\\
Either response has probability $1/2$\\
for every $\theta$.};
\node[stage] (estimate) at (4.5,-1.1) {
Pool triples with\\agreeing neighbors};
\draw[arrow] (c1.east) -- ([yshift=2mm]estimate.west);
\draw[arrow] (c2.east) -- ([yshift=-2mm]estimate.west);
\node[stage] (parameter) at (9,-1.1) {
Compute $\widehat\theta$ from the\\smoothed agreement\\frequency $\widehat{p}$};
\draw[arrow] (estimate.east) -- (parameter.west);
\node[stage,anchor=north,yshift=-18mm] (joint) at (parameter.south) {
Return the learned\\joint distribution\\[6pt]
$P_{m,\widehat\theta}$};
\draw[arrow] (parameter.south) -- (joint.north);
\end{tikzpicture}
\caption{The $\LocalLearner$ (Algorithm~\ref{alg:locallearner}).
The value in the shaded circle is the response at an even position $i$
in the input configuration's current cyclic order.
Each row represents all triples with the indicated agreement pattern.}
\label{fig:local-learner}
\end{figure}

We call each even-coordinate value a \emph{response} and model its
conditional distribution given the odd coordinates. The factorization in
\eqref{eq:ising-even-given-odd} lets us use a conditional likelihood
built from local terms, similar to Besag's coding method
\citep[Section~6.1]{besag1974}. 
For each configuration $x$ in $S$, let $e$ and $o$ denote its
even- and odd-coordinate values, as in \eqref{eq:ising-even-given-odd}.
The local terms involve the triples $(o_j,e_j,o_{j+1})$,
for $j=1,\ldots,m/2$, with $o_{m/2+1}:=o_1$.
Let $p_\theta:=1/(1+e^{-4\theta})$. Each factor in
\eqref{eq:ising-even-given-odd} takes the form
\begin{equation}
q_\theta(e_j|o_j,o_{j+1})
=
\begin{cases}
p_\theta, & o_j=e_j=o_{j+1},\\
1-p_\theta, & o_j=o_{j+1}=-e_j,\\
\tfrac12, & o_j\ne o_{j+1}.
\end{cases}
\label{eq:ising-local-conditional-cases}
\end{equation}
Thus, only triples with agreeing neighbors contribute a
$\theta$-dependent term to the conditional likelihood.
We call an even-coordinate response \emph{informative} when its two neighbors agree.
$\LocalLearner$ therefore estimates how often an even-indexed
coordinate agrees with its odd-indexed neighbors when those neighbors agree
with each other. \Cref{fig:local-learner} illustrates the three cases. In Algorithm~\ref{alg:locallearner} and \cref{fig:local-learner}, we write
these triples as $(x_{i-1},x_i,x_{i+1})$ with $i$ even; this is the same
triple as $(o_j,e_j,o_{j+1})$ when $i=2j$.

For each training configuration $s=1,\ldots,n$, let $M_s$ count
the informative responses and let $Y_s$ count those that agree
with their two neighbors. Pooling these counts across the dataset gives
\[
M=\sum_{s=1}^n M_s,
\qquad
Y=\sum_{s=1}^n Y_s.
\]
By the conditional factorization in
\eqref{eq:ising-even-given-odd}, each of these $Y$ responses contributes
a factor $p_\theta$ to the conditional likelihood, and each of the
remaining $M-Y$ responses contributes $1-p_\theta$. Thus, up to an
additive constant, the conditional log-likelihood is
\[
\ell_n(\theta)=Y\log p_\theta+(M-Y)\log(1-p_\theta).
\]
When $0<Y<M$, this expression is maximized at $p_\theta=Y/M$, giving
the ordinary conditional maximum-likelihood estimate
$\tfrac14\log[Y/(M-Y)]$.

However, this procedure does not always give a finite, uniquely
defined estimate. If all informative responses agree with their
neighbors, we have $Y=M>0$, and the likelihood approaches its
supremum as $\theta\to+\infty$. If all informative responses
disagree with their neighbors, $Y=0<M$, and the likelihood
approaches its supremum as $\theta\to-\infty$. If there are no
informative responses, $M=Y=0$, and the likelihood is
constant in $\theta$; thus it does not determine an estimate.

We handle these cases using the classical technique of
\emph{Laplace (add-one) smoothing}
\citep[Section~4.5.1, Eq.~(4.96)]{murphy2022}: we add one pseudocount to the
agreement count $Y$ and one to the disagreement count $M-Y$.
The conditional log-likelihood with these pseudocounts,
$(Y+1)\log p+(M-Y+1)\log(1-p)$, is maximized over $p\in(0,1)$
by the \emph{Laplace-smoothed conditional maximum-likelihood estimate}
\[
\widehat p=\frac{Y+1}{M+2},
\]
which lies strictly between zero and one for every dataset.
Converting this probability into an interaction parameter gives
\[
\widehat\theta
=\frac14\log\frac{\widehat p}{1-\widehat p}
=\frac14\log\frac{Y+1}{M-Y+1}.
\]
Since $\widehat p\in(0,1)$, the interaction estimate $\widehat\theta$
is finite and uniquely defined for every dataset.
As specified above, $\LocalLearner$ returns a distribution in the
Ising family. With the estimated interaction $\widehat\theta$, its
output is defined as $P_{m,\widehat\theta}$, whose local conditionals are
$q_{\widehat\theta}$. Algorithm~\ref{alg:locallearner} summarizes
the procedure. Although the target has $\kappa\ge0$, the estimator
is unconstrained: it returns $\widehat\theta<0$ when $Y<M/2$.

\begin{algorithm}[h]
\caption{$\LocalLearner$: Learning an Ising model from local training triples}
\label{alg:locallearner}
\begin{algorithmic}[1]
\Require A dataset $S=(x^{[1]},\ldots,x^{[n]})$, where $x^{[s]}=(x_1^{[s]},\ldots,x_m^{[s]})\in\{-1,+1\}^m$ and $m\ge2$ is even (coordinate indices are interpreted modulo $m$).
\State For each $s=1,\ldots,n$, compute
\Statex \hspace{\algorithmicindent}
$M_s\gets\displaystyle\sum_{\substack{1\le i\le m\\i\ \mathrm{even}}}
\mathbf 1\{x_{i-1}^{[s]}=x_{i+1}^{[s]}\}$. \Comment{Agreeing neighbors}
\Statex \hspace{\algorithmicindent}
$Y_s\gets\displaystyle\sum_{\substack{1\le i\le m\\i\ \mathrm{even}}}
\mathbf 1\{x_{i-1}^{[s]}=x_i^{[s]}=x_{i+1}^{[s]}\}$. \Comment{Agreement with both neighbors}
\State $M\gets\sum_{s=1}^n M_s$ and
$Y\gets\sum_{s=1}^n Y_s$. \Comment{Pool across training configurations}
\State $\widehat p\gets(Y+1)/(M+2)$. \label{algline:smoothed-agreement}\Comment{Laplace smoothing}
\State $\widehat\theta\gets\frac14\log[\widehat p/(1-\widehat p)]$.
\State \Return the learned joint Ising distribution $P_{m,\widehat\theta}$ from \eqref{eq:ising}.
\end{algorithmic}
\end{algorithm}

Suppose the input configurations are independent samples from a strictly
positive distribution $P$ that is invariant under cyclic shifts.
Then the agreement probability
\[
p_P:=P(X_i=X_{i-1}\mid X_{i-1}=X_{i+1})
\]
is well-defined and does not depend on $i$. As $n$ grows,
Algorithm~\ref{alg:locallearner}'s estimate $\widehat p$ converges
in probability to $p_P$, and $\widehat\theta$ converges to
$\theta_P:=\tfrac14\log[p_P/(1-p_P)]$.
We will see that the distributions supplied to the learner along
all three paths satisfy these assumptions.

With the common learner specified, we now apply the framework of
\cref{sec:building-block} to compare the static, multiresolution, and discrete
diffusion paths. For each path, the framework specifies the datasets supplied to
$\LocalLearner$ and how its output distributions generate
a new configuration.

\subsubsection*{Static Path: Gibbs Sampling}
On the static path, $\LocalLearner$ trains once on the original
configurations $S_n$. We denote Algorithm~\ref{alg:locallearner}'s interaction
estimate by $\widehat\kappa_0$ when its input is the original dataset $S_n$.
Generation on the static path consists of sampling from the learned
distribution $P_{N,\widehat\kappa_0}$. We illustrate this using Gibbs
sampling \citep{geman1984} in Algorithm~\ref{alg:original-local}, although any exact
sampler or MCMC algorithm that converges to this distribution
could be used. Each Gibbs sweep visits the coordinates
in cyclic order, sampling each value from the learned model's conditional
distribution $\widehat q_0:=q_{\widehat\kappa_0}$ given the current values
of its two neighbors.

\begin{algorithm}[!t]
\caption{$\LocalLearner$ on the static path: Gibbs sampling}
\label{alg:original-local}
\begin{algorithmic}[1]
\Require Original dataset $S_n$, $\LocalLearner$ from Algorithm~\ref{alg:locallearner}, initial configuration $x_{\mathrm{init}}$;
\Statex \hspace{\algorithmicindent} number of full sweeps $n_{\mathrm{sweep}}\ge1$.
\Statex \textit{Learning}
\State $P_{N,\widehat\kappa_0}\gets\LocalLearner(S_n)$.
\Statex \textit{Generation}
\State Use the local conditional $\widehat q_0=q_{\widehat\kappa_0}$ of $P_{N,\widehat\kappa_0}$.
\State $\widehat X\gets x_{\mathrm{init}}$.
\For{$k=1,\ldots,n_{\mathrm{sweep}}$}
  \For{$i=1,\ldots,N$}
    \State Sample $\widehat X_i\sim\widehat q_0(\cdot|\widehat X_{i-1},\widehat X_{i+1})$ in place, with indices modulo $N$.
  \EndFor
\EndFor
\State \Return $\widehat X$.
\end{algorithmic}
\end{algorithm}
Each Gibbs update preserves the learned distribution $P_{N,\widehat\kappa_0}$.
Since Laplace smoothing makes every conditional probability positive, a full
sweep can reach any configuration from any starting point. The sampler
therefore converges to $P_{N,\widehat\kappa_0}$ as the number of sweeps grows.
\Cref{sec:gibbs-risk} analyzes the KL risk of the learned distribution
$P_{N,\widehat\kappa_0}$ itself, averaged over the training data
(\cref{thm:static-risk}). This risk applies to exact sampling of $P_{N,\widehat\kappa_0}$ or to
MCMC sampling at stationarity. Hence, it does not include the additional
error from stopping an MCMC algorithm before convergence.

\subsubsection*{Multiresolution Path: Reverse Decimation}
We construct the multiresolution path by repeatedly retaining the odd
coordinates in their current cyclic order. This transformation is
decimation:
\[
\mathsf{Dec}(x_1,x_2,\ldots,x_m):=(x_1,x_3,\ldots,x_{m-1}).
\]
Since $N=2^L$, each step halves the number of coordinates, and we stop
after $L-1$ steps when two coordinates remain, rather than continuing
to a single coordinate as illustrated in Figure~\ref{fig:corruption-paths}.

Let $X^{(0)}:=X$ and
$X^{(\ell+1)}:=\mathsf{Dec}(X^{(\ell)})$ for
$\ell=0,\ldots,L-2$. At level $\ell$, let $P_\ell$ denote the
distribution of $X^{(\ell)}$ and let $m_\ell:=N/2^\ell$.
The following classical closure property of the one-dimensional Ising family under decimation identifies these distributions 
\citep{maris1978}.

\begin{proposition}
\label[proposition]{prop:dec-local}
For $\ell=0,\ldots,L-1$,
the distribution at level $\ell$ is also an Ising model
$P_\ell=P_{m_\ell,\kappa_\ell}$, but with transformed interaction $\kappa_\ell$.
Starting from $\kappa_0:=\kappa$, the interactions satisfy
$\kappa_{\ell+1}=F(\kappa_\ell)$ for $0\le\ell<L-1$, where $F(t):=\tfrac12\log\cosh(2t)$. Thus
$\tanh\kappa_\ell=(\tanh\kappa)^{2^\ell}$ for $\ell=0,\ldots,L-1$.
\end{proposition}

The multiresolution path therefore preserves nearest-neighbor locality
at every level, with neighbors defined by the cyclic order of the
retained coordinates. Each $P_\ell$ remains in the learner's model class,
so that learning along this path introduces parameter-estimation error
but no model approximation error. A short derivation of the proposition
is given in Appendix~\ref{sec:ising-structure-proofs}.

Applying the decimation steps to each configuration in $S_n$ gives
the datasets $S_{n,\ell}$. At each level $\ell=0,\ldots,L-1$, we apply
the common learner:
\[
\widehat P_\ell^{\mathrm{learn}}
:=\LocalLearner(S_{n,\ell})
=P_{m_\ell,\widehat\kappa_\ell}.
\]
Generation starts by sampling from the learned terminal pair
distribution $P_{2,\widehat\kappa_{L-1}}$.
For $\ell=L-2,\ldots,0$, the deterministic decimation channel is
$Q_\ell(y|x)=\mathbf 1\{\mathsf{Dec}(x)=y\}$.
Substituting this channel into the general learned reverse-channel
formula \eqref{eq:learned-reverse-kernel} gives
\[
\widehat K_\ell(x|y)
=\frac{P_{m_\ell,\widehat\kappa_\ell}(x)
\mathbf 1\{\mathsf{Dec}(x)=y\}}
{P_{m_\ell,\widehat\kappa_\ell}(O=y)},
\]
where $O$ denotes the odd coordinates at level $\ell$.
This channel fixes the odd coordinates to the retained values $y$
and samples the removed even coordinates from their conditional
distribution under $P_{m_\ell,\widehat\kappa_\ell}$. By
\eqref{eq:ising-even-given-odd}, these coordinates are conditionally
independent, with local conditionals $q_{\widehat\kappa_\ell}$.
Algorithm~\ref{alg:decimation-local} summarizes the procedure.

With the true parameters, sampling from the terminal pair distribution
and applying these reverse channels recovers $P_{N,\kappa}$ exactly.
This recursive construction is also discussed by
\citet[Section~5.3]{asadi2025hierarchical}; here we analyze its
statistical accuracy when the distributions are learned from a finite set of training data.

\begin{algorithm}[tbp]
\caption{$\LocalLearner$ on the multiresolution path: reverse decimation}
\label{alg:decimation-local}
\begin{algorithmic}[1]
\Require Original dataset $S_n$, dimension $N=2^L$, and $\LocalLearner$ from Algorithm~\ref{alg:locallearner}.
\Statex \textit{Learning}
\State $S_{n,0}\gets S_n$.
\For{$\ell=0,\ldots,L-2$}
  \State $P_{m_\ell,\widehat\kappa_\ell}\gets\LocalLearner(S_{n,\ell})$.\label{line:dec-train}
  \State Form $S_{n,\ell+1}$ by retaining the odd coordinates of each vector in $S_{n,\ell}$.
\EndFor
\State $\widehat P_{L-1}\gets\LocalLearner(S_{n,L-1})$, the learned two-coordinate Ising distribution.\label{line:dec-terminal-train}
\Statex \textit{Generation}
\State Sample $\widehat X^{(L-1)}\sim\widehat P_{L-1}$.\label{line:dec-initialize}
\For{$\ell=L-2,\ldots,0$}
  \State Use the local conditional $\widehat q_\ell:=q_{\widehat\kappa_\ell}$ of $P_{m_\ell,\widehat\kappa_\ell}$.
  \State Copy the retained values into the odd positions:\label{line:dec-copy}
  \Statex \hspace{\algorithmicindent}\hspace{\algorithmicindent} $\widehat X^{(\ell)}_{2j-1}\gets\widehat X^{(\ell+1)}_j$ for $j=1,\ldots,m_{\ell+1}$.
  \State Independently for $i=2,4,\ldots,m_\ell$, sample using neighbor indices modulo $m_\ell$:\label{line:dec-sample}
  \Statex \hspace{\algorithmicindent}\hspace{\algorithmicindent} $\widehat X^{(\ell)}_i\sim\widehat q_\ell(\cdot|\widehat X^{(\ell)}_{i-1},\widehat X^{(\ell)}_{i+1})$.
\EndFor
\State \Return $\widehat X^{(0)}$.
\end{algorithmic}
\end{algorithm}

Given $S_n$, let $\widehat P_\ell$ denote the distribution generated
by Algorithm~\ref{alg:decimation-local} at level $\ell$. 
\Cref{sec:decimation-kl-risk} derives the KL risk of the final
output distribution $\widehat P_0$.

\subsubsection*{Discrete Diffusion Path: Continuous-Time Denoising}

We specialize the continuous-time construction of \cref{sec:building-block}
to the state space $\{-1,+1\}^N$ and fix a terminal time $T>0$.
The discrete diffusion path retains all coordinates and independently flips each value at rate
$1/2$, a binary specialization of the uniform corruption process in
\citet[Sections~4.1--4.2]{campbell2022}.
For distinct configurations $y,z\in\{-1,+1\}^N$, the resulting
forward jump rates are
\[
a_s(y,z)=
\begin{cases}
\tfrac12,&\text{if $y$ and $z$ differ at exactly one coordinate},\\
0,&\text{otherwise}.
\end{cases}
\]
Starting from $Y(0):=X\sim P_{N,\kappa}$, we run this process
over $s\in[0,T]$.
The transition probabilities of this binary process are standard;
they also follow by specializing the matrix-exponential formula in
\citet[Section~4.1]{campbell2022}. We recall a direct derivation:
Each coordinate flips according to a Poisson process of rate $1/2$. Consequently,
the number of flips of each coordinate by time $s$ has a Poisson distribution
with mean $s/2$ \citep[Section~2.4]{norris1997}.
In our binary data setting, the coordinate's value at time $s$ differs from its initial value exactly when this count is odd, giving the transition probability
\[
\Pp\bigl(Y_i(s)\ne Y_i(0)\bigr)
=e^{-s/2}\sum_{j=0}^\infty\frac{(s/2)^{2j+1}}{(2j+1)!}
=\frac{1-e^{-s}}2.
\]
We choose the flip rate $1/2$ so that the noise level has the simple form
$\alpha(s):=1-e^{-s}$.
Other time-dependent flip rates shared by all coordinates correspond to
a change of time parameter; \cref{rem:diffusion-rate-schedule} explains
how our results extend to these schedules.

At any fixed time $s$, we can obtain the same distribution by corrupting
$X$ directly. For $\alpha\in[0,1]$, let $\mathsf C_\alpha$ independently
flip each coordinate with probability $\alpha/2$. In information theory,
this is the \emph{binary symmetric channel} with crossover probability
$\alpha/2$, applied independently to each coordinate. It is also the binary
case of the uniform-noising channel in \citet{austin2021}.
For an input configuration $x$ and output configuration $y$,
independence across coordinates gives
\[
\mathsf C_\alpha(y|x)
=
\prod_{i=1}^N
\begin{cases}
1-\alpha/2, & y_i=x_i,\\
\alpha/2, & y_i\ne x_i.
\end{cases}
\]
The output distribution of this channel is defined as $\nu_\alpha:=P_{N,\kappa}\mathsf C_\alpha$,
where we have $Y(s)\sim\nu_{\alpha(s)}$. Thus the time-$s$ marginal $P_s$ in
\cref{sec:building-block} is $\nu_{\alpha(s)}$: $s$ indexes time,
whereas $\alpha$ indexes the noise level.
At $\alpha=1$, the channel output has distribution
$\nu_1=\Unif(\{-1,+1\}^N)$ and is independent of its input. This complete-noise limit is approached
as $s\to\infty$.

At time $s$, the $n$ forward trajectories give the dataset
$S_{n,s}:=(Y^{[1]}(s),\ldots,Y^{[n]}(s))$. Applying the common learner to
this dataset gives the learned distribution used in \cref{sec:building-block}:
\[
\widehat P_s^{\mathrm{learn}}:=\LocalLearner(S_{n,s})
=P_{N,\widehat\theta_s}.
\]
This Ising model approximates the corrupted distribution $\nu_{\alpha(s)}$.
As we show in \cref{sec:isotropic-pop}, when $\kappa>0$ and
$0<\alpha(s)<1$, the corrupted distribution loses nearest-neighbor
conditional independence and therefore does not belong to the
Ising family.
At each fixed time $s$, the learner estimates its agreement probability
\[
p_{\nu_{\alpha(s)}}
:=\nu_{\alpha(s)}(Y_i=Y_{i-1}\mid Y_{i-1}=Y_{i+1}),
\qquad Y\sim\nu_{\alpha(s)},
\]
and converts the smoothed estimate into $\widehat\theta_s$ using
Algorithm~\ref{alg:locallearner}.
The total number of jumps across the training trajectories on $[0,T]$ is
Poisson with mean $nNT/2$, and hence finite almost surely. These jumps
partition $[0,T]$ into intervals on which $S_{n,s}$ is constant. Following
the model-reuse convention in \cref{sec:building-block},
Algorithm~\ref{alg:isotropic} trains one model per interval. 

During generation, time $s$ decreases from $T$ to zero.
Let $y=\widehat Y(s)$ be the current generated configuration,
and let $y^{(i)}$ be obtained by flipping coordinate $i$.
Substituting $a_s(y^{(i)},y)=1/2$ and
$\widehat P_s^{\mathrm{learn}}=P_{N,\widehat\theta_s}$ into
\eqref{eq:learned-reverse-rate} gives the learned reverse jump rates
\begin{equation}
\begin{aligned}
\widehat r_s(y,y^{(i)})
&=\frac12\frac{P_{N,\widehat\theta_s}(y^{(i)})}
                  {P_{N,\widehat\theta_s}(y)}
=\frac12\exp\!\bigl\{-2\widehat\theta_s
 y_i(y_{i-1}+y_{i+1})\bigr\}\\
&=
\begin{cases}
\tfrac12 e^{4\widehat\theta_s},
& y_{i-1}=y_{i+1}=-y_i,\\
\tfrac12 e^{-4\widehat\theta_s},
& y_{i-1}=y_i=y_{i+1},\\
\tfrac12,
& y_{i-1}\ne y_{i+1}.
\end{cases}
\end{aligned}
\label{eq:diffusion-reverse-rate}
\end{equation}
The learned reverse rate therefore depends only on $y_i$ and its two neighbors.
The ratio in \eqref{eq:diffusion-reverse-rate} is the estimated discrete
score described in \cref{rem:discrete-score-interpretation}. $\LocalLearner$
constrains it to the form induced by the nearest-neighbor Ising family and
estimates the interaction parameter by Laplace-smoothed conditional maximum likelihood.
Although training uses even coordinates as responses, the interaction
is shared across the cycle and every coordinate can flip during generation.

When $\widehat\theta_s>0$, coordinates that disagree with both
neighbors flip faster than those that agree with both, while
coordinates with opposite neighbors have an intermediate flip rate.
These updates favor local agreement. However, even for strongly
dependent target distributions, this preference does not guarantee
accurate generation, as we show in \cref{sec:isotropic-endpoint}.

Generation starts by sampling from the learned terminal distribution
$\widehat P_T=P_{N,\widehat\theta_T}$. As on the static path, Gibbs sampling
at stationarity can generate this initial configuration. The analysis
assumes exact sampling from $\widehat P_T$ itself, excluding error from a finite
initialization run of Gibbs sampling.
Within each training interval, the learned rates are constant in
time, and we simulate the reverse process using Gillespie's algorithm
\citep{gillespie1977}; see also
\citet[Appendix~F.1]{campbell2022}.
At each interval boundary, we retain the current configuration
and continue with the preceding interval's learned model.

\begin{algorithm}[!htbp]
\caption{$\LocalLearner$ on the discrete diffusion path: continuous-time denoising}
\label{alg:isotropic}
\begin{algorithmic}[1]
\Require Original dataset $S_n$, terminal time $T>0$, and $\LocalLearner$
from Algorithm~\ref{alg:locallearner}.
\Statex \textit{Learning}
\For{each $X_0^{[j]}\in S_n$}
  \State Independently simulate $Y^{[j]}(s)$ on $[0,T]$ from
  $Y^{[j]}(0)=X_0^{[j]}$, flipping each coordinate at rate $1/2$.
\EndFor
\State Partition $[0,T]$ at the jump times of all training trajectories.
\For{each interval of the partition}
  \State At the left endpoint $s$, set $S_{n,s}\gets(Y^{[1]}(s),\ldots,Y^{[n]}(s))$.
  \State $P_{N,\widehat\theta_s}\gets\LocalLearner(S_{n,s})$; retain this estimate throughout the interval.
\EndFor
\State Set $\widehat P_T$ to the model learned on the last interval.
\Statex \textit{Generation}
\State Sample $\widehat Y(T)\sim\widehat P_T$.
\For{each training interval in reverse order}
  \State Simulate $\widehat Y(s)$ backward to the left endpoint using the
  flip rates in \eqref{eq:diffusion-reverse-rate}.
\EndFor
\State \Return $\widehat Y(0)$.
\end{algorithmic}
\end{algorithm}

For fixed $T$, let $\widehat P_0^{\mathrm{diff}}$ denote the
distribution generated by Algorithm~\ref{alg:isotropic},
conditional on $S_n$ and its simulated corruption trajectories.
\Cref{sec:isotropic-endpoint} establishes a positive lower bound
on its KL risk, uniform over $n$, for sufficiently strong
target interaction (\cref{thm:Bpositive}).

\section{Static versus Multiresolution Paths}
\label{sec:finite-n}

In this section, we compare the sample complexity of $\LocalLearner$ on
the static and multiresolution paths. For the static path, we analyze the KL
risk of the learned distribution, corresponding to exact sampling or MCMC
sampling at stationarity. With the true interaction parameters, both paths generate the target
distribution exactly. We quantify how estimating these parameters from the
same $n$ independent training samples affects their KL risks.
Throughout this section, all asymptotic statements concern $n\to\infty$,
with the target distribution, data dimension, and path fixed unless stated
otherwise. We retain the leading $1/n$ terms to compare the sample
complexities of these two paths. 

For fixed $N$ and finite $\kappa$, this section shows that the KL risks of both paths
have the form $R(n)=C/n+o(n^{-1})$. Here $C$ is
independent of $n$, but depends on the path, the dimension $N$, and the target
interaction $\kappa$. Thus, to attain a small KL risk $\varepsilon>0$, approximately
$C/\varepsilon$ training samples are needed. We show that an
interaction threshold separates two regimes of interaction strength $\kappa$: above it, the
multiresolution path requires fewer training samples asymptotically
than the static path.

\subsection{KL Risk for the Static Path}
\label{sec:gibbs-risk}

On the static path, $\LocalLearner$ estimates the interaction using the
conditional distribution of the even coordinates given the odd coordinates.
We first quantify its estimation error for a cycle of even length $m$.
The result applies both to the original cycle, with $m=N=2^L$,
and to the shorter cycles, with $m=N/2^\ell$, encountered along
the multiresolution path in \cref{sec:decimation-kl-risk}.

Let $X\sim P_{m,\theta}$, with odd coordinates $O:=(X_1,X_3,\ldots,X_{m-1})$
and even coordinates $E:=(X_2,X_4,\ldots,X_m)$.
For each fixed $o\in\{-1,+1\}^{m/2}$, let
$J_{E|O=o}(\theta)$ denote the Fisher information about the interaction
parameter in the conditional family $P_{m,t}(E\in\cdot|O=o)$, evaluated
at $t=\theta$. Averaging over the odd coordinates under $P_{m,\theta}$,
as in \cref{sec:information-tools}, gives the conditional Fisher information
\[
J_{E|O}(\theta):=\sum_{o\in\{-1,+1\}^{m/2}}
P_{m,\theta}(O=o)\,J_{E|O=o}(\theta).
\]
The following lemma shows that this conditional Fisher information determines
the leading mean-square error of $\LocalLearner$'s interaction estimate $\widehat\theta$.

\begin{lemma}
\label[lemma]{lem:one-table}
Fix an even $m\ge2$ and finite $\theta$. Let $\widehat\theta$ be the
interaction estimated by Algorithm~\ref{alg:locallearner} from $n$
independent configurations drawn from $P_{m,\theta}$. Then
\begin{equation}
\begin{aligned}
\E[(\widehat\theta-\theta)^2]
&=\frac{1}{nJ_{E|O}(\theta)}+o(n^{-1}),\\
\E|\widehat\theta-\theta|^3
&=o(n^{-1}).
\end{aligned}
\label{eq:interaction-mse}
\end{equation}
\end{lemma}
The full proof is in Appendix~\ref{sec:one-scale-estimation}.
The proof first uses the conditional binomial structure of the counts,
the central limit theorem (CLT), and the delta method to establish
\[
\sqrt n(\widehat\theta-\theta)
\xrightarrow{d}\mathcal N\!\left(0,J_{E|O}(\theta)^{-1}\right).
\]
This is also the limiting distribution of ordinary conditional
maximum-likelihood estimation under the usual regularity conditions
\citep[Theorem~13.2, p.~395]{wooldridge2002}.
The fixed pseudocounts in Algorithm~\ref{alg:locallearner} ensure a finite
estimate without changing this limiting distribution. However,
convergence in distribution alone does not imply the moment statements
in \cref{lem:one-table}, which we need to derive the leading terms of the expected KL risk.
The proof additionally establishes bounded fourth moments of the normalized error:
\[
\E\!\left[\left|\sqrt n(\widehat\theta-\theta)\right|^4\right]
=n^2\E|\widehat\theta-\theta|^4=O(1).
\]
This bound allows us to apply the moment-convergence result in
\cref{lem:moment-convergence} to obtain the second and third absolute
moment statements in \cref{lem:one-table}.

For the static path, we have $(m,\theta)=(N,\kappa)$ and the estimate is
$\widehat\theta=\widehat\kappa_0$. This path generates configurations distributed according
to the learned joint distribution $P_{N,\widehat\kappa_0}$.
To relate its KL risk to the estimation error of $\LocalLearner$'s interaction estimate, we use the Fisher information
of the joint Ising family. For a cycle of even length $m$, let
$J_{O,E}(\theta)$ denote the Fisher information about the interaction parameter,
evaluated at $\theta$. \Cref{lem:local-kl-fisher} gives a quadratic approximation to
KL divergence for a small parameter error. The next lemma justifies
averaging this approximation at a random estimate whose error has third
absolute moment $o(n^{-1})$. \Cref{lem:one-table} verifies this condition for
Algorithm~\ref{alg:locallearner}.

\begin{lemma}
\label[lemma]{lem:ising-kl-remainder}
Fix an even $m\ge2$ and finite $\theta$. Let $\widehat\theta=\widehat\theta_n$
be a sequence of real-valued estimators satisfying
$\E|\widehat\theta-\theta|^3=o(n^{-1})$. Then
\[
\E\KL(P_{m,\theta}\,\|\,P_{m,\widehat\theta})
=\tfrac12 J_{O,E}(\theta)\,\E[(\widehat\theta-\theta)^2]+o(n^{-1}).
\]
\end{lemma}

The proof is in Appendix~\ref{sec:one-scale-estimation}. To obtain an
explicit expression for the leading $1/n$ coefficient of the static path's
KL risk, we will evaluate the joint Fisher information for cycles of
lengths $N$ and $N/2$. We therefore write $J^{(m)}(\theta)$ for the joint
Fisher information of $P_{m,\theta}$, making the cycle length $m$ explicit in the notation.
The following expression is obtained by differentiating the classical
normalizing constant of the Ising family \citep[Eq.~(2)]{antal2004}.

We write $r:=\tanh\theta$.

\begin{lemma}
\label[lemma]{lem:ising-training-sampling-information}
For even $m\ge2$ and finite $\theta$, the joint Fisher information of
$P_{m,\theta}$ is
\begin{equation}
J^{(m)}(\theta)
=\frac{m(1-r^2)
\left[1-r^{2m-2}+(m-1)r^{m-2}(1-r^2)\right]}
{(1+r^m)^2}.
\label{eq:joint-information-explicit}
\end{equation}
\end{lemma}

For completeness, Appendix~\ref{sec:one-scale-estimation} gives the short calculation.
Combining the estimation bound in \cref{lem:one-table} with the expected
KL expansion in \cref{lem:ising-kl-remainder} expresses the leading KL risk
coefficient as a ratio of joint and conditional Fisher information. We then
use the Fisher information chain rule, closure under decimation, and
\cref{lem:ising-training-sampling-information} to evaluate this ratio
explicitly, obtaining the following result for the static path.

\begin{theorem}
\label{thm:static-risk}
The KL risk of the static path satisfies
\begin{equation}
R_{\mathrm{stat}}(n)
:=\E_{S_n}\KL(P_{N,\kappa}\,\|\,P_{N,\widehat\kappa_0})
=\frac{C_{\mathrm{stat}}(\kappa)}{n}+o(n^{-1}),
\label{eq:Rstat}
\end{equation}
where, recalling that $\rho=\tanh\kappa$, the leading coefficient is
\begin{equation}
C_{\mathrm{stat}}(\kappa)
:=\frac{1+\rho^2}{2(1+\rho^N)}
\left[
\frac{1-\rho^N}{1-\rho^2}
+\frac{(N-2)\rho^{N-2}}{1+\rho^{N-2}}
\right].
\label{eq:gibbs-risk-coefficient}
\end{equation}
\end{theorem}

\begin{proof}
For the static path, \cref{lem:ising-kl-remainder} relates the KL
risk to the mean-square error of $\widehat\kappa_0$. Substituting
\eqref{eq:interaction-mse} from \cref{lem:one-table} gives
\begin{equation}
\begin{aligned}
R_{\mathrm{stat}}(n)
&=\tfrac12 J_{O,E}(\kappa)\,\E_{S_n}[(\widehat\kappa_0-\kappa)^2]+o(n^{-1})\\
&=\frac{1}{n}\biggl(\frac{J_{O,E}(\kappa)}{2J_{E|O}(\kappa)}\biggr)+o(n^{-1}).
\end{aligned}
\label{eq:expected-kl-fisher}
\end{equation}
The numerator measures how sensitive the generated joint distribution is
to an error in the interaction. The conditional Fisher information in the
denominator measures how accurately the learner can estimate that same
interaction from the even coordinates given the odd ones.

To evaluate $C_{\mathrm{stat}}(\kappa)$, the Fisher information chain
rule (\cref{lem:fisher-chain}) expresses $J_{E|O}(\kappa)$ as the joint
Fisher information minus the marginal Fisher information in the odd
coordinates, both with respect to the original interaction parameter. Hence
\[
C_{\mathrm{stat}}(\kappa)
=\frac{J_{O,E}(\kappa)}{2J_{E|O}(\kappa)}
=\frac{J^{(N)}(\kappa)}{2[J^{(N)}(\kappa)-J_O(\kappa)]}.
\]
By closure under decimation (\cref{prop:dec-local}), the odd coordinates
have distribution $P_{N/2,F(\kappa)}$, where we recall that
$F(\kappa)=\tfrac12\log\cosh(2\kappa)$. Although this retained distribution
is parameterized by $F(\kappa)$, $J_O(\kappa)$ measures information about
$\kappa$, rather than $F(\kappa)$. Since $F'(\kappa)=\tanh(2\kappa)$,
the reparameterization rule \eqref{eq:fisher-reparameterization} gives
\begin{equation}
J_O(\kappa)=\tanh^2(2\kappa)\,J^{(N/2)}(F(\kappa)).
\label{eq:ising-retained-information}
\end{equation}
Moreover,
\[
\tanh F(\kappa)
=\frac{\cosh(2\kappa)-1}{\cosh(2\kappa)+1}
=\tanh^2\kappa
=\rho^2.
\]
Substituting \eqref{eq:ising-retained-information} and applying
\cref{lem:ising-training-sampling-information} at $(N,\kappa)$ and
$(N/2,F(\kappa))$ therefore gives \eqref{eq:gibbs-risk-coefficient}.
\end{proof}

\begin{remark}
\label[remark]{rem:joint-likelihood-benchmark}
If we replace $\LocalLearner$ with an efficient estimator based on the full
joint likelihood, the same calculation gives a leading KL risk coefficient
of $1/2$, provided the corresponding mean-square error expansion and
expected KL remainder bound hold. Thus, the larger coefficient
$C_{\mathrm{stat}}(\kappa)$ reflects conditional-likelihood estimation
followed by generation from the learned joint distribution, rather than an
inherent limitation of the static path. We keep the restricted learning algorithm
fixed across paths to isolate how the path affects sample complexity.
\end{remark}

\subsection{KL Risk for the Multiresolution Path and the Interaction Threshold}
\label{sec:decimation-kl-risk}
In this subsection, we calculate and compare the KL risks of the multiresolution and static paths using \(\LocalLearner\), with \(N=2^L\) and \(L\ge2\). Algorithm~\ref{alg:decimation-local} learns
one interaction at each of the $L$ resolution levels. Generation starts
from the learned two-coordinate distribution and uses the remaining
$L-1$ models to sample the removed coordinates. We show that each learned
model contributes $1/(2n)+o(n^{-1})$ to the KL risk.

Each reverse step samples the removed coordinates conditional on the retained
coordinates. Its contribution to KL risk therefore involves conditional KL
divergence. The following counterpart of \cref{lem:ising-kl-remainder}
relates this divergence to the interaction estimation error.

\begin{lemma}
\label[lemma]{lem:ising-conditional-kl-remainder}
Fix an even $m\ge2$ and finite $\theta$. Let $\widehat\theta=\widehat\theta_n$
be a sequence of real-valued estimators satisfying
$\E|\widehat\theta-\theta|^3=o(n^{-1})$.
Let $K_t$ denote the conditional distribution of the even coordinates $E$
given the odd coordinates $O$ under $P_{m,t}$, and let $P_{\theta,O}$ be
the marginal distribution of $O$ under $P_{m,\theta}$. Then
\[
\E\KL(K_\theta\,\|\,K_{\widehat\theta}|P_{\theta,O})
=\tfrac12 J_{E|O}(\theta)\,\E[(\widehat\theta-\theta)^2]+o(n^{-1}).
\]
\end{lemma}
The proof of \cref{lem:ising-conditional-kl-remainder}
is in Appendix~\ref{sec:one-scale-estimation}.

Combining this conditional KL expansion with the estimation bound in
\cref{lem:one-table} gives the contribution at each resolution level.
The KL chain rule then adds these contributions to give the following
risk formula.

\begin{theorem}
\label{thm:dec-risk}
The KL risk of the multiresolution path satisfies
\begin{equation}
R_{\mathrm{res}}(n)
:=\E_{S_n}\KL(P_{N,\kappa}\,\|\,\widehat P_0)
=\frac{C_{\mathrm{res}}}{n}+o(n^{-1}),
\label{eq:Rdec}
\end{equation}
where the leading coefficient is $C_{\mathrm{res}}:=\tfrac12\log_2 N$.
\end{theorem}

\begin{proof}
Conditioned on $S_n$, let $\widehat P_\ell$ denote the distribution generated
at level $\ell$ by Algorithm~\ref{alg:decimation-local}. Its learned reverse
channel $\widehat K_\ell$ generates level $\ell$ from level $\ell+1$, giving
$\widehat P_\ell=\widehat P_{\ell+1}\widehat K_\ell$. Let $K_\ell^*$
be the true reverse channel at level $\ell$. Since decimation is deterministic
and maps both the target and generated configurations at level $\ell$
to their retained configurations at level $\ell+1$, the KL chain rule
(\cref{lem:reverse-kl-chain}) gives
\[
\KL(P_\ell\,\|\,\widehat P_\ell)
=\KL(P_{\ell+1}\,\|\,\widehat P_{\ell+1})
+\KL(K_\ell^*\,\|\,\widehat K_\ell|P_{\ell+1}).
\]
Using this identity iteratively and averaging over $S_n$ gives
\begin{equation}
\begin{aligned}
R_{\mathrm{res}}(n)
&=\E_{S_n}\KL(P_{N,\kappa}\,\|\,\widehat P_0)\\
&=\E_{S_n}\KL(P_{L-1}\,\|\,\widehat P_{L-1})
+\sum_{\ell=0}^{L-2}
\E_{S_n}\KL(K_\ell^*\,\|\,\widehat K_\ell| P_{\ell+1}).
\end{aligned}
\label{eq:hierarchy-kl-chain}
\end{equation}

Let $O_\ell$ and $E_\ell$ denote the odd and even coordinates of
$X^{(\ell)}$, respectively. The retained vector after decimation is
$O_\ell=X^{(\ell+1)}$. By \cref{prop:dec-local}, the target distribution at
level $\ell$ is $P_\ell=P_{m_\ell,\kappa_\ell}$. Therefore, the factorization
\eqref{eq:ising-even-given-odd} gives the true reverse channel
$K_\ell^*$, which copies $O_\ell$ and samples $E_\ell$ using the local
conditionals $q_{\kappa_\ell}$ defined in \eqref{eq:ising-local-conditional}.
Algorithm~\ref{alg:decimation-local} constructs $\widehat K_\ell$ by
the same rule with $\widehat\kappa_\ell$ in place of $\kappa_\ell$.
The transformed dataset $S_{n,\ell}$ contains $n$ independent configurations from
$P_{m_\ell,\kappa_\ell}$. Hence \cref{lem:one-table} applies with
$(m,\theta)=(m_\ell,\kappa_\ell)$ and gives
\[
\E_{S_n}[(\widehat\kappa_\ell-\kappa_\ell)^2]
=\frac{1}{nJ_{E_\ell|O_\ell}(\kappa_\ell)}+o(n^{-1}).
\]
It also gives the third-moment bound required by
\cref{lem:ising-conditional-kl-remainder}.
The conditional KL term averages over the distribution $P_{\ell+1}$ of
the retained coordinates under the target, which also governs the odd
coordinates in the training data.
Consequently, the same conditional Fisher information appears in both the
estimation bound and the KL expansion and cancels out. Applying
\cref{lem:ising-conditional-kl-remainder,lem:one-table} gives
\[
\begin{aligned}
\E_{S_n}\KL(K_\ell^*\,\|\,\widehat K_\ell|P_{\ell+1})
&=\tfrac12 J_{E_\ell|O_\ell}(\kappa_\ell)\,
  \E_{S_n}[(\widehat\kappa_\ell-\kappa_\ell)^2]+o(n^{-1})\\
&=\frac{1}{2n}+o(n^{-1}).
\end{aligned}
\]
For the terminal pair, both the true and learned distributions have the
same uniform marginal on the odd coordinate. Let $K_t$ denote the conditional distribution
of the even coordinate given the odd coordinate under $P_{2,t}$.
The KL chain rule therefore gives
\[
\KL(P_{L-1}\,\|\,\widehat P_{L-1})
=\frac12\sum_{u\in\{-1,+1\}}
\KL\!\left(K_{\kappa_{L-1}}(\cdot|u)
\,\middle\|\,K_{\widehat\kappa_{L-1}}(\cdot|u)\right).
\]
The same conditional KL expansion and estimation bound
(\cref{lem:ising-conditional-kl-remainder,lem:one-table}), applied at
$(m,\theta)=(2,\kappa_{L-1})$, give $1/(2n)+o(n^{-1})$ for the
expected terminal contribution.
Adding this term to the $L-1$ reverse-step terms in
\eqref{eq:hierarchy-kl-chain} gives the stated risk. Note that linearity of expectation is valid even though
all $L$ interaction estimates come from the same training configurations.
\end{proof}

The multiresolution coefficient $C_{\mathrm{res}}=(\log_2N)/2$ in
\eqref{eq:Rdec} is independent of the interaction strength. Comparing it
with the static coefficient $C_{\mathrm{stat}}(\kappa)$ determines when
training across scales reduces sample complexity.

\begin{corollary}
\label[corollary]{cor:static-dec-criterion}
 The coefficient $C_{\mathrm{stat}}(\kappa)$ is continuous and strictly
increasing on $[0,\infty)$. At zero interaction,
\begin{equation*}
C_{\mathrm{stat}}(0)=\frac12<\frac{\log_2 N}{2}=C_{\mathrm{res}}.
\end{equation*}
In the strong-interaction limit,
\begin{equation*}
\lim_{\kappa\to\infty}C_{\mathrm{stat}}(\kappa)
=\frac{N-1}{2}>\frac{\log_2 N}{2}=C_{\mathrm{res}}.
\end{equation*}
Consequently, there is a unique interaction threshold $\kappa_N^*\in(0,\infty)$ such that
$C_{\mathrm{stat}}(\kappa_N^*)=C_{\mathrm{res}}$.
Below the threshold, we have $C_{\mathrm{stat}}(\kappa)<C_{\mathrm{res}}$, and
above it, we have $C_{\mathrm{stat}}(\kappa)>C_{\mathrm{res}}$.
Moreover, $C_{\mathrm{stat}}(\kappa)/C_{\mathrm{res}}\to(N-1)/\log_2 N$
as $\kappa\to\infty$.
\end{corollary}

The proof is given in \cref{sec:risk-coefficient-monotonicity}.

\begin{figure}[h]
\centering
\includegraphics[width=0.85\linewidth]{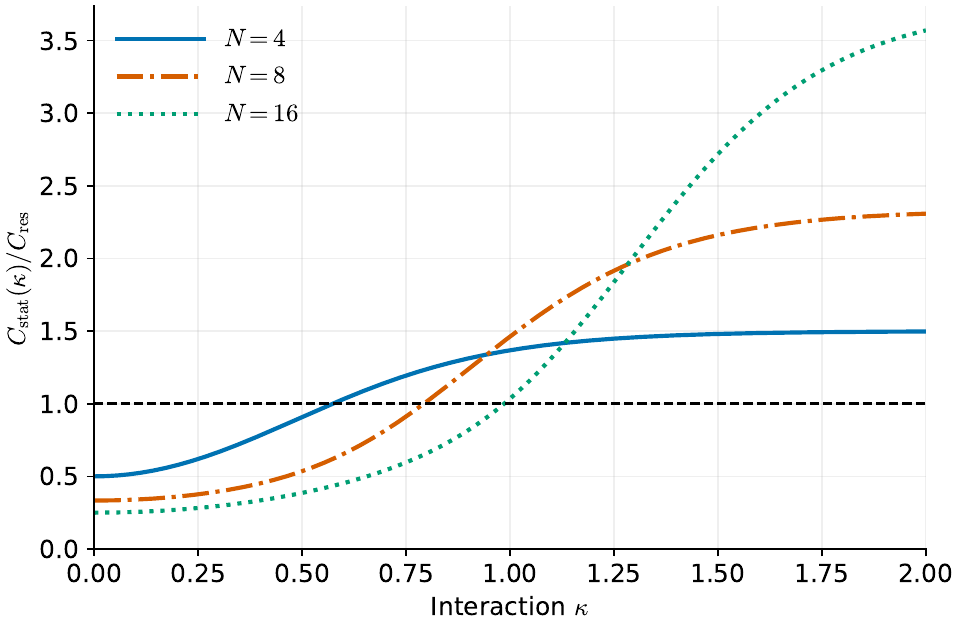}
\caption{Ratio $C_{\mathrm{stat}}(\kappa)/C_{\mathrm{res}}$ of the
leading risk coefficients for data dimensions $N=4,8,16$, with
$C_{\mathrm{res}}=(\log_2N)/2$. Values above the dashed line at one
indicate lower asymptotic sample complexity for the multiresolution path;
values below one indicate lower asymptotic sample complexity for the static path. Each curve crosses the
dashed line at its interaction threshold $\kappa_N^*$, which increases
with $N$ for the dimensions shown.}
\label{fig:risk-coefficient-ratio}
\end{figure}

\Cref{fig:risk-coefficient-ratio} plots
$C_{\mathrm{stat}}(\kappa)/C_{\mathrm{res}}$ against $\kappa$ for data
dimensions $N=4,8,16$.

The preceding corollary identifies when the multiresolution path improves
the leading KL risk coefficient at fixed dimension $N$. We now examine how
the required interaction strength changes as the dimension increases.

\begin{proposition}
\label[proposition]{prop:threshold-dimension-growth}
Let $\kappa_N^*$ be the interaction threshold defined in
\cref{cor:static-dec-criterion}. As $N\to\infty$,
\[
\kappa_N^*
=\frac12\log(2\log_2 N)+o(1)
\sim\frac12\log\log N.
\]
\end{proposition}

The proof is in Appendix~\ref{sec:risk-coefficient-monotonicity}.
This result implies that for any fixed finite interaction $\kappa$, the static path has
the smaller leading KL risk coefficient for all sufficiently large $N$.
Thus, the interaction must also grow with dimension for the multiresolution path
advantage to persist. However, the threshold grows only doubly
logarithmically in $N$.

\begin{remark}
\label[remark]{rem:all-local-triples}
The multiresolution path advantage also persists when we replace $\LocalLearner$
on both paths with a learner that pools local triples centered at \emph{all}
coordinates (and not just even-indexed ones). Adding one to each of the agreement and disagreement counts
gives a Laplace-smoothed maximum pseudolikelihood estimator. The overlap
between these triples changes the leading risk coefficients, denoted by
$C_{\mathrm{stat}}^{\mathrm{all}}(\kappa)$ and
$C_{\mathrm{res}}^{\mathrm{all}}(\kappa)$. At zero interaction, their ratio
$C_{\mathrm{stat}}^{\mathrm{all}}(0)/C_{\mathrm{res}}^{\mathrm{all}}(0)$
equals $1/\log_2 N<1$, and the static path has the smaller leading KL risk
coefficient. However, Appendix~\ref{sec:all-local-triples} shows that
\[
\lim_{\kappa\to\infty}
\frac{C_{\mathrm{stat}}^{\mathrm{all}}(\kappa)}
     {C_{\mathrm{res}}^{\mathrm{all}}(\kappa)}
=\frac{N-1}{\log_2 N+1}.
\]
Thus, for $N\ge8$, the multiresolution path still has the smaller leading
KL risk coefficient at sufficiently strong interaction, and this limiting
ratio grows without bound with $N$.\end{remark}

\subsection{A Sample Complexity Criterion for Deterministic Hierarchies}
\label{sec:abstract-hierarchical-risk}

The preceding comparison uses scalar-parameter models for the reverse channels
and the terminal distribution. Their estimation errors have leading
mean-square coefficients given by inverse Fisher information. The decimation transformation used in the multiresolution path is also deterministic. We now extend
this calculation to other target distributions and deterministic hierarchical
paths, under explicit assumptions on the model families and the common
learning algorithm.

Let $\{P_u:u\in\Theta\}$ be a one-parameter family on a finite state space,
with target distribution $P_\theta$. In the framework of
\cref{sec:building-block}, we choose a hierarchical path consisting of
$T\ge1$ deterministic maps $D_t$, with $X_0\sim P_\theta$ and
$X_{t+1}=D_t(X_t)$ for $t=0,\ldots,T-1$. Let $P_{X_t}$ denote the distribution
of $X_t$ under the target $P_\theta$.

For $t<T$, let $K_t(\cdot|y;k)$ be a family of conditional distributions
with scalar parameter $k$. We assume that, for each retained state $y$,
all distributions in this family have the same support, contained in
$\{x:D_t(x)=y\}$. For every target
parameter $u$ near $\theta$, assume that the exact reverse channel under
$P_u$, given $X_{t+1}=y$, is $K_t(\cdot|y;\kappa_t(u))$.
At the terminal level, let $K_T(\cdot;k)$ be a family of unconditional
distributions on $\mathcal X_T$. Assume that the distribution of $X_T$
under $P_u$ is $K_T(\cdot;\kappa_T(u))$.
We assume $\kappa_0(u)=u$ at the original level.

We use the same learner and the same $n$ independent original samples
on the static and hierarchical paths. At each level of the hierarchy,
the learner returns a joint model with estimated parameter
$\widehat\kappa_t$. For $t<T$, conditioning this model on $D_t(X_t)=y$
gives $\widehat K_t(\cdot|y):=K_t(\cdot|y;\widehat\kappa_t)$. Generation starts from the learned terminal
distribution $\widehat P_T:=K_T(\cdot;\widehat\kappa_T)$ and applies
these reverse channels. On the static path, the learner uses the same
original-scale estimate $\widehat\kappa_0$, and the sampler generates
from $P_{\widehat\kappa_0}$.

The Fisher information of the target family at $\theta$ is
$J_{X_0}(\theta)$. For $t<T$, let
$J_{X_t|X_{t+1}}(\kappa_t(\theta))$ be the conditional Fisher information
of $K_t(\cdot|y;k)$ about its parameter $k$, evaluated at
$k=\kappa_t(\theta)$, and averaged over the retained state
$y\sim P_{X_{t+1}}$, as in \cref{sec:information-tools}. In this definition,
the averaging distribution $P_{X_{t+1}}$ is held fixed as $k$ varies.
Similarly, let $J_{X_T}(\kappa_T(\theta))$ denote the Fisher information
of the terminal family $K_T(\cdot;k)$, evaluated at $k=\kappa_T(\theta)$.
We assume that all true parameters are interior points of the parameter set and these Fisher information
values are positive and finite.

As in \cref{sec:gibbs-risk}, we consider a learning algorithm $\Learn$
that uses conditional maximum-likelihood-type estimation for the
reverse-channel parameters, allowing smoothing when needed as in $\LocalLearner$.
Under suitable regularity and moment conditions, this gives mean-square
error expansions governed by inverse conditional Fisher information, as
established for $\LocalLearner$ in \cref{lem:one-table}.
Here we assume the following expansions for the reverse-channel parameters
and the terminal-model parameter:
\begin{align}
\E[(\widehat\kappa_t-\kappa_t(\theta))^2]
&=\frac{1}{nJ_{X_t|X_{t+1}}(\kappa_t(\theta))}+o(n^{-1}),
\qquad 0\le t<T,
\label{eq:hier-reverse-estimation}\\
\E[(\widehat\kappa_T-\kappa_T(\theta))^2]
&=\frac{1}{nJ_{X_T}(\kappa_T(\theta))}+o(n^{-1}).
\label{eq:hier-terminal-estimation}
\end{align}

\begin{remark}
In general, learning from local conditional distributions is not necessarily equivalent to
maximizing a conditional likelihood. For example, in the Ising setting,
pooling local training triples centered at \emph{all coordinates}, rather than only
the even-indexed coordinates, leads to pseudolikelihood-based estimation.
Unlike the conditional likelihood of the even coordinates given the odd ones,
this product of local conditional probabilities does not necessarily define a normalized
probability distribution.
The resulting estimator's asymptotic variance generally
involves Godambe information rather than Fisher information, and the inverse
Fisher information expansions \eqref{eq:hier-reverse-estimation} and
\eqref{eq:hier-terminal-estimation} may not hold
\citep[Sections~2.2--2.3]{varin2011}.
Appendix~\ref{sec:all-local-triples} calculates the resulting estimation
error and KL risks for the Ising example with a learner that uses all local triples.
\end{remark}

Assume the regularity conditions of \cref{lem:local-kl-fisher} hold for
the joint families at the original and terminal levels and for every
reverse conditional family. At the corresponding learned parameters,
we additionally assume that the expected absolute remainder in each
quadratic KL expansion is $o(n^{-1})$.

\begin{proposition}
\label[proposition]{thm:abstract-hierarchical}
Under the assumptions above, including the estimation identities
\eqref{eq:hier-reverse-estimation} and \eqref{eq:hier-terminal-estimation},
the hierarchical and static paths using $\Learn$ have KL risks
\begin{equation}
\label{eq:abstract-Rmulti}
R_{\mathrm{hier}}(n):=\E\KL(P_\theta\,\|\,\widehat P)
=\frac{T+1}{2n}+o(n^{-1}),
\end{equation}
and
\begin{equation}
\label{eq:abstract-Rstat}
R_{\mathrm{stat}}(n):=\E\KL(P_\theta\,\|\,P_{\widehat\kappa_0})
=\frac{1}{n}\biggl(\frac{J_{X_0}(\theta)}{2J_{X_0|X_1}(\theta)}\biggr)+o(n^{-1}),
\end{equation}
where $\widehat P$ is the hierarchical sampler's output distribution
conditional on training.
\end{proposition}

\begin{proof}
The support condition ensures that applying $D_t$ to a state generated by
the reverse channel returns its input state. Because the hierarchy is
deterministic, the original configuration determines every subsequent level
under both the target and generated distributions. Therefore, the same level-by-level
KL chain rule used in the proof of \cref{thm:dec-risk} gives
\[
R_{\mathrm{hier}}(n)
=\E\KL(P_{X_T}\,\|\,\widehat P_T)
+\sum_{t=0}^{T-1}\E\KL(K_t^*\,\|\,\widehat K_t|P_{X_{t+1}}),
\]
where $K_t^*(\cdot|y):=K_t(\cdot|y;\kappa_t(\theta))$.
By \cref{lem:local-kl-fisher} and the assumed control over the remainder terms, each
expected KL contribution is one-half its Fisher information times the
corresponding mean-square error, up to $o(n^{-1})$. The estimation
assumptions therefore give $1/(2n)+o(n^{-1})$ for each of the $T$ reverse
steps and the terminal model, proving \eqref{eq:abstract-Rmulti}.
On the static path, the joint KL expansion uses $J_{X_0}(\theta)$,
while estimation accuracy is governed by $J_{X_0|X_1}(\theta)$, giving
\eqref{eq:abstract-Rstat}.
\end{proof}

Comparing the leading coefficients, the hierarchical path has lower
asymptotic sample complexity precisely for those $\theta$ such that
$J_{X_0}(\theta)/J_{X_0|X_1}(\theta)>T+1$.
This ratio measures the joint Fisher information relative to the conditional
Fisher information governing estimation at the original level. Hierarchical
learning is advantageous when the ratio exceeds the number of learned
models, $T+1$.

For Ising decimation, $T=\log_2N-1$, $\theta=\kappa$, and
$J_{X_0|X_1}(\theta)=J_{E|O}(\kappa)$. The criterion therefore holds
precisely above the interaction threshold established in
\cref{cor:static-dec-criterion}.

\section{The Discrete Diffusion Path}
\label{sec:population}

We now return to our Ising example and study $\LocalLearner$ on the discrete
diffusion path. Unlike decimation, independent coordinate flips do not necessarily
preserve the nearest-neighbor Ising family. \Cref{sec:isotropic-pop}
establishes this loss of locality at intermediate noise levels with a lower bound on conditional mutual information.
\Cref{sec:isotropic-endpoint} then gives a separate lower bound on the
generated distribution's KL risk, showing that sufficiently strong
interaction $\kappa$ yields a nonvanishing risk for each fixed positive terminal
time $T$, uniformly over training sample size $n$.

\subsection{Loss of Locality at Intermediate Noise Levels}
\label{sec:isotropic-pop}

Let $Y\sim P$ be a binary random vector on a cycle of length $N\ge4$,
with $P$ strictly positive. For the cycle graph $G$, the neighborhood
from \cref{sec:locality-mrf} is $\partial_G i=\{i-1,i+1\}$, with cyclic
indices. We quantify departures from the locality
condition in \eqref{eq:target-locality} by the \emph{locality loss}
\begin{equation*}
\cL_P(i):=I_P\!\left(Y_i;Y_{[N]\setminus(\{i\}\cup\partial_G i)}
\,\middle|\, Y_{\partial_G i}\right).
\end{equation*}
This quantity measures the additional information about $Y_i$ supplied by coordinates
beyond its two neighbors, given the values of those neighbors. It is zero
at every coordinate precisely when $P$ has the nearest-neighbor Markov
property defined in \cref{sec:locality-mrf}.

We now take $P=\nu_\alpha$, the distribution at noise level $\alpha$
along the discrete diffusion path, obtained by independently flipping each
coordinate of $X\sim P_{N,\kappa}$ with probability $\alpha/2$, and let
$Y\sim\nu_\alpha$.
For fixed $N$ and $\kappa$, let $\cL_\alpha:=\cL_{\nu_\alpha}(i)$,
which is independent of $i$ by invariance under cyclic shifts.

The distribution $\nu_\alpha$ is invariant under reflection, which reverses
the order around the cycle while fixing coordinate $i$, and under
simultaneous negation of all coordinates. When the neighbors disagree,
reflection followed by simultaneous negation preserves their values and
reverses the center value. The two center values therefore have equal
conditional probabilities. When the neighbors agree, simultaneous negation
reverses their common value while preserving whether the center agrees with
them. The agreement probability is therefore the same for either common
neighbor value. This probability is
\[
p_{\nu_\alpha}
:=\nu_\alpha(Y_{i}=Y_{i-1}|
Y_{i-1}=Y_{i+1}),
\]
which $\LocalLearner$ estimates in line~\ref{algline:smoothed-agreement}
of Algorithm~\ref{alg:locallearner}. Hence, for $a,b,c\in\{-1,+1\}$,
\[
\nu_\alpha(Y_{i}=b|Y_{i-1}=a,Y_{i+1}=c)
=
\begin{cases}
\tfrac12, & a=-c,\\
p_{\nu_\alpha}, & a=c=b,\\
1-p_{\nu_\alpha}, & a=c=-b.
\end{cases}
\]
These three probabilities can be represented exactly by the local
conditional family used by $\LocalLearner$. Substituting the limiting
interaction $\theta_{\nu_\alpha}=\tfrac14\log[p_{\nu_\alpha}/(1-p_{\nu_\alpha})]$
into $q_\theta$ in \eqref{eq:ising-local-conditional-cases} reproduces the three
probabilities above. Thus $q_{\theta_{\nu_\alpha}}$ exactly represents
$\nu_\alpha(Y_{i}\in\cdot|Y_{\partial_G i})$.

Although $\LocalLearner$ can represent the two-neighbor conditional distribution exactly,
the remaining coordinates may still provide additional information about
$Y_i$. We next show that this occurs whenever $\kappa>0$ and $0<\alpha<1$ by
establishing a positive lower bound on $\cL_\alpha$. To obtain this bound,
we first use the following consequence of Pinsker's inequality
(\cref{lem:pinsker}), which relates conditional mutual information to the
mean conditional covariance.

\begin{lemma}
\label[lemma]{lem:cmi-cond-cov}
For any binary random variables $A,B\in\{-1,+1\}$ and any finite-valued random variable $Z$, we have
\begin{equation*}
I(A;B| Z)
\ge\frac12\left(\E_Z[\operatorname{Cov}(A,B| Z)]\right)^2.
\end{equation*}
\end{lemma}

The proof is in Appendix~\ref{sec:proof-isotropic-locality}.
We apply this lemma with $A=Y_1$, $B=Y_3$, and $Z=(Y_N,Y_2)$.
Since coordinate $3$ lies outside the two neighbors of coordinate $1$,
the conditional mutual information $I(Y_1;Y_3|Y_N,Y_2)$ is a lower bound
on the locality loss $\cL_\alpha$. Let
\[
c_N(\kappa):=\frac{\tanh^2\kappa+\tanh^{N-2}\kappa}{1+\tanh^N\kappa}.
\]
This is the target correlation $C_2$ in \eqref{eq:cycle-correlation-derived}
and is independent of the noise level $\alpha$. For $N\ge4$ and finite
$\kappa\ge0$, it lies in $[0,1)$ and is positive when $\kappa>0$.
With $N$ and $\kappa$ fixed, we denote the following lower bound by
$\underline{\cL}_\alpha$.

\begin{proposition}
\label[proposition]{prop:iso-cmi-positive}
For $N\ge4$, finite $\kappa\ge0$, and $\alpha\in[0,1]$, the locality loss satisfies
\begin{equation}
\cL_\alpha
\ge\underline{\cL}_\alpha
:=\frac{c_N(\kappa)^2}{2}\left(
\frac{(1-\alpha)^2[1-(1-\alpha)^2]}{1+c_N(\kappa)(1-\alpha)^2}
\right)^2.
\label{eq:positive-radius-one-cmi}
\end{equation}
\end{proposition}

The proof is in Appendix~\ref{sec:proof-isotropic-locality}.

The lower bound implies a strictly positive locality loss when $\kappa>0$ and $0<\alpha<1$.
Thus, at intermediate noise levels and positive interaction,
the two-neighbor conditional distribution learned by $\LocalLearner$
converges to the true one as $n\to\infty$, but the remaining coordinates
provide additional information about $Y_i$ beyond its two neighbors.
At $\alpha=0$, the target
Ising distribution has the nearest-neighbor Markov property. At
$\alpha=1$, the corrupted distribution is
$\nu_1=\Unif(\{-1,+1\}^N)$; therefore its coordinates are independent
and $\nu_1$ satisfies locality. Thus the locality loss
vanishes at both endpoints, in agreement with the lower bound, which also
vanishes there. When $\kappa=0$, the random variables remain
independent throughout the entire path; therefore the locality loss vanishes at every noise level.

\begin{figure}[h]
\centering
\includegraphics[width=0.85\linewidth]{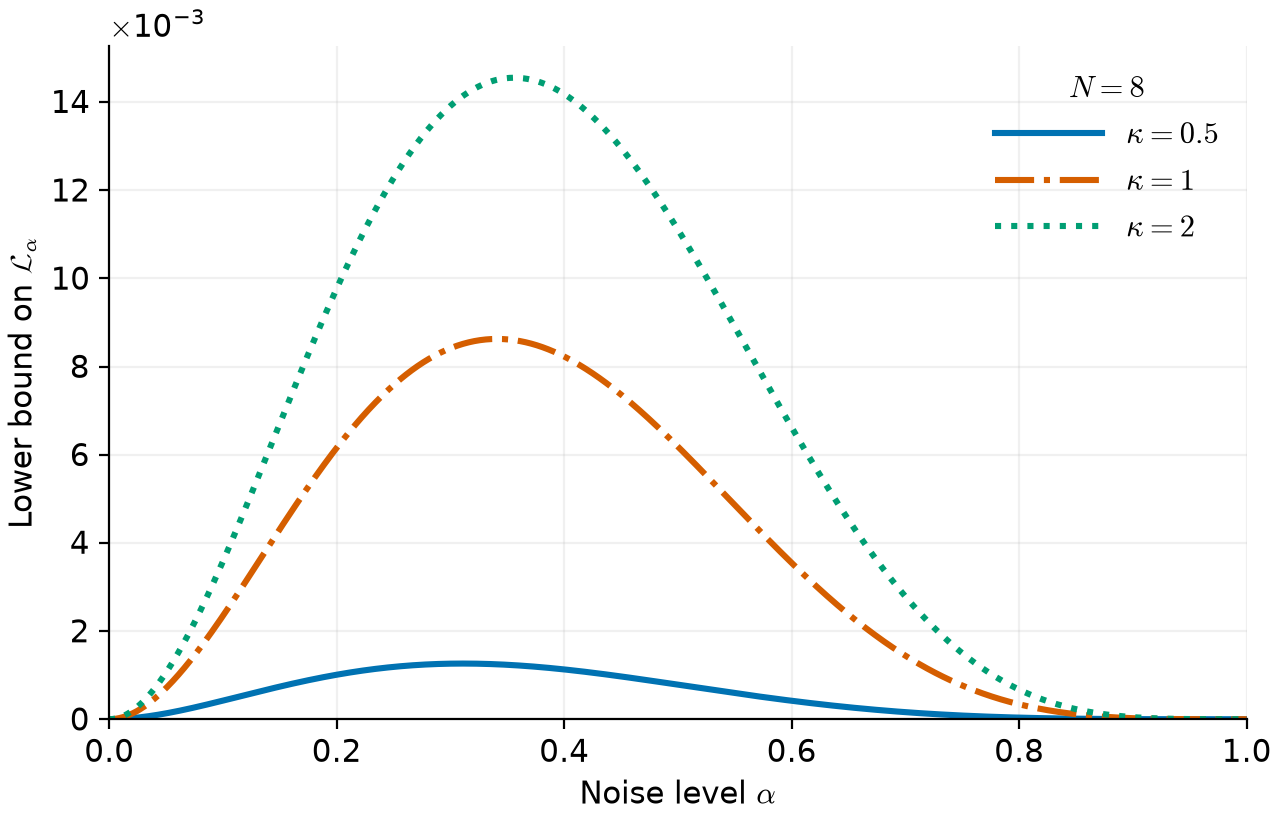}
\caption{The lower bound $\underline{\cL}_\alpha$ in
\cref{prop:iso-cmi-positive} for fixed dimension $N=8$ and interaction
strengths $\kappa=0.5,1,2$. Each interaction strength, and hence the target
correlation $c_N(\kappa)$, is held fixed as the noise level $\alpha$ varies
from zero to one.}
\label{fig:locality-lower-bound}
\end{figure}

For fixed $N$ and $\kappa>0$, the lower bound
$\underline{\cL}_\alpha$ rises from zero at $\alpha=0$ to a single
peak at an intermediate noise level, then falls to zero at $\alpha=1$,
as illustrated in \cref{fig:locality-lower-bound}.

\subsection{Nonvanishing KL Risk}
\label{sec:isotropic-endpoint}

\Cref{sec:isotropic-pop} shows that, under the corrupted distribution $\nu_{\alpha}$
at intermediate noise levels and positive interaction strength,
coordinates beyond the two nearest neighbors provide additional information
about a coordinate even after those neighbors are known. This loss of
locality suggests a possible contribution to the KL risk of the discrete diffusion path. However, this does
not by itself prove positive KL risk, because errors introduced at
different levels during generation might offset one another. Note that the common analysis method of using the data-processing inequality \citep[Theorem~2.17]{polyanskiywu2025} and comparing the full generation
trajectories does not resolve this issue, since it gives an \emph{upper} bound on the output KL
divergence, whereas we need a \emph{lower} bound.

We instead show a separation between the target distribution and the learned sampler distribution by comparing the probabilities that they assign to a carefully chosen configuration. To state the resulting KL risk lower bound, we first introduce two quantities.

Fix a cycle length $N$ divisible by four and a finite terminal time
$T>0$. The terminal flip probability derived in the discrete diffusion
setting of \cref{sec:threeway} is $p_T:=\alpha(T)/2=(1-e^{-T})/2$.
Define $c_{N,T}:=2^{-N}e^{-NT/2}[p_T(1-p_T)]^{N/4}$.

\begin{theorem}
\label{thm:Bpositive}
For every finite $\kappa\ge0$ and every $n\ge1$, the KL risk
of the discrete diffusion path satisfies
\begin{equation}
\label{eq:Biso-lower}
R_{\mathrm{diff}}(n)
:=\E\!\left[\KL(P_{N,\kappa}\,\|\,\widehat P_0^{\mathrm{diff}})\right]
\ge 2\left(c_{N,T}-\tfrac12e^{-N\kappa}\right)_+^2.
\end{equation}
In particular, if
$\kappa>N^{-1}\log(1/(2c_{N,T}))$, then
$\inf_{n\ge1}R_{\mathrm{diff}}(n)>0$.
\end{theorem}

The proof uses a configuration that is unlikely under the target
distribution as $\kappa\to \infty$ but retains positive probability under the learned
sampler. Specifically, we use
\[
x^\star=(+1,+1,-1,-1,\ldots,+1,+1,-1,-1),
\]
whose probability under the target distribution is at most
$\tfrac12e^{-N\kappa}$. The special property of $x^\star$ is that at every coordinate of $x^\star$, the two neighboring
values disagree. Therefore, each learned reverse flip rate equals $1/2$,
independent of the training data. Conditioned on starting at $x^\star$, the probability of
making no flips throughout generation is therefore $e^{-NT/2}$ and is independent of $\kappa$.
Independent corruption and Laplace smoothing in Algorithm~\ref{alg:locallearner}
ensure that the probability of initializing generation at $x^\star$ is
bounded below by a positive constant depending only on $N$ and
$T$. Combining this bound with the probability of remaining at $x^\star$
throughout generation gives $\Pp(\widehat Y(0)=x^\star)\ge c_{N,T}$.
Pinsker's inequality then converts the difference between the probabilities
of $x^\star$ under the target distribution and the learned sampler into
the stated KL risk bound. The full proof is in
Appendix~\ref{sec:proof-diffusion-risk}.

\begin{remark}
\label[remark]{rem:diffusion-rate-schedule}
The constant flip rate $1/2$ is not essential to this argument.
Suppose every coordinate flips independently at a deterministic
rate $c(s)\ge0$, with
$0<A_T:=\int_0^T c(s)\,\mathrm{d}s<\infty$.
The same lower bound holds with $T$ replaced by $2A_T$.
In this case, the terminal flip probability is $(1-e^{-2A_T})/2$, and the
probability of making no jump from $x^\star$ during generation is
$e^{-NA_T}$. The remaining steps of the proof in Appendix~\ref{sec:proof-diffusion-risk} are unchanged.
Thus the bound depends on the time-dependent flip rate $c(s)$
only through its integral $A_T$.
\end{remark}

For the static path, efficient joint-likelihood estimation reduces the
leading KL risk coefficient (\cref{rem:joint-likelihood-benchmark}). We now
examine whether using the full joint likelihood also removes this diffusion path
limitation. To exclude finite-sample estimation error, we consider a population
version of the sampler. Instead of applying the learner to transformed
datasets and reusing its output while those datasets remain unchanged, we
maximize the \emph{full population log-likelihood}, which is the expected
joint log-likelihood under the true corrupted distribution at each time.

\begin{corollary}
\label[corollary]{cor:population-joint-diffusion}
For fixed $N$ and $T$ as in \cref{thm:Bpositive}, suppose that at each time
$s\in[0,T]$, we choose
\[
\theta_s^{\mathrm{ML}}
:=\operatorname*{arg\,max}_{\theta\in\mathbb R}
\E_{Y\sim\nu_{\alpha(s)}}[\log P_{N,\theta}(Y)].
\]
We initialize generation from $P_{N,\theta_T^{\mathrm{ML}}}$ and use
$P_{N,\theta_s^{\mathrm{ML}}}$ to define the reverse jump rates.
Then the KL risk remains bounded away from zero for sufficiently strong
target interaction $\kappa$.
\end{corollary}

The proof is in Appendix~\ref{sec:proof-diffusion-risk}.

This shows that the strictly positive KL risk lower bound is not solely
a consequence of conditional-likelihood estimation in $\LocalLearner$:
a positive lower bound also holds under full population likelihood
within the same restricted Ising family.
The limitation therefore concerns the use of this model family to
construct reverse transitions along the discrete diffusion path,
even when its parameters are chosen by full population likelihood.

\section{Discussion}
\label{sec:discussion}

Our results show that training a fixed learning algorithm on transformed
versions of the same data and combining the learned models during generation
can substantially improve sample complexity. For binary data on a cycle,
our locality and symmetry assumptions lead to the one-parameter Ising
family. This setting illustrates why the choice of path matters: its
benefit depends on how the path transforms the target's dependence
structure relative to the learner's capabilities, and on the strength
of that dependence.

Learning from intermediate representations may help a restricted algorithm
capture relationships in the data, but it also introduces additional
sources of estimation error.
Transforming the data creates no additional information about the target
distribution; its benefit lies in providing representations that make different
relationships in the data accessible to a restricted learner. In the multiresolution setting of
\cref{sec:threeway}, coordinates that become neighbors at coarser scales
can be far apart on the original cycle. The same local algorithm therefore
learns from correlations over progressively larger distances. This is also
related to multiresolution representations of images: local relationships at
coarser resolutions can capture dependencies over larger regions of the
original image.

As we showed
through the risk comparison in \cref{sec:finite-n}, the benefit of these
representations can outweigh the errors introduced by learning several
models from the same data. Preserving the Ising family along the multiresolution path makes the
learning problems correctly specified, but whether this reduces sample
complexity also depends on the interaction strength. \Cref{cor:static-dec-criterion} identifies an interaction
threshold above which the multiresolution sampler has a lower leading KL risk term
than the static sampler, with the comparison reversed below the threshold.
The advantage can be substantial: the ratio of the leading KL risk terms
approaches $(N-1)/\log_2N$ as the interaction strength increases, and this
reduction factor grows without bound with dimension $N$.

However, the benefit depends not only on the strength of dependence in the data, but also on the choice of scale path. Spatial resolution and noise level provide different notions
of scale. As \cref{fig:corruption-paths} illustrates, both paths
simplify our Ising target distribution: continued decimation reaches a uniform distribution
on one coordinate, whereas discrete diffusion approaches a uniform distribution over
all configurations in the original dimension.
As we showed in \cref{sec:isotropic-pop}, the locality loss of the discrete diffusion path is strictly
positive whenever $\kappa>0$ and $0<\alpha<1$: coordinates beyond the two
neighbors of any coordinate provide additional information even after those neighbors are known.
This occurs even though the two-neighbor conditional distribution
learned by $\LocalLearner$ converges to the true one as $n\to\infty$.

\Cref{thm:Bpositive} establishes that the resulting limitation can persist
in the generated distribution. For each fixed cycle length divisible by
four and positive finite terminal time, sufficiently strong interaction
gives a positive KL risk bound uniform over training sample size.
\Cref{cor:population-joint-diffusion} further shows that this obstruction
persists when the Ising models maximize the full population likelihood.
The diffusion result therefore reflects a limitation of using the
learner's restricted model family to construct reverse transitions
along this path, rather than solely the estimation efficiency
of $\LocalLearner$.

These results suggest designing multiscale paths that expose dependencies
in the target distribution in forms that a restricted learner can
represent and estimate effectively. Whether this improves sample complexity
depends on the balance between using the available information in the training dataset more
effectively and introducing estimation errors across different levels.

Our general framework in \cref{sec:building-block} formulates a controlled
comparison to give precise meaning to the question of whether multiscale
learning can reduce sample complexity.
An unrestricted static learner can implement an entire multiscale procedure
as a single algorithm mapping a dataset to a generated distribution.
Multiscale learning therefore cannot outperform the best unrestricted
static learner. We instead hold the learning algorithm $\Learn$ and the
original training samples fixed while varying the path, including the static
path. This comparison isolates whether applying the same algorithm to
transformed representations and combining its learned models during generation
helps it use the data more effectively. The comparison concerns statistical sample complexity; we assume exact sampling or MCMC sampling at stationarity to exclude error from incomplete mixing.

The framework also provides a basis for extensions beyond the Ising comparison.
In \cref{thm:abstract-hierarchical}, we analyzed deterministic hierarchies
with scalar-parameter models, giving a criterion for when learning across
levels has a smaller leading KL risk coefficient than learning only at the
original level. Under its estimation and regularity assumptions,
this result extends the comparison beyond the particular spatial structure
of the Ising cycle. In our comparison of the three paths for the Ising target,
models are trained separately at each level, whereas diffusion
model implementations commonly share parameters through a single
time-conditioned network \citep{ho2020}. The multiresolution path advantage
therefore arises even without joint training across levels; how parameter
sharing changes the comparison remains a separate question.
Appendix~\ref{sec:conditional-generation} examines how the multiresolution
path extends to generation conditioned on noisy observations.
This extension requires a more flexible learner to account for the observations.

\appendix
\section*{Appendix}
\section{Properties of the Ising Family}
\label{sec:ising-structure-proofs}

In this appendix, we provide proofs for the properties of the Ising family used in \cref{sec:threeway}.

\begin{proof}[Proof of \cref{prop:local-binary-characterization}]
We first prove the ``only if'' direction. Assume that $P$ is invariant
under cyclic shifts and satisfies \eqref{eq:target-locality}.
For a cycle of length $N\ge4$, the maximal cliques are its edges.
Based on the Hammersley--Clifford theorem (\cref{thm:hammersley-clifford}),
$P$ factors over these edges.
Any function of $(a,b)\in\{-1,+1\}^2$ can be written as
$c+ua+vb+wab$, with coefficients obtained by taking sums and differences
of its values at the four possible input pairs. Applying this expansion
to the logarithm of each factor associated with an edge and collecting terms gives
\[
\log P(x)=c+\sum_{i=1}^N\eta_i x_i+\sum_{i=1}^N\theta_i x_ix_{i+1}.
\]
Since $P$ is invariant under cyclic shifts, averaging this identity over all
$N$ rotations of $x$ leaves $\log P(x)$ unchanged. Note that each coordinate appears
once with each $\eta_i$, and each edge once with each $\theta_i$. Thus, every
coordinate has coefficient $\eta:=N^{-1}\sum_i\eta_i$ and every edge has
coefficient $\theta:=N^{-1}\sum_i\theta_i$. Exponentiating the resulting identity gives
\eqref{eq:local-binary-general}.

Conversely, the distribution in \eqref{eq:local-binary-general} is strictly
positive and invariant under cyclic shifts. Given the other coordinates,
the conditional probability of $X_i=b$ is proportional to
$\exp\{b[\eta+\theta(x_{i-1}+x_{i+1})]\}$; thus it depends only on its two
neighbors. Equivalently, the conditional mutual information between $X_i$
and the remaining random variables, given its two neighbors, is zero.

Moreover, negating all coordinates preserves every product $x_ix_{i+1}$
and reverses the sign of $\sum_i x_i$. Thus $\eta=0$ gives $P(x)=P(-x)$,
and conversely, equality of the probabilities of the all $+1$ and all $-1$
configurations forces $\eta=0$.
\end{proof}

\begin{proof}[Proof of \cref{prop:dec-local}]
We prove closure by induction over the levels. The initial distribution is
$P_0=P_{N,\kappa}$. Fix $\ell\in\{0,\ldots,L-2\}$ and assume that
$X^{(\ell)}\sim P_{m_\ell,\kappa_\ell}$. Set $\theta=\kappa_\ell$.
Let $O_j=X^{(\ell)}_{2j-1}$ be the retained odd coordinates and
$E_j=X^{(\ell)}_{2j}$ the deleted even coordinates, for
$j=1,\ldots,d$, where $d=m_\ell/2=m_{\ell+1}$.
Thus $E_j$ lies between $O_j$ and $O_{j+1}$, with $O_{d+1}=O_1$.
Let $o=(o_1,\ldots,o_d)$ and $e=(e_1,\ldots,e_d)$ be values of
$O=(O_1,\ldots,O_d)$ and $E=(E_1,\ldots,E_d)$, respectively, with
$o_{d+1}=o_1$. Every edge joins an odd coordinate to an even one;
therefore, the exponent in \eqref{eq:ising} is
\[
\theta\sum_{j=1}^d e_j(o_j+o_{j+1}).
\]
To obtain the marginal distribution of the retained coordinates, we sum
over all values of the deleted coordinates. Omitting the common normalizing
constant, this gives
\begin{align}
\sum_{e\in\{-1,+1\}^d}
\exp\!\left\{\theta\sum_{j=1}^d e_j(o_j+o_{j+1})\right\}
&=\prod_{j=1}^d\sum_{e_j\in\{-1,+1\}}
  \exp\!\left\{\theta e_j(o_j+o_{j+1})\right\}
\label{eq:decimation-sum-factorization}\\
&=\prod_{j=1}^d2\cosh\!\bigl(\theta(o_j+o_{j+1})\bigr)\notag\\
&=A_\theta^d\exp\!\left\{\theta'\sum_{j=1}^d o_jo_{j+1}\right\},
\label{eq:decimation-marginal-closure}
\end{align}
where $A_\theta:=2\sqrt{\cosh(2\theta)}$ and
$\theta':=F(\theta)=\tfrac12\log\cosh(2\theta)$.
Equality \eqref{eq:decimation-sum-factorization} follows because each factor depends on a separate deleted
coordinate, and the sum ranges over all combinations of their values.
Equality \eqref{eq:decimation-marginal-closure} follows by considering whether the retained values agree:
when $o_j=o_{j+1}$, the factor $2\cosh(\theta(o_j+o_{j+1}))$
is $2\cosh(2\theta)=A_\theta e^{\theta'}$; when $o_j=-o_{j+1}$,
it is $2=A_\theta e^{-\theta'}$.
The factor $A_\theta^d$ does not depend on $o$ and is absorbed into the
normalizing constant. Thus $O=X^{(\ell+1)}\sim P_{d,F(\theta)}$,
which proves closure under decimation, including the terminal case $d=2$.

The identity $e^{2\theta'}=\cosh(2\theta)$ gives
\[
\tanh\theta'
=\frac{\cosh(2\theta)-1}{\cosh(2\theta)+1}
=\tanh^2\theta.
\]
Iterating this identity from $\kappa_0=\kappa$ gives
$\tanh\kappa_\ell=(\tanh\kappa)^{2^\ell}$ for $\ell=0,\ldots,L-1$.
\end{proof}

\section{Proofs for the Static and Multiresolution Paths}
\label{sec:statistical-estimates}

This appendix proves the estimation and KL expansion results used in
\cref{sec:gibbs-risk,sec:decimation-kl-risk} to derive the KL risks along the static and
multiresolution paths. We also compute the joint Fisher information used in the
static risk coefficient and prove the threshold comparison in
\cref{cor:static-dec-criterion} and its growth with dimension in
\cref{prop:threshold-dimension-growth}.
Finally, Appendix~\ref{sec:all-local-triples} derives the risk coefficients
for the learner using all local triples, as discussed in
\cref{rem:all-local-triples}.

\subsection{Estimation Error and Fisher Information at One Level}
\label{sec:one-scale-estimation}
\begin{proof}[Proof of \cref{lem:one-table}]
We first use the conditional binomial structure of the counts to
derive asymptotic normality of the agreement estimate, then apply
the delta method to the interaction estimate. A fourth-moment bound
allows us to pass from convergence in distribution to the moment
statements in the lemma.

Write $p:=p_\theta$. Recall from Algorithm~\ref{alg:locallearner} that
$\widehat\theta=\tfrac14\log[\widehat p/(1-\widehat p)]$.
Denote this transformation by $g(u):=\tfrac14\log[u/(1-u)]$ for
$0<u<1$, giving $\widehat\theta=g(\widehat p)$ and $\theta=g(p)$.
For each training configuration $s=1,\ldots,n$, let $M_s$ and $Y_s$ denote
its contributions to the counts $M$ and $Y$ in Algorithm~\ref{alg:locallearner}.
By \eqref{eq:ising-even-given-odd} and
\eqref{eq:ising-local-conditional-cases}, the informative responses
are independent given the odd coordinates, each with agreement
probability $p$. Their distribution depends on the odd coordinates
only through $M_s$, giving
$Y_s\mid M_s\sim\operatorname{Binomial}(M_s,p)$.
This also holds for $m=2$, when $M_s=1$.

Let $W_s:=Y_s-pM_s$, $W:=\sum_{s=1}^n W_s$, and $w:=\E M_s>0$.
The conditional binomial mean and variance give
$\E[W_s\mid M_s]=0$ and
$\E[W_s^2\mid M_s]=M_sp(1-p)$.
Averaging over $M_s$ therefore yields
\begin{equation}
\E W_s=0,
\qquad
\operatorname{Var}(W_s)=wp(1-p).
\label{eq:one-table-centered-count-moments}
\end{equation}
The variables $W_s$ are independent and identically distributed
across training configurations and are bounded because $m$ is fixed.
The central limit theorem gives
$W/\sqrt n\xrightarrow{d}\mathcal N(0,wp(1-p))$.
Recall that Algorithm~\ref{alg:locallearner} uses
$\widehat p=(Y+1)/(M+2)$, with $Y=\sum_{s=1}^nY_s$ and
$M=\sum_{s=1}^nM_s$. Since $W=Y-pM$, this gives
\begin{equation}
\widehat p-p=\frac{W+1-2p}{M+2}.
\label{eq:agreement-centered-error}
\end{equation}
The deterministic term $(1-2p)/\sqrt n$ tends to zero and does not
change the limiting distribution of the numerator below.
Since $M/n\to w$ in probability, \cref{lem:slutsky} gives
\[
\sqrt n(\widehat p-p)
=
\frac{W/\sqrt n+(1-2p)/\sqrt n}{M/n+2/n}
\xrightarrow{d}
\mathcal N\left(0,\frac{p(1-p)}{w}\right).
\]
Since $\theta$ is finite, $p\in(0,1)$. The function $g$ is
differentiable on $(0,1)$, with $g'(p)=1/[4p(1-p)]$.
The delta method (\cref{lem:delta-method}) therefore gives
\begin{equation}
\sqrt n(\widehat\theta-\theta)
\xrightarrow{d}
\mathcal N\left(0,\frac{1}{16wp(1-p)}\right).
\label{eq:one-table-normality}
\end{equation}

We now identify this limiting variance with inverse
conditional Fisher information. For one configuration with odd
coordinates $O$ and even coordinates $E$, the part of the
conditional log-likelihood that depends on $\theta$ is
$Y_1\log p+(M_1-Y_1)\log(1-p)$.
Differentiating the conditional log-likelihood with respect to $\theta$,
using $\mathrm{d}p/\mathrm{d}\theta=1/g'(p)=4p(1-p)$, gives
\begin{equation}
\frac{\partial}{\partial\theta}\log P_{m,\theta}(E\mid O)
=\frac{Y_1-M_1p}{p(1-p)}\,4p(1-p)
=4W_1.
\label{eq:one-table-likelihood-derivative}
\end{equation}
The definition of conditional Fisher information therefore gives
\begin{align}
J_{E|O}(\theta)
&=\sum_o P_O(o)\,\E\!\left[(4W_1)^2\mid O=o\right]
\label{eq:one-table-fisher-definition}\\
&=16\E W_1^2
\label{eq:one-table-fisher-averaging}\\
&=16wp(1-p).
\label{eq:one-table-fisher-value}
\end{align}
Equality \eqref{eq:one-table-fisher-definition} follows from the definition
of conditional Fisher information and the derivative identity in
\eqref{eq:one-table-likelihood-derivative}.
Equality \eqref{eq:one-table-fisher-averaging} uses the tower property of
expectation, and \eqref{eq:one-table-fisher-value} uses the second moment
of $W_1$ in \eqref{eq:one-table-centered-count-moments}.

To pass from this convergence in distribution to the moment statements
in the lemma, we establish bounded fourth moments of the normalized errors.
Independence and centering of the $W_s$ give
\[
\E W^4
=n\E W_1^4+3n(n-1)(\E W_1^2)^2
=O(n^2).
\]
Let $h:=\tfrac14\min\{p,1-p\}>0$ and define
$G_n:=\{M\ge nw/2,\ |W|\le hnw/2\}$.
The event $G_n$ ensures that there are sufficiently many informative
responses and that the centered agreement count is small enough to
keep $\widehat p$ near $p$. Its complement contains the exceptional
cases, where these controls are not guaranteed. We show that this
exceptional event has exponentially small probability and use Laplace
smoothing to control the estimate there.
Hoeffding's inequality applied to the bounded independent
contributions $M_s$ and $W_s$ gives
$\Pp(G_n^c)\le Ce^{-cn}$,
where $c,C>0$ depend only on $m$ and $\theta$.
On $G_n$,
\[
|\widehat p-p|
=\frac{|W+1-2p|}{M+2}
\le h+\frac{2}{nw}
\le2h
\]
for sufficiently large $n$.
The derivative $g'$ is bounded on
$[p-2h,p+2h]\subset(0,1)$.
The mean value theorem therefore gives
$|\widehat\theta-\theta|\le C(|W|+1)/n$ on $G_n$.
On the complementary event $G_n^c$, Laplace smoothing gives
$\widehat\theta=\tfrac14\log[(Y+1)/(M-Y+1)]$.
Since $0\le Y\le M$, both $Y+1$ and $M-Y+1$ lie between $1$
and $M+1$. Their ratio therefore lies between $1/(M+1)$ and
$M+1$, giving $|\widehat\theta|\le\tfrac14\log(M+1)$.
Using $M\le nm/2$ and the triangle inequality yields
$|\widehat\theta-\theta|\le|\theta|+\tfrac14\log(1+nm/2)$.
Combining these bounds yields
\begin{equation}
\begin{aligned}
n^2\E|\widehat\theta-\theta|^4
&=n^2\E\!\left[|\widehat\theta-\theta|^4\1\{G_n\}\right]
+n^2\E\!\left[|\widehat\theta-\theta|^4\1\{G_n^c\}\right]\\
&\le
\frac{C}{n^2}\E(|W|+1)^4
+Cn^2\left(|\theta|+\frac14\log(1+nm/2)\right)^4e^{-cn}\\
&=O(1).
\end{aligned}
\label{eq:one-table-fourth-moment-bound}
\end{equation}

Applying \cref{lem:moment-convergence} with $a=4$ to the normalized
error $\sqrt n(\widehat\theta-\theta)$, using the fourth-moment bound
\eqref{eq:one-table-fourth-moment-bound} and \eqref{eq:one-table-normality}, gives
\[
\begin{aligned}
\E[(\widehat\theta-\theta)^2]
&=\frac{1}{nJ_{E|O}(\theta)}+o(n^{-1}),\\
\E|\widehat\theta-\theta|^3
&=O(n^{-3/2}).
\end{aligned}
\]
Applying \cref{lem:moment-convergence} with $q=3$ shows that
$n^{3/2}\E|\widehat\theta-\theta|^3$ converges to the finite third absolute
moment of the normal distribution in \eqref{eq:one-table-normality}.
These bounds prove \cref{lem:one-table}, since $O(n^{-3/2})=o(n^{-1})$.
\end{proof}

Laplace smoothing controls the exceptional-event contribution in
\eqref{eq:one-table-fourth-moment-bound}. Without it, the conditional
likelihood has no finite maximizer when $Y=0<M$ or $Y=M>0$, events with
positive probability for every finite sample size. These events lie in
$G_n^c$: on $G_n$, we have $|Y/M-p|\le h$, whereas either boundary case
gives $|Y/M-p|\ge\min\{p,1-p\}=4h$.
Writing $\widehat\theta_{\mathrm{CMLE}}$ for the unsmoothed
conditional maximum-likelihood estimate, with extended values $-\infty$
and $+\infty$ in these two cases, respectively, gives
\[
n^2\E\!\left[
|\widehat\theta_{\mathrm{CMLE}}-\theta|^4\1\{G_n^c\}
\right]=\infty.
\]
Smoothing bounds the
interaction estimate logarithmically in $n$, allowing the exponentially
small probability of $G_n^c$ to control its contribution to the fourth moment.

\begin{proof}[Proof of \cref{lem:ising-kl-remainder}]
Recall that the normalizing constant in \eqref{eq:ising} is
\[
Z_m(t)=\sum_{x\in\{-1,+1\}^m}
\exp\!\left\{t\sum_{i=1}^m x_ix_{i+1}\right\},
\qquad x_{m+1}=x_1.
\]
Substituting the Ising probability mass function \eqref{eq:ising} into
the definition of KL divergence gives
\[
\begin{aligned}
\KL(P_{m,\theta}\,\|\,P_{m,t})
&=\log Z_m(t)-\log Z_m(\theta)-(t-\theta)\E_{X\sim P_{m,\theta}}
\left[\sum_{i=1}^m X_iX_{i+1}\right].
\end{aligned}
\]
Therefore, only $\log Z_m(t)$ contributes to the third derivative with respect to $t$.
Differentiating the finite sum defining $Z_m(t)$ gives, for $j=1,2,3$,
\[
\frac{Z_m^{(j)}(t)}{Z_m(t)}
=\E_{X\sim P_{m,t}}\left[\left(\sum_{i=1}^m X_iX_{i+1}\right)^j\right].
\]
Consequently,
\begin{equation}
\begin{aligned}
\frac{\mathrm{d}^3}{\mathrm{d}t^3}\log Z_m(t)
&=\frac{Z_m'''(t)}{Z_m(t)}
-\frac{3Z_m''(t)Z_m'(t)}{Z_m(t)^2}
+2\left(\frac{Z_m'(t)}{Z_m(t)}\right)^3\\
&=\E_{X\sim P_{m,t}}\left[
\left(\sum_{i=1}^m X_iX_{i+1}
-\E_{X\sim P_{m,t}}\left[\sum_{i=1}^m X_iX_{i+1}\right]\right)^3
\right].
\end{aligned}
\label{eq:ising-log-normalizer-third-derivative}
\end{equation}
The interaction sum lies in $[-m,m]$; hence its centered value has absolute
value at most $2m$. The third derivative is therefore bounded in absolute
value by $(2m)^3$ for every $t\in\mathbb R$.
By \cref{lem:local-kl-fisher}(a), the quadratic coefficient at $t=\theta$
is $J_{O,E}(\theta)/2$. Taylor's theorem, with $C_m:=(2m)^3/6$, gives
\[
\left|\KL(P_{m,\theta}\,\|\,P_{m,t})
-\tfrac12 J_{O,E}(\theta)(t-\theta)^2\right|
\le C_m|t-\theta|^3.
\]
Substituting $t=\widehat\theta$, taking expectations, and using
$|\E Z|\le\E|Z|$ gives
\[
\begin{aligned}
\left|\E\KL(P_{m,\theta}\,\|\,P_{m,\widehat\theta})
-\tfrac12 J_{O,E}(\theta)\,\E[(\widehat\theta-\theta)^2]\right|
&\le C_m\E|\widehat\theta-\theta|^3\\
&=o(n^{-1}).
\end{aligned}
\]
The last equality follows from the hypothesis
$\E|\widehat\theta-\theta|^3=o(n^{-1})$ in
\cref{lem:ising-kl-remainder}, since $C_m$ is independent of $n$.
This proves the stated expansion.
\end{proof}

\begin{proof}[Proof of \cref{lem:ising-conditional-kl-remainder}]
Fix a realization $O=o$ of the odd coordinates. The conditional distribution
in \eqref{eq:ising-even-given-odd} has normalizing constant
\[
Z_m(t;o):=\sum_{e\in\{-1,+1\}^{m/2}}
\exp\!\left\{t\sum_{j=1}^{m/2}e_j(o_j+o_{j+1})\right\},
\qquad o_{m/2+1}:=o_1.
\]
The factorization \eqref{eq:ising-even-given-odd} gives
\[
K_t(e|o)=\frac{1}{Z_m(t;o)}
\exp\!\left\{t\sum_{j=1}^{m/2}e_j(o_j+o_{j+1})\right\}.
\]
For this fixed $o$, the KL divergence is
\[
\begin{aligned}
\KL(K_\theta(\cdot|o)\,\|\,K_t(\cdot|o))
&=\log Z_m(t;o)-\log Z_m(\theta;o)\\
&\quad -(t-\theta)\E_{E\sim K_\theta(\cdot|o)}
\left[\sum_{j=1}^{m/2}E_j(o_j+o_{j+1})\right].
\end{aligned}
\]
For fixed $o$, \cref{lem:local-kl-fisher}(a) applied to the conditional
family identifies the quadratic coefficient as $J_{E|O=o}(\theta)/2$.
To control
the remainder after substituting the random estimate and taking expectations,
we use Taylor's theorem and a uniform bound on the third derivative of
this KL divergence with respect to $t$.
The differentiation leading to
\eqref{eq:ising-log-normalizer-third-derivative} in the proof of
\cref{lem:ising-kl-remainder} expresses the third derivative of $\log Z_m(t;o)$
with respect to $t$
as the third centered moment of $\sum_{j=1}^{m/2}E_j(o_j+o_{j+1})$
under $K_t(\cdot|o)$. This sum also lies in $[-m,m]$, giving the same
bound $(2m)^3$, uniformly in $o$ and for every real $t$.
Averaging the Taylor expansion over $o\sim P_{\theta,O}$ gives
$J_{E|O}(\theta)/2$, by the definition of conditional Fisher information
in \cref{sec:information-tools}. Since the remainder bound is uniform in $o$,
Taylor's theorem, with $C_m:=(2m)^3/6$, gives
\[
\left|\KL(K_\theta\,\|\,K_t|P_{\theta,O})
-\tfrac12 J_{E|O}(\theta)(t-\theta)^2\right|
\le C_m|t-\theta|^3.
\]

Since this bound holds for every real $t$, we may substitute
$t=\widehat\theta$. Taking expectations gives the conclusion:
the expected absolute remainder is at most
$C_m\E|\widehat\theta-\theta|^3=o(n^{-1})$ by the assumed moment bound.
\end{proof}

\begin{proof}[Proof of \cref{lem:ising-training-sampling-information}]
Differentiating the log probability mass function gives
\[
\frac{\mathrm{d}}{\mathrm{d}\theta}\log P_{m,\theta}(x)
=\sum_{i=1}^m x_ix_{i+1}
-\E_{X\sim P_{m,\theta}}\left[\sum_{i=1}^m X_iX_{i+1}\right].
\]
Substituting this centered derivative into the definition of Fisher
information in \eqref{eq:local-fisher} gives
\[
\begin{aligned}
J^{(m)}(\theta)
&=\E_{X\sim P_{m,\theta}}\left[
\left(\sum_{i=1}^m X_iX_{i+1}
-\E_{X\sim P_{m,\theta}}\left[\sum_{i=1}^m X_iX_{i+1}\right]\right)^2
\right]\\
&=\operatorname{Var}_{X\sim P_{m,\theta}}
  \left(\sum_{i=1}^m X_iX_{i+1}\right).
\end{aligned}
\]
Differentiating the finite sum defining $Z_m(\theta)$ twice also gives
\[
\begin{aligned}
\frac{\mathrm{d}^2}{\mathrm{d}\theta^2}\log Z_m(\theta)
&=\frac{Z_m''(\theta)}{Z_m(\theta)}
-\left(\frac{Z_m'(\theta)}{Z_m(\theta)}\right)^2\\
&=\E_{X\sim P_{m,\theta}}\left[\left(\sum_{i=1}^m X_iX_{i+1}\right)^2\right]
-\left(\E_{X\sim P_{m,\theta}}\left[\sum_{i=1}^m X_iX_{i+1}\right]\right)^2\\
&=J^{(m)}(\theta).
\end{aligned}
\]
With $r:=\tanh\theta$, the normalizing constant for the Ising family on a cycle
\citep[Eq.~(2)]{antal2004} is
\begin{equation}
Z_m(\theta)=(2\cosh\theta)^m(1+r^m).
\label{eq:cycle-partition-derived}
\end{equation}
Differentiating the logarithm of \eqref{eq:cycle-partition-derived} gives
\[
\frac{\mathrm{d}}{\mathrm{d}\theta}\log Z_m(\theta)
=\frac{m(r+r^{m-1})}{1+r^m}.
\]
Using $\mathrm{d}r/\mathrm{d}\theta=1-r^2$, a second differentiation yields
\[
\begin{aligned}
J^{(m)}(\theta)
&=\frac{m(1-r^2)
[1-r^{2m-2}+(m-1)r^{m-2}(1-r^2)]}{(1+r^m)^2},
\end{aligned}
\]
which is \eqref{eq:joint-information-explicit}.
\end{proof}

\subsection{Interaction Threshold}
\label{sec:risk-coefficient-monotonicity}

\begin{proof}[Proof of \cref{cor:static-dec-criterion}]
For finite $\kappa\ge0$, let $\rho:=\tanh\kappa\in[0,1)$.
We decompose the coefficient in \eqref{eq:gibbs-risk-coefficient} as
\(
C_{\mathrm{stat}}(\kappa)=A(\rho)+B(\rho),
\)
where
\[
\begin{aligned}
A(\rho)&:=\frac{(1+\rho^2)(1-\rho^N)}{2(1+\rho^N)(1-\rho^2)},\\
B(\rho)&:=\frac{(N-2)\rho^{N-2}(1+\rho^2)}{2(1+\rho^N)(1+\rho^{N-2})}.
\end{aligned}
\]
Both functions are continuous on $[0,1)$, with $A(0)=1/2$ and $B(0)=0$.
The geometric-series identity
\[
\frac{1-\rho^N}{1-\rho^2}=\sum_{j=0}^{N/2-1}\rho^{2j}
\]
gives $\lim_{\rho\uparrow1}A(\rho)=N/4$, while
$\lim_{\rho\uparrow1}B(\rho)=(N-2)/4$. Consequently,
\[
\begin{aligned}
C_{\mathrm{stat}}(0)&=\frac12<C_{\mathrm{res}},\\
\lim_{\kappa\to\infty}C_{\mathrm{stat}}(\kappa)
&=\frac{N-1}{2}>C_{\mathrm{res}}.
\end{aligned}
\]
Since $C_{\mathrm{stat}}(\kappa)$ is continuous and takes values both below
and above $C_{\mathrm{res}}$, there exists an interaction strength
$\kappa_N^*>0$ at which the two coefficients are equal.
We show that $C_{\mathrm{stat}}(\kappa)$ is strictly increasing, which
ensures that this threshold is unique. Expanding the geometric sum and
differentiating gives, for $0<\rho<1$,
\[
A'(\rho)=\frac{1}{(1+\rho^N)^2}
\sum_{j=1}^{N/2-1}2j\rho^{2j-1}\bigl(1-\rho^{2N-4j}\bigr)>0,
\]
and
\[
B'(\rho)=\frac{B(\rho)}{\rho}
\left[
\frac{(N-2)(1-\rho^{2N-2})}{(1+\rho^{N-2})(1+\rho^N)}
+\frac{2(\rho^2-\rho^N)}{(1+\rho^2)(1+\rho^N)}
\right]>0.
\]
All terms are positive because $N\ge4$ and $0<\rho<1$. Since
$\mathrm{d}\rho/\mathrm{d}\kappa=1-\rho^2>0$, both summands increase
strictly with $\kappa$. Continuity extends strict monotonicity to
$[0,\infty)$; thus the interaction threshold is unique.
\end{proof}

\begin{proof}[Proof of \cref{prop:threshold-dimension-growth}]
Let $\rho:=\tanh\kappa$. The coefficient formula
\eqref{eq:gibbs-risk-coefficient} and the identity
$\cosh(2\kappa)=(1+\rho^2)/(1-\rho^2)$ give
\[
\frac{2C_{\mathrm{stat}}(\kappa)}{\cosh(2\kappa)}
=\frac{1-\rho^N}{1+\rho^N}
+\frac{(N-2)(1-\rho^2)\rho^{N-2}}
{(1+\rho^N)(1+\rho^{N-2})}.
\]
Consequently, for $\kappa\ge0$,
\[
\begin{aligned}
\left|\frac{2C_{\mathrm{stat}}(\kappa)}{\cosh(2\kappa)}-1\right|
&\le 2\rho^N+(N-2)\rho^{N-2}\\
&\le N\rho^{N-2}\\
&\le N e^{-(N-2)(1-\rho)}\\
&=N\exp\!\left(-\frac{2(N-2)}{1+e^{2\kappa}}\right).
\end{aligned}
\]
In particular, uniformly for $0\le\kappa\le\log\log N$,
\begin{equation}
\label{eq:threshold-uniform-coefficient-approximation}
\left|\frac{2C_{\mathrm{stat}}(\kappa)}{\cosh(2\kappa)}-1\right|
\le N\exp\!\left(-\frac{2(N-2)}{1+(\log N)^2}\right)=o(1).
\end{equation}
The upper bound does not depend on $\kappa$ within this interval. It tends
to zero because the negative term in the exponent has magnitude of order
$N/(\log N)^2$, which dominates $\log N$, the logarithm of the prefactor.
Thus the approximation remains valid even when $\kappa$ varies with $N$,
provided it stays in the interval.

We next show that the threshold lies within this interval. At its upper
endpoint,
\[
2C_{\mathrm{stat}}(\log\log N)
\sim\cosh(2\log\log N)
\sim\frac12(\log N)^2.
\]
This exceeds the threshold value $\log_2 N$ for sufficiently large $N$,
since $(\log N)^2/\log_2 N\to\infty$.
By \cref{cor:static-dec-criterion}, $C_{\mathrm{stat}}$ is increasing and
$2C_{\mathrm{stat}}(\kappa_N^*)=\log_2 N$; hence
$\kappa_N^*<\log\log N$ for sufficiently large $N$.
Because \eqref{eq:threshold-uniform-coefficient-approximation} is uniform
over the interval containing $\kappa_N^*$, it also holds at this
dimension-dependent threshold, giving
\[
\log_2 N=2C_{\mathrm{stat}}(\kappa_N^*)
\sim\cosh(2\kappa_N^*).
\]
Thus $\kappa_N^*\to\infty$, and consequently
\[
\log_2 N\sim\frac12e^{2\kappa_N^*}.
\]
The preceding equivalence gives
$e^{2\kappa_N^*}=2\log_2 N\,(1+o(1))$.
Taking logarithms, with $\log(1+o(1))=o(1)$, and rearranging yields
\[
\kappa_N^*
=\frac12\log(2\log_2 N)+o(1)
\sim\frac12\log\log N.
\]
\end{proof}

\subsection{Learning from All Local Triples}
\label{sec:all-local-triples}

We now consider the modification in \cref{rem:all-local-triples}.
For $n$ independent configurations from $P_{m,\theta}$, define $M$ and $Y$
as in Algorithm~\ref{alg:locallearner}, but count triples centered at every
coordinate. The learner returns $P_{m,\widehat\theta^{\mathrm{all}}}$, where
\begin{equation}
\widehat\theta^{\mathrm{all}}
:=\frac14\log\frac{Y+1}{M-Y+1}.
\label{eq:all-triples-estimator}
\end{equation}
For the Ising model $P_{m,\theta}$, whose local conditional distributions are $q_\theta$,
the \emph{pseudolikelihood} evaluated at a configuration $x=(x_1,\dots,x_m)$ is
\[
\prod_{i=1}^{m}q_\theta(x_i\mid x_{i-1},x_{i+1}).
\]
Each factor is a valid conditional probability, but the
factors condition on different groups of coordinates. This product
generally does not sum to one over configurations and therefore does not
define a joint probability distribution.

In contrast, $\LocalLearner$ uses only even-centered triples. Once the odd
coordinates are fixed, the even coordinates are conditionally independent,
and the product in \eqref{eq:ising-even-given-odd} is exactly their
conditional distribution. Thus, the original learner uses a conditional
likelihood, whereas the learner using all triples uses a pseudolikelihood.
Applying the same Laplace smoothing gives \eqref{eq:all-triples-estimator}.

The following factor accounts for dependence between the contributions
from neighboring triples. For even $m\ge4$, recalling that
$r=\tanh\theta$, define
\begin{equation}
\eta_m(\theta):=
\frac{(1-r^2)(1-r^{m-2})}{(1+r^2)(1+r^{m-2})}.
\label{eq:all-triples-eta}
\end{equation}

Let $R_{\mathrm{stat}}^{\mathrm{all}}(n)$ and
$R_{\mathrm{res}}^{\mathrm{all}}(n)$ denote the expected KL risks of the
static and multiresolution paths, respectively, when both use this learner.
For $N=2^L$, write $m_\ell=N/2^\ell$ and let $\kappa_\ell$ be the
interaction at level $\ell$ in \cref{prop:dec-local}. Define
\[
\begin{aligned}
C_{\mathrm{stat}}^{\mathrm{all}}(\kappa)
&:=\frac{1+\eta_N(\kappa)}{2}C_{\mathrm{stat}}(\kappa),\\
C_{\mathrm{res}}^{\mathrm{all}}(\kappa)
&:=\frac12+\frac14\sum_{\ell=0}^{L-2}
  [1+\eta_{m_\ell}(\kappa_\ell)].
\end{aligned}
\]

Pooling all local triples uses more local observations from each
configuration, but these observations overlap. The following proposition
accounts for this dependence and gives the leading KL risk coefficients
for both paths.

\begin{proposition}
\label[proposition]{prop:all-triples-risks}
Fix $N=2^L$, $L\ge2$, and finite $\kappa\ge0$.
Using the learner defined above and keeping generation unchanged,
the expected KL risks satisfy, as $n\to\infty$,
\begin{align}
R_{\mathrm{stat}}^{\mathrm{all}}(n)
&=\frac{C_{\mathrm{stat}}^{\mathrm{all}}(\kappa)}{n}+o(n^{-1}),
\label{eq:all-triples-static-risk}\\
R_{\mathrm{res}}^{\mathrm{all}}(n)
&=\frac{C_{\mathrm{res}}^{\mathrm{all}}(\kappa)}{n}+o(n^{-1}).
\label{eq:all-triples-resolution-risk}
\end{align}
\end{proposition}

\begin{proof}
We follow the estimation argument in the proof of \cref{lem:one-table}.
Pooling all local triples changes the variance of the centered counts
because neighboring triples overlap. We calculate this variance, then
use the same asymptotic-normality and moment-control arguments to obtain
the expected KL risks.

Fix an even $m\ge2$ and finite $\theta$. For training configuration
$s=1,\ldots,n$, let $M_s$ count the informative responses over all
coordinates and let $Y_s$ count those that agree with their neighbors.
Write $p:=p_\theta$, $w:=\E M_1>0$, $W_s:=Y_s-pM_s$, and
$W:=\sum_{s=1}^n W_s$.
The conditional binomial argument in \cref{lem:one-table} does not
apply here because the local triples overlap.
The smoothed agreement frequency $\widehat p:=(Y+1)/(M+2)$ satisfies
the same centered-count identity \eqref{eq:agreement-centered-error},
now with counts taken over all coordinates.
Thus the limiting variance of the estimator depends on
$\operatorname{Var}(W_1)$, which we now calculate.

First suppose $m\ge4$. For one configuration, define the centered
contribution at coordinate $i$ by
\[
Z_i:=\1\{X_{i-1}=X_{i+1}\}
\bigl(\1\{X_i=X_{i-1}\}-p\bigr),
\qquad W_1=\sum_{i=1}^m Z_i.
\]
By \eqref{eq:ising-local-conditional-cases}, the conditional agreement
probability is $p$ whenever the two neighbors agree. Hence
$\E[Z_i|X_{-i}]=0$. If $i$ and $j$ are distinct and nonadjacent,
$Z_j$ depends only on $X_{-i}$. The tower property of expectation gives
\[
\E[Z_iZ_j]
=\E\!\left[Z_j\E[Z_i|X_{-i}]\right]
=0.
\]
The variance sum therefore contains $m$ diagonal terms and $2m$ ordered
adjacent pairs. By rotation symmetry,
\begin{equation}
\operatorname{Var}(W_1)
=m\E[Z_1^2]+2m\E[Z_1Z_2].
\label{eq:all-triples-count-variance}
\end{equation}
The probability that a coordinate has agreeing neighbors is $w/m$.
The conditional Bernoulli variance therefore gives
$\E[Z_1^2]=wp(1-p)/m$.
To calculate the adjacent contribution, let $B_i:=X_iX_{i+1}$ and
$u:=2p-1=\tanh(2\theta)$. The definition of $Z_i$ gives
\[
4Z_i=B_{i-1}+B_i-u(1+B_{i-1}B_i).
\]

The variables $B_i$ satisfy $\prod_i B_i=1$. Each admissible vector of
neighboring products corresponds to exactly two configurations, related
by simultaneous negation. The distribution of $(B_1,\ldots,B_m)$ is therefore proportional
to $\exp\{\theta\sum_i B_i\}$ on this set and is
invariant under permutations. For any $j$ distinct indices, their product
has the same expectation as $B_1\cdots B_j=X_1X_{j+1}$.
Using the correlation notation from \eqref{eq:cycle-correlation-derived},
now evaluated under $P_{m,\theta}$ with $(N,\kappa)=(m,\theta)$,
this expectation is $C_j=(r^j+r^{m-j})/(1+r^m)$, where
$j=1,2,3$. Expanding $Z_1Z_2$ and using $B_i^2=1$, permutation invariance
reduces the expectations of single variables, products of two
distinct variables, and products of three distinct variables to
$C_1$, $C_2$, and $C_3$, respectively. This gives
\[
\begin{aligned}
\E[Z_1Z_2]
&=\frac{(1+u^2)(1+3C_2)-2u(3C_1+C_3)}{16}\\
&=\frac{(1-r^2)^3(1-r^{m-2})}{16(1+r^2)^2(1+r^m)}.
\end{aligned}
\]
Here $u=2r/(1+r^2)$ and $w/m=(1+C_2)/2$. Substituting these identities
into $\E[Z_1^2]=wp(1-p)/m$, with $p(1-p)=(1-u^2)/4$, gives
$2\E[Z_1Z_2]/\E[Z_1^2]=\eta_m(\theta)$.
Consequently, \eqref{eq:all-triples-count-variance} becomes
\begin{equation}
\operatorname{Var}(W_1)=wp(1-p)[1+\eta_m(\theta)],
\qquad m\ge4.
\label{eq:all-triples-count-variance-explicit}
\end{equation}
For the terminal pair $m=2$, each configuration contributes $M_1=2$ and
$Y_1=2\1\{X_1=X_2\}$. The indicator is Bernoulli with probability $p$;
hence $w=2$ and $\operatorname{Var}(W_1)=4p(1-p)$.

For every even $m\ge2$, the $W_s$ are independent and identically
distributed, centered, and bounded by $m$ in absolute value.
The law of large numbers gives $M/n\to w$ in probability.
Applying the central limit theorem, Slutsky's lemma (\cref{lem:slutsky}),
and the delta method (\cref{lem:delta-method}), as in the proof of
\cref{lem:one-table}, to
\eqref{eq:agreement-centered-error} gives
\begin{equation}
\sqrt n(\widehat\theta^{\mathrm{all}}-\theta)
\xrightarrow{d}\mathcal N\!\left(0,
\frac{\operatorname{Var}(W_1)}{16w^2p^2(1-p)^2}\right).
\label{eq:all-triples-normality}
\end{equation}
This variance is the inverse Godambe information for the pseudolikelihood
estimator \citep[Sections~2.2--2.3]{varin2011}.

The fourth-moment argument leading to
\eqref{eq:one-table-fourth-moment-bound} in the proof of
\cref{lem:one-table} applies here as well. The pairs $(M_s,W_s)$ are independent across
training configurations, with $0\le M_s\le m$, $|W_s|\le m$,
$\E M_s=w>0$, and $\E W_s=0$.
The estimator has the same form \eqref{eq:agreement-centered-error},
and Laplace smoothing gives
$|\widehat\theta^{\mathrm{all}}-\theta|\le|\theta|+\tfrac14\log(nm+1)$.
As in the proof of \cref{lem:one-table},
\begin{align*}
n^2\E|\widehat\theta^{\mathrm{all}}-\theta|^4
&\le \frac{C}{n^2}\E(|W|+1)^4
+Cn^2\left(|\theta|+\frac14\log(nm+1)\right)^4e^{-cn}\\
&=O(1).
\end{align*}
Applying \cref{lem:moment-convergence} with $a=4$ to the normalized
error $\sqrt n(\widehat\theta^{\mathrm{all}}-\theta)$, using the fourth-moment
bound and \eqref{eq:all-triples-normality}, gives
\begin{equation}
\begin{aligned}
\E[(\widehat\theta^{\mathrm{all}}-\theta)^2]
&=\frac{\operatorname{Var}(W_1)}{16nw^2p^2(1-p)^2}+o(n^{-1}),\\
\E|\widehat\theta^{\mathrm{all}}-\theta|^3&=O(n^{-3/2}).
\end{aligned}
\label{eq:all-triples-moments}
\end{equation}

The moment bounds \eqref{eq:all-triples-moments} allow us to apply the expected KL expansions in
\cref{lem:ising-kl-remainder,lem:ising-conditional-kl-remainder}.
For $m\ge4$, the reverse channel generates the even coordinates given
the odd ones. By rotation symmetry, the expected informative count over
the even coordinates is $w/2$. The conditional Fisher information
calculation in the proof of \cref{lem:one-table} therefore gives
\begin{equation}
J_{E|O}(\theta)=8wp(1-p).
\label{eq:all-triples-fisher-conversion}
\end{equation}
This information describes the reverse conditional distribution; the
estimator itself uses all coordinates.
For the joint distribution, applying \cref{lem:ising-kl-remainder}
to the moment bounds in \eqref{eq:all-triples-moments}, and substituting
\eqref{eq:all-triples-count-variance-explicit} and
\eqref{eq:all-triples-fisher-conversion}, gives
\[
\E\KL(P_{m,\theta}\,\|\,P_{m,\widehat\theta^{\mathrm{all}}})
=\frac{J^{(m)}(\theta)[1+\eta_m(\theta)]}{4nJ_{E|O}(\theta)}+o(n^{-1}).
\]
Taking $(m,\theta)=(N,\kappa)$ and using the Fisher information ratio
\eqref{eq:expected-kl-fisher} proves \eqref{eq:all-triples-static-risk}.
For the multiresolution path, the KL chain-rule decomposition
\eqref{eq:hierarchy-kl-chain} in the proof of \cref{thm:dec-risk} applies.
At level $\ell<L-1$, apply \cref{lem:ising-conditional-kl-remainder}
using the moment bounds in \eqref{eq:all-triples-moments}.
Substituting \eqref{eq:all-triples-count-variance-explicit} and
\eqref{eq:all-triples-fisher-conversion} into
\cref{lem:ising-conditional-kl-remainder}, with
$(m,\theta)=(m_\ell,\kappa_\ell)$, gives the expected conditional KL
divergence for reverse step $\ell$:
\[
\frac12J_{E_\ell|O_\ell}(\kappa_\ell)
\frac{1+\eta_{m_\ell}(\kappa_\ell)}{2nJ_{E_\ell|O_\ell}(\kappa_\ell)}
+o(n^{-1})
=\frac{1+\eta_{m_\ell}(\kappa_\ell)}{4n}+o(n^{-1}).
\]
For the terminal pair, substituting $w=2$ and
$\operatorname{Var}(W_1)=4p(1-p)$ into \eqref{eq:all-triples-moments} gives
mean-square error $1/[16np(1-p)]+o(n^{-1})$.
Applying \cref{lem:ising-kl-remainder} and using
$J^{(2)}(\theta)=16p(1-p)$ from
\cref{lem:ising-training-sampling-information} gives an expected terminal
contribution of $1/(2n)+o(n^{-1})$. Summing these contributions using
the KL chain rule \eqref{eq:hierarchy-kl-chain} proves
\eqref{eq:all-triples-resolution-risk}.

Finally, \eqref{eq:all-triples-eta} gives $\eta_m(0)=1$ and $\eta_m(\theta)\to0$ as
$\theta\to\infty$ for every even $m\ge4$.
By \cref{prop:dec-local}, $\kappa_\ell\to\infty$ at each fixed level
as $\kappa\to\infty$. These observations and the endpoint values of
$C_{\mathrm{stat}}$ in \cref{cor:static-dec-criterion} give the
coefficient values and limits discussed below, and the ratio in
\cref{rem:all-local-triples}.
\end{proof}

At $\kappa=0$, the coefficients
$C_{\mathrm{stat}}^{\mathrm{all}}(0)=1/2$ and
$C_{\mathrm{res}}^{\mathrm{all}}(0)=\frac12\log_2 N$ equal those obtained using only
even-centered triples. For every finite $\kappa>0$,
\cref{prop:all-triples-risks} shows that pooling all local triples strictly
reduces both leading KL risk coefficients. This agrees with the intuition
that including triples centered at odd coordinates allows the learner to
use more of the information already present in the same training
configurations.

This improvement preserves the strong-interaction multiresolution
advantage. For fixed $N$, as $\kappa\to\infty$,
\[
C_{\mathrm{stat}}^{\mathrm{all}}(\kappa)\rightarrow\frac{N-1}{4},
\qquad
C_{\mathrm{res}}^{\mathrm{all}}(\kappa)\rightarrow\frac{\log_2 N+1}{4}.
\]
Consequently, for $N\ge8$, the multiresolution path still has the smaller
leading coefficient at sufficiently strong interaction.

\section{Proofs for the Discrete Diffusion Path}
\label{sec:isotropic-proofs}

This appendix proves the locality loss bound used
in \cref{sec:isotropic-pop} and the nonvanishing KL risk bound in
\cref{sec:isotropic-endpoint}. We first bound conditional mutual information
in terms of conditional covariance and apply this bound to the corrupted
Ising cycle. We then prove \cref{thm:Bpositive} by comparing the probability
of a specific configuration under the target distribution and the learned sampler,
and extend the argument to full population likelihood in
\cref{cor:population-joint-diffusion}.

\subsection{Locality Loss}
\label{sec:proof-isotropic-locality}

\begin{proof}[Proof of \cref{lem:cmi-cond-cov}]
For $z$ of positive probability let $P_z=P_{AB| Z=z}$ and $Q_z=P_{A| Z=z}\otimes P_{B| Z=z}$. Pinsker's inequality (\cref{lem:pinsker}) gives
\(
\KL(P_z\,\|\,Q_z)\ge\tfrac12\|P_z-Q_z\|_1^2.
\)
Moreover, since $|ab|=1$ for $a,b\in\{-1,+1\}$,
\begin{align*}
|\operatorname{Cov}(A,B| Z=z)|
&=\left|\sum_{a,b}ab\,[P_z(a,b)-Q_z(a,b)]\right|\\
&\le\sum_{a,b}|P_z(a,b)-Q_z(a,b)|=\|P_z-Q_z\|_1.
\end{align*}
Therefore $\KL(P_z\,\|\,Q_z)\ge\tfrac12\operatorname{Cov}(A,B| Z=z)^2$.
Averaging over $Z$ gives
\[
I(A;B| Z)\ge\frac12\E_Z\bigl[\operatorname{Cov}(A,B| Z)^2\bigr].
\]
By Jensen's inequality, the right-hand side is at least
$\tfrac12\bigl(\E_Z[\operatorname{Cov}(A,B| Z)]\bigr)^2$.
\end{proof}

\begin{proof}[Proof of \cref{prop:iso-cmi-positive}]
Recall the target correlations $C_d$ from \eqref{eq:cycle-correlation-derived}.
For this proof, let $c:=c_N(\kappa)=C_2=(\rho^2+\rho^{N-2})/(1+\rho^N)$.
Thus $0\le c<1$
for finite $\kappa\ge0$, with $c>0$ when $\kappa>0$.
The same correlation formula gives
\begin{equation}
C_1(C_1+C_3)=C_2(1+C_2)=c(1+c).
\label{eq:target-correlation-identity}
\end{equation}

Let $Y\sim\nu_\alpha$ be obtained by applying $\mathsf C_\alpha$ to
$X\sim P_{N,\kappa}$. Set $A:=Y_1$, $B:=Y_3$, and
$Z:=(Z_1,Z_2):=(Y_N,Y_2)$. Since coordinate $3$ lies
outside the two neighbors of coordinate $1$ for every $N\ge4$, the chain
rule for conditional mutual information gives $\cL_\alpha\ge I(A;B|Z)$. By \cref{lem:cmi-cond-cov},
it suffices to compute the mean conditional covariance of $A$ and $B$
given $Z$.

Let $\beta:=(1-\alpha)^2$. Independent flips multiply each two-coordinate
correlation by $\beta$, since $\E[Y_{i}|X]=(1-\alpha)X_i$.
Independent corruption preserves invariance under simultaneous negation;
thus $\E A=\E Z_1=\E Z_2=\E[AZ_1Z_2]=0$.
For $a,z_1,z_2\in\{-1,+1\}$, expanding the binary indicators gives
\[
\begin{aligned}
\Pp(A=a,Z_1=z_1,Z_2=z_2)
&=\tfrac18\E[(1+aA)(1+z_1Z_1)(1+z_2Z_2)]\\
&=\tfrac18\left[1+\beta c\,z_1z_2
+a\beta C_1(z_1+z_2)\right].
\end{aligned}
\]
Summing over $a$ gives the marginal probability of $Z$, and hence
\[
\E[A|Z_1=z_1,Z_2=z_2]
=\frac{\beta C_1(z_1+z_2)}{1+\beta c\,z_1z_2}.
\]
When the neighbors agree, $z_1z_2=1$; when they disagree, the numerator
is zero. Thus
\[
\E[A|Z]=\frac{\beta C_1}{1+\beta c}(Z_1+Z_2).
\]
Substituting the expression for $\E[A|Z]$ gives
\begin{align}
\E[\E[A|Z]\E[B|Z]]
&=\frac{\beta C_1}{1+\beta c}\E[(Z_1+Z_2)\E[B|Z]]
\notag\\
&=\frac{\beta C_1}{1+\beta c}\E[\E[(Z_1+Z_2)B|Z]]
\label{eq:conditional-means-measurability}\\
&=\frac{\beta C_1}{1+\beta c}\E[(Z_1+Z_2)B].
\label{eq:conditional-means-tower}
\end{align}
Equality \eqref{eq:conditional-means-measurability} uses the fact that
$Z_1+Z_2$ is determined by $Z$, and \eqref{eq:conditional-means-tower}
follows from the tower property of expectation.
Since $\E[(Z_1+Z_2)B]=\beta(C_1+C_3)$ and $\E[AB]=\beta c$,
\eqref{eq:target-correlation-identity} gives
\begin{align}
\E_Z[\operatorname{Cov}(A,B|Z)]
&=\E[AB]-\E[\E[A|Z]\E[B|Z]]
\label{eq:mean-conditional-covariance}\\
&=\beta c-\frac{\beta^2C_1(C_1+C_3)}{1+\beta c}\notag\\
&=\beta c-\frac{\beta^2c(1+c)}{1+\beta c}\notag\\
&=\frac{\beta c(1-\beta)}{1+\beta c}.\notag
\end{align}
Equality \eqref{eq:mean-conditional-covariance} follows from the definition
of conditional covariance and the tower property of expectation.
Applying \cref{lem:cmi-cond-cov} yields
\[
\begin{aligned}
\cL_\alpha
&\ge I(A;B|Z)\\
&\ge\tfrac12\bigl(\E_Z[\operatorname{Cov}(A,B|Z)]\bigr)^2\\
&=\frac{c^2}{2}\left(\frac{\beta(1-\beta)}{1+c\beta}\right)^2.
\end{aligned}
\]
Substituting $\beta=(1-\alpha)^2$ and $c=c_N(\kappa)$ proves
\eqref{eq:positive-radius-one-cmi}.
\end{proof}

\subsection{Nonvanishing KL Risk}
\label{sec:proof-diffusion-risk}

\begin{proof}[Proof of \cref{thm:Bpositive}]
Fix the original dataset $S_n$. Throughout the argument, probabilities and
expectations are conditioned on $S_n$.

We identify a specific configuration whose probability under the target
distribution tends to zero as $\kappa\to\infty$, while its expected
probability under the learned sampler remains bounded away from zero
uniformly over $n$. First, we bound its probability under the target distribution. Conditioned on starting there, the sampler makes no coordinate flips throughout generation with positive probability.
Finally, we bound its expected probability under the learned terminal distribution.
Pinsker's inequality (\cref{lem:pinsker}) converts this difference between
the probability of $x^\star$ under the target distribution and under the
learned sampler into a lower bound on KL risk.

Consider the configuration
\[
x^\star=(+1,+1,-1,-1,\ldots,+1,+1,-1,-1),
\]
formed by repeating $(+1,+1,-1,-1)$ around the cycle.
Exactly half of its neighboring pairs agree; thus
$\sum_i x_i^\star x_{i+1}^\star=0$. Since the two constant
configurations each contribute $e^{N\kappa}$ to the normalizing constant
$Z_N(\kappa)$, we have
\(
P_{N,\kappa}(x^\star)
=\frac1{Z_N(\kappa)}
\le\tfrac12e^{-N\kappa}.
\)

The special property of $x^\star$ is that the two neighbors of every coordinate have opposite
values. Substituting $x_{i-1}^\star+x_{i+1}^\star=0$ into
\eqref{eq:diffusion-reverse-rate} gives
\[
\widehat r_s(x^\star,(x^\star)^{(i)})
=\frac12\exp\!\left\{-2\widehat\theta_s x_i^\star
 (x_{i-1}^\star+x_{i+1}^\star)\right\}
=\frac12.
\]
Therefore, the total rate of leaving $x^\star$ throughout generation is $N/2$,
independently of the learned interactions $\widehat\theta_s$.
Conditioned on starting at $x^\star$ at time $T$, the probability of making
no coordinate flips before time zero is therefore $e^{-NT/2}$ and is independent of $\kappa$.
Thus, conditioned on the corruption trajectories,
\begin{equation}
\label{eq:diff-no-jump}
\widehat P_0^{\mathrm{diff}}(x^\star)
\ge e^{-NT/2}\widehat P_T(x^\star).
\end{equation}

We next bound from below the expected probability of $x^\star$ under
the learned terminal distribution $\widehat P_T=P_{N,\widehat\theta_T}$.
Since $|\sum_i x_ix_{i+1}|\le N$ for every configuration,
\[
Z_N(\theta)
=\sum_{x\in\{-1,+1\}^N}e^{\theta\sum_i x_ix_{i+1}}
\le\sum_{x\in\{-1,+1\}^N}e^{N|\theta|}
=2^Ne^{N|\theta|}.
\]
The interaction sum of $x^\star$ is zero; therefore
$\widehat P_T(x^\star)=1/Z_N(\widehat\theta_T)
\ge2^{-N}e^{-N|\widehat\theta_T|}$.
Let $\widehat p_T$ be the smoothed agreement frequency at time
$T$ in Algorithm~\ref{alg:locallearner}. Substituting
$4\widehat\theta_T=\log[\widehat p_T/(1-\widehat p_T)]$ gives
\begin{equation}
\widehat P_T(x^\star)
\ge 2^{-N}
\left(
\frac{\min\{\widehat p_T,1-\widehat p_T\}}
     {\max\{\widehat p_T,1-\widehat p_T\}}
\right)^{N/4}
\ge 2^{-N}\min\{\widehat p_T,1-\widehat p_T\}^{N/4}.
\label{eq:diff-terminal-agreement-bound}
\end{equation}
Thus, it suffices to bound
$\E\min\{\widehat p_T,1-\widehat p_T\}$ from below independently of $n$.

Let
\[
O_T:=\bigl(Y_i^{[j]}(T):1\le j\le n,\ i\in\{1,3,\ldots,N-1\}\bigr)
\]
denote the odd-coordinate values at time $T$ across the training
configurations. Once these values are fixed, we know which even-coordinate
responses have agreeing neighbors. Conditioned on $O_T$, those corrupted
response values remain random.
As in Algorithm~\ref{alg:locallearner}, let $M$ count the even-coordinate
responses whose neighbors agree, and let $Y$ count those that agree with
their neighbors.

Conditioned on $O_T$, let $m:=M$.
Algorithm~\ref{alg:locallearner} adds one to the agreement count $Y$
and one to the disagreement count $m-Y$, giving
\[
\min\{\widehat p_T,1-\widehat p_T\}
=\frac{1+\min\{Y,m-Y\}}{m+2}.
\]
We bound the conditional expectation of this minimum using the conditional
mean and variance of $Y$.

For $m\ge1$, let $B_1,\ldots,B_m$ denote the agreement indicators of the
informative responses, so that $Y=\sum_{j=1}^m B_j$. These indicators are
conditionally independent because the even coordinates are corrupted
independently. Each original response value either agrees with its fixed
terminal neighbors or does not; therefore, its conditional agreement probability
is $1-p_T$ or $p_T$, respectively. These probabilities may differ across
responses, but every indicator has conditional variance $p_T(1-p_T)$. Let
$\mu:=\E[Y\mid O_T]$. Since $p_T<1/2$, we have
\[
mp_T\le\mu\le m(1-p_T),
\]
and
\[
\operatorname{Var}(Y\mid O_T)=mp_T(1-p_T).
\]

For $a,b\in[0,1]$, we have $\min\{a,b\}\ge ab$. Applying this inequality
to $a=Y/m$ and $b=(m-Y)/m$, and multiplying by $m$, gives
\[
\min\{Y,m-Y\}\ge\frac{Y(m-Y)}{m}.
\]
Taking conditional expectations in the smoothing identity and using these
bounds gives
\begin{align}
\E[\min\{\widehat p_T,1-\widehat p_T\}\mid O_T]
&=\frac{1+\E[\min\{Y,m-Y\}\mid O_T]}{m+2}\notag\\
&\ge\frac{1+\E[Y(m-Y)\mid O_T]/m}{m+2}\notag\\
&=\frac{1+\mu(m-\mu)/m-p_T(1-p_T)}{m+2}
\label{eq:diff-count-variance}\\
&\ge\frac{1+(m-1)p_T(1-p_T)}{m+2}
\label{eq:diff-count-mean-bound}\\
&=p_T(1-p_T)+\frac{1-3p_T(1-p_T)}{m+2}\notag\\
&\ge p_T(1-p_T).
\label{eq:diff-smoothed-lower}
\end{align}
Equality \eqref{eq:diff-count-variance} uses
$\E[Y(m-Y)\mid O_T]=\mu(m-\mu)-\operatorname{Var}(Y\mid O_T)$.
Inequality \eqref{eq:diff-count-mean-bound} follows from
\[
\mu(m-\mu)-m^2p_T(1-p_T)
=(\mu-mp_T)\bigl(m(1-p_T)-\mu\bigr)\ge0,
\]
and \eqref{eq:diff-smoothed-lower} uses $p_T(1-p_T)\le1/4$.
The bound also holds when $m=0$, since then $\widehat p_T=1/2$.

Averaging over $O_T$ gives
$\E\min\{\widehat p_T,1-\widehat p_T\}\ge p_T(1-p_T)$.
Combining \eqref{eq:diff-terminal-agreement-bound} with Jensen's
inequality, which applies because $N/4\ge1$, gives
\[
\begin{aligned}
\E\widehat P_T(x^\star)
&\ge 2^{-N}\E\!\left[\min\{\widehat p_T,1-\widehat p_T\}^{N/4}\right]\\
&\ge 2^{-N}
\bigl(\E\min\{\widehat p_T,1-\widehat p_T\}\bigr)^{N/4}
\\
&\ge 2^{-N}[p_T(1-p_T)]^{N/4}.
\end{aligned}
\]
Taking expectations in \eqref{eq:diff-no-jump} therefore
gives $\E\widehat P_0^{\mathrm{diff}}(x^\star)\ge c_{N,T}$.

For each realization of the corruption trajectories, Pinsker's inequality
(\cref{lem:pinsker}) and the definition of total variation distance,
applied to the singleton event $\{x^\star\}$, give
\[
\KL(P_{N,\kappa}\,\|\,\widehat P_0^{\mathrm{diff}})
\ge 2\,\TV(P_{N,\kappa},\widehat P_0^{\mathrm{diff}})^2
\ge 2\bigl(\widehat P_0^{\mathrm{diff}}(x^\star)
-P_{N,\kappa}(x^\star)\bigr)^2.
\]
Taking expectations and applying Jensen's inequality
to the square yields
\begin{equation}
\E\!\left[\KL(P_{N,\kappa}\,\|\,\widehat P_0^{\mathrm{diff}})\right]\ge
2\bigl(\E\widehat P_0^{\mathrm{diff}}(x^\star)-P_{N,\kappa}(x^\star)\bigr)^2.
\label{eq:diff-expected-kl-probability-bound}
\end{equation}
Whenever $c_{N,T}>\tfrac12e^{-N\kappa}$, the difference between the
probability of $x^\star$ under the learned sampler and under the target
distribution is at least $c_{N,T}-\tfrac12e^{-N\kappa}>0$.
Otherwise the right side of \eqref{eq:Biso-lower} is zero.
The resulting bound holds for every fixed $S_n$. Averaging over the
original dataset therefore gives the stated bound on $R_{\mathrm{diff}}(n)$
for every $n$.
\end{proof}

\begin{proof}[Proof of \cref{cor:population-joint-diffusion}]
Let $r_N(u):=\E_{P_{N,u}}[X_iX_{i+1}]$. The population joint
log-likelihood under the corrupted distribution at time $s\in[0,T]$ is
\[
\ell_s(\theta)
:=\E_{Y\sim\nu_{\alpha(s)}}[\log P_{N,\theta}(Y)]
=N\theta e^{-2s}r_N(\kappa)-\log Z_N(\theta),
\]
because independent corruption multiplies each neighboring-coordinate
correlation by $e^{-2s}$. Differentiating the normalizing constant gives
$\frac{\mathrm{d}}{\mathrm{d}\theta}\log Z_N(\theta)=Nr_N(\theta)$;
therefore,
\[
\ell_s'(\theta)
=N\bigl(e^{-2s}r_N(\kappa)-r_N(\theta)\bigr).
\]
The derivative vanishes at the maximizing parameter
$\theta_s^{\mathrm{ML}}$, giving
$
r_N(\theta_s^{\mathrm{ML}})=e^{-2s}r_N(\kappa).
$
Taking $d=1$ in the correlation formula
\eqref{eq:cycle-correlation-derived}, with $\rho:=\tanh u$, gives
\[
r_N(u)-\tanh u
=\frac{\rho^{N-1}(1-\rho^2)}{1+\rho^N}\ge0,
\qquad u\ge0.
\]
At $s=T$, this implies
$0\le\theta_T^{\mathrm{ML}}\le\operatorname{arctanh}(e^{-2T})$,
where $\operatorname{arctanh}$ is the inverse of $\tanh$.
The terminal-probability estimate in Appendix~\ref{sec:proof-diffusion-risk} yields
\[
P_{N,\theta_T^{\mathrm{ML}}}(x^\star)
\ge 2^{-N}e^{-N\theta_T^{\mathrm{ML}}}
\ge 2^{-N}(\tanh T)^{N/2}.
\]
At $x^\star$, every reverse coordinate-flip rate remains $1/2$,
independently of $\theta_s^{\mathrm{ML}}$. Hence the probability of making
no flips throughout generation is still $e^{-NT/2}$, and
\eqref{eq:diff-no-jump} applies to this population sampler.
Combining this inequality with the terminal-probability bound above and
applying \eqref{eq:diff-expected-kl-probability-bound} from the final
Pinsker argument in the proof of \cref{thm:Bpositive}
gives \eqref{eq:Biso-lower} for the population sampler, with $c_{N,T}$
replaced by $2^{-N}e^{-NT/2}(\tanh T)^{N/2}$.
\end{proof}

\section{Conditional Generation from Noisy Observations}
\label{sec:conditional-generation}

This appendix illustrates the role of the learner's model class in
conditional generation, as discussed in \cref{sec:discussion}. For an
Ising cycle observed through independent coordinate flips, the posterior
retains its nearest-neighbor structure under decimation. The observations
can, however, make its conditional probabilities vary across coordinates.
Hence, representing them generally requires a more flexible local model than
the shared-parameter learner used in the main text.

Let $X\sim P_{N,\kappa}$ and suppose $Y_i=X_iB_i$, where
$B_i\in\{-1,+1\}$ with $\Pp(B_i=-1)=\eta\in(0,1/2)$.
The $B_i$ are mutually independent and independent of $X$.
With $h:=\tfrac12\log((1-\eta)/\eta)$, Bayes' rule gives
\begin{equation}
\label{eq:conditional-noisy-posterior}
P_{X|Y=y}(x)
=\frac{1}{Z_{N,\kappa,h}(y)}
\exp\!\left\{
\kappa\sum_{i=1}^N x_ix_{i+1}
+h\sum_{i=1}^N y_ix_i
\right\},\qquad x_{N+1}=x_1.
\end{equation}
The posterior in \eqref{eq:conditional-noisy-posterior} is an
\emph{inhomogeneous Ising model}: its interactions or bias terms may depend
on the coordinate. Here, conditioning introduces bias terms $hy_i$, while
the nearest-neighbor interaction remains $\kappa$. The following proposition
shows that decimation preserves this broader Ising family.

\begin{proposition}
\label[proposition]{prop:conditional-ising-closure}
For fixed $y$, successive decimation of the posterior in
\eqref{eq:conditional-noisy-posterior} preserves the inhomogeneous Ising family.
At each step, the deleted coordinates are independent conditional on the
retained coordinates and $y$.
\end{proposition}

\begin{proof}
Although the posterior in \eqref{eq:conditional-noisy-posterior} has a constant
interaction $\kappa$, successive decimation steps can produce interactions
that vary across coordinates. To prove closure at every level, we therefore
consider an inhomogeneous nearest-neighbor Ising distribution on a cycle of
even length $M$:
\begin{equation}
\label{eq:inhomogeneous-ising-model}
P(x)\propto\exp\Biggl\{\sum_{i=1}^M \theta_i x_ix_{i+1}
+\sum_{i=1}^M h_i x_i\Biggr\}.
\end{equation}
The posterior in \eqref{eq:conditional-noisy-posterior} is the special case
$M=N$, $\theta_i=\kappa$, and $h_i=hy_i$.
The retained values are $u_j:=x_{2j-1}$ and the deleted values are
$v_j:=x_{2j}$, with cyclic indices.
Conditioned on $u$, the exponent in \eqref{eq:inhomogeneous-ising-model}
separates over the $v_j$, proving their conditional independence.
Summing them out gives
\begin{equation}
\label{eq:conditional-coarse-weight}
P_U(u)\propto
\exp\!\left\{\sum_{j=1}^{M/2}h_{2j-1}u_j\right\}
\prod_{j=1}^{M/2}F_j(u_j,u_{j+1}),
\end{equation}
where $F_j(a,b):=2\cosh(h_{2j}+\theta_{2j-1}a+\theta_{2j}b)$.
Let $f_j(a,b):=\log F_j(a,b)$ for $a,b\in\{-1,+1\}$.
Expanding $f_j$ in the basis $1,a,b,ab$ gives
\[
f_j(a,b)=c_j+A_j a+B_j b+D_j ab,
\]
where
\begin{align*}
D_j&=\tfrac14\bigl(f_j(1,1)+f_j(-1,-1)-f_j(1,-1)-f_j(-1,1)\bigr),\\
A_j&=\tfrac14\bigl(f_j(1,1)+f_j(1,-1)-f_j(-1,1)-f_j(-1,-1)\bigr),\\
B_j&=\tfrac14\bigl(f_j(1,1)+f_j(-1,1)-f_j(1,-1)-f_j(-1,-1)\bigr).
\end{align*}
We absorb the constant
$c_j=\tfrac14\bigl(f_j(1,1)+f_j(1,-1)+f_j(-1,1)+f_j(-1,-1)\bigr)$
into the normalizing constant. Thus, \eqref{eq:conditional-coarse-weight}
becomes
\[
P_U(u)\propto
\exp\!\left\{
\sum_{j=1}^{M/2}D_j u_ju_{j+1}
+\sum_{j=1}^{M/2}(h_{2j-1}+A_j+B_{j-1})u_j
\right\},
\]
where $B_0=B_{M/2}$. This has the same pairwise nearest-neighbor
form on the retained cycle, establishing closure at successive
levels.
\end{proof}

The proposition allows exact sampling from $P_{X|Y=y}$ by reversing
decimation when the posterior parameters are known. Generation starts
from the joint posterior distribution of the two retained coordinates
at the coarsest scale. Each subsequent step samples the
deleted random variables from their local conditional distributions.
These conditionals generally vary across locations because their
interactions and bias terms depend on the observations. By contrast,
$\LocalLearner$ from \cref{sec:threeway} estimates a single interaction shared
across all coordinates and has no bias parameter. Therefore, $\LocalLearner$ cannot
generally represent these posterior conditionals. Extending the
learning results to conditional generation would require a richer
conditional model and a separate risk analysis.


\begin{thebibliography}{99}

\bibitem[Abbe et~al.(2021)]{abbe2021staircase}
E.~Abbe, E.~Boix-Adsera, M.~S. Brennan, G.~Bresler, and D.~Nagaraj.
\newblock \href{https://proceedings.neurips.cc/paper/2021/hash/e2db7186375992e729165726762cb4c1-Abstract.html}{The staircase property: How hierarchical structure can guide deep learning}.
\newblock In \emph{Advances in Neural Information Processing Systems (NeurIPS)}, volume~34, pages 26989--27002, 2021.

\bibitem[Antal et~al.(2004)]{antal2004}
T.~Antal, M.~Droz, and Z.~R\'acz.
\newblock \href{https://doi.org/10.1088/0305-4470/37/5/001}{Probability distribution of magnetization in the one-dimensional Ising model: effects of boundary conditions}.
\newblock \emph{Journal of Physics A: Mathematical and General}, 37(5):1465--1478, 2004.

\bibitem[Asadi(2024)]{asadi2024hierarchical}
A.~R. Asadi.
\newblock An entropy-based model for hierarchical learning.
\newblock \emph{Journal of Machine Learning Research}, 25(187):1--45, 2024.
\newblock \url{https://jmlr.org/papers/v25/23-0096.html}.

\bibitem[Asadi(2025)]{asadi2025hierarchical}
A.~R. Asadi.
\newblock Hierarchical maximum entropy via the renormalization group.
\newblock \href{https://arxiv.org/abs/2509.01424}{arXiv:2509.01424}, 2025.

\bibitem[Asadi and Abbe(2020)]{asadiabbe2020chaining}
A.~R. Asadi and E.~Abbe.
\newblock Chaining meets chain rule: multilevel entropic regularization and training of neural networks.
\newblock \emph{Journal of Machine Learning Research}, 21(139):1--32, 2020.
\newblock \url{https://jmlr.org/papers/v21/19-794.html}.

\bibitem[Austin et~al.(2021)]{austin2021}
J.~Austin, D.~D. Johnson, J.~Ho, D.~Tarlow, and R.~van~den~Berg.
\newblock \href{https://proceedings.neurips.cc/paper_files/paper/2021/hash/958c530554f78bcd8e97125b70e6973d-Abstract.html}{Structured denoising diffusion models in discrete state-spaces}.
\newblock In \emph{Advances in Neural Information Processing Systems (NeurIPS)}, volume~34, pages 17981--17993, 2021.

\bibitem[Bauerschmidt et~al.(2024)]{bauerschmidt2023}
R.~Bauerschmidt, T.~Bodineau, and B.~Dagallier.
\newblock Stochastic dynamics and the Polchinski equation: an introduction.
\newblock \emph{Probability Surveys}, 21:200--290, 2024.
\newblock \href{https://doi.org/10.1214/24-PS27}{doi:10.1214/24-PS27}.

\bibitem[Benton et~al.(2024)]{benton2024}
J.~Benton, V.~De~Bortoli, A.~Doucet, and G.~Deligiannidis.
\newblock \href{https://proceedings.iclr.cc/paper_files/paper/2024/hash/9edce07129d2ec4c511a8783eb3d81b5-Abstract-Conference.html}{Nearly $d$-linear convergence bounds for diffusion models via stochastic localization}.
\newblock In \emph{International Conference on Learning Representations (ICLR)}, 2024.

\bibitem[Besag(1974)]{besag1974}
J.~Besag.
\newblock Spatial interaction and the statistical analysis of lattice systems.
\newblock \emph{Journal of the Royal Statistical Society. Series B (Methodological)}, 36(2):192--236, 1974.

\bibitem[Cagnetta et~al.(2024)]{cagnetta2024hierarchy}
F.~Cagnetta, L.~Petrini, U.~M. Tomasini, A.~Favero, and M.~Wyart.
\newblock \href{https://doi.org/10.1103/PhysRevX.14.031001}{How deep neural networks learn compositional data: The random hierarchy model}.
\newblock \emph{Physical Review X}, 14(3):031001, 2024.

\bibitem[Campbell et~al.(2022)]{campbell2022}
A.~Campbell, J.~Benton, V.~De~Bortoli, T.~Rainforth,
G.~Deligiannidis, and A.~Doucet.
\newblock \href{https://proceedings.neurips.cc/paper_files/paper/2022/hash/b5b528767aa35f5b1a60fe0aaeca0563-Abstract-Conference.html}{A continuous time framework for discrete denoising models}.
\newblock In \emph{Advances in Neural Information Processing Systems (NeurIPS)}, volume~35, pages 28266--28279, 2022.

\bibitem[Cornacchia and Mossel(2023)]{cornacchia2023curriculum}
E.~Cornacchia and E.~Mossel.
\newblock \href{https://proceedings.mlr.press/v202/cornacchia23a.html}{A mathematical model for curriculum learning for parities}.
\newblock In \emph{International Conference on Machine Learning (ICML)}, PMLR 202:6402--6423, 2023.

\bibitem[Ding et~al.(2024)]{ding2024patch}
Z.~Ding, M.~Zhang, J.~Wu, and Z.~Tu.
\newblock \href{https://openreview.net/forum?id=TgSRPRz8cI}{Patched denoising diffusion models for high-resolution image synthesis}.
\newblock In \emph{International Conference on Learning Representations (ICLR)}, 2024.

\bibitem[Gao et~al.(2021)]{gao2021recovery}
R.~Gao, Y.~Song, B.~Poole, Y.~N. Wu, and D.~P. Kingma.
\newblock \href{https://openreview.net/forum?id=v_1Soh8QUNc}{Learning energy-based models by diffusion recovery likelihood}.
\newblock In \emph{International Conference on Learning Representations (ICLR)}, 2021.

\bibitem[Geman and Geman(1984)]{geman1984}
S.~Geman and D.~Geman.
\newblock \href{https://doi.org/10.1109/TPAMI.1984.4767596}{Stochastic relaxation, Gibbs distributions, and the Bayesian restoration of images}.
\newblock \emph{IEEE Transactions on Pattern Analysis and Machine Intelligence}, PAMI-6(6):721--741, 1984.

\bibitem[Gillespie(1977)]{gillespie1977}
D.~T. Gillespie.
\newblock Exact stochastic simulation of coupled chemical reactions.
\newblock \emph{The Journal of Physical Chemistry}, 81(25):2340--2361, 1977.
\newblock \href{https://doi.org/10.1021/j100540a008}{doi:10.1021/j100540a008}.

\bibitem[Guth et~al.(2022)]{guth2022wavelet}
F.~Guth, S.~Coste, V.~De Bortoli, and S.~Mallat.
\newblock \href{https://proceedings.neurips.cc/paper_files/paper/2022/hash/03474669b759f6d38cdca6fb4eb905f4-Abstract-Conference.html}{Wavelet score-based generative modeling}.
\newblock In \emph{Advances in Neural Information Processing Systems (NeurIPS)}, volume~35, pages 478--491, 2022.

\bibitem[Guth et~al.(2023)]{guth2023cslc}
F.~Guth, E.~Lempereur, J.~Bruna, and S.~Mallat.
\newblock \href{https://proceedings.mlr.press/v202/guth23a.html}{Conditionally strongly log-concave generative models}.
\newblock In \emph{International Conference on Machine Learning (ICML)}, PMLR 202:12224--12251, 2023.

\bibitem[Hammersley and Clifford(1971)]{hammersleyclifford1971}
J.~M. Hammersley and P.~Clifford.
\newblock Markov fields on finite graphs and lattices.
\newblock Unpublished manuscript, 1971.
\newblock \href{https://www.statslab.cam.ac.uk/~grg/books/hammfest/hamm-cliff.pdf}{Manuscript}.

\bibitem[Ho et~al.(2020)]{ho2020}
J.~Ho, A.~Jain, and P.~Abbeel.
\newblock \href{https://proceedings.neurips.cc/paper/2020/hash/4c5bcfec8584af0d967f1ab10179ca4b-Abstract.html}{Denoising diffusion probabilistic models}.
\newblock In \emph{Advances in Neural Information Processing Systems (NeurIPS)}, volume~33, pages 6840--6851, 2020.

\bibitem[Hoogeboom and Salimans(2023)]{hoogeboom2023blurring}
E.~Hoogeboom and T.~Salimans.
\newblock \href{https://openreview.net/forum?id=OjDkC57x5sz}{Blurring diffusion models}.
\newblock In \emph{International Conference on Learning Representations (ICLR)}, 2023.

\bibitem[Hu et~al.(2025)]{hu2025local}
F.~Hu, G.~Liu, Y.~F.~Zhang, and X.~Gao.
\newblock Local diffusion models and phases of data distributions.
\newblock \href{https://arxiv.org/abs/2508.06614}{arXiv:2508.06614}, 2025.


\bibitem[Kadkhodaie et~al.(2023)]{kadkhodaie2023}
Z.~Kadkhodaie, F.~Guth, S.~Mallat, and E.~P. Simoncelli.
\newblock \href{https://openreview.net/forum?id=VZX2I_VVJKH}{Learning multi-scale local conditional probability models of images}.
\newblock In \emph{International Conference on Learning Representations (ICLR)}, 2023.

\bibitem[Kamb and Ganguli(2025)]{kamb2025}
M.~Kamb and S.~Ganguli.
\newblock \href{https://proceedings.mlr.press/v267/kamb25a.html}{An analytic theory of creativity in convolutional diffusion models}.
\newblock In \emph{International Conference on Machine Learning (ICML)}, PMLR 267:28795--28831, 2025.

\bibitem[Kullback(1959)]{kullback1959}
S.~Kullback.
\newblock \emph{Information Theory and Statistics}.
\newblock Wiley, New York, 1959.

\bibitem[LeCun et~al.(2007)]{lecun2006energy}
Y.~LeCun, S.~Chopra, R.~Hadsell, M.~Ranzato, and F.~J. Huang.
\newblock \href{https://doi.org/10.7551/mitpress/7443.003.0014}{Energy-based models}.
\newblock In G.~Bak\i r, T.~Hofmann, B.~Sch\"olkopf, A.~J. Smola,
B.~Taskar, and S.~V.~N. Vishwanathan, editors,
\emph{Predicting Structured Data}, chapter~10, pages 191--246.
MIT Press, 2007.
\newblock \url{https://yann.lecun.org/exdb/publis/pdf/lecun-06.pdf}.

\bibitem[Lempereur and Mallat(2026)]{lempereur2024}
E.~Lempereur and S.~Mallat.
\newblock Hierarchic flows to estimate and sample high-dimensional probabilities.
\newblock \emph{Applied and Computational Harmonic Analysis}, 83:101854, 2026.
\newblock \href{https://doi.org/10.1016/j.acha.2026.101854}{doi:10.1016/j.acha.2026.101854}.

\bibitem[Lipman et~al.(2023)]{lipman2022}
Y.~Lipman, R.~T.~Q. Chen, H.~Ben-Hamu, M.~Nickel, and M.~Le.
\newblock \href{https://openreview.net/forum?id=PqvMRDCJT9t}{Flow matching for generative modeling}.
\newblock In \emph{International Conference on Learning Representations (ICLR)}, 2023.

\bibitem[Lou et~al.(2024)]{lou2024}
A.~Lou, C.~Meng, and S.~Ermon.
\newblock \href{https://proceedings.mlr.press/v235/lou24a.html}{Discrete diffusion modeling by estimating the ratios of the data distribution}.
\newblock In \emph{International Conference on Machine Learning (ICML)}, PMLR 235:32819--32848, 2024.

\bibitem[Lukoianov et~al.(2025)]{lukoianov2025}
A.~Lukoianov, C.~Yuan, J.~M.~Solomon, and V.~Sitzmann.
\newblock \href{https://proceedings.nips.cc/paper_files/paper/2025/hash/88ad9774ffcb7a272457e9396f793a07-Abstract-Conference.html}{Locality in image diffusion models emerges from data statistics}.
\newblock In \emph{Advances in Neural Information Processing Systems (NeurIPS)}, volume~38, pages 95121--95157, 2025.

\bibitem[Maris and Kadanoff(1978)]{maris1978}
H.~J. Maris and L.~P. Kadanoff.
\newblock Teaching the renormalization group.
\newblock \emph{American Journal of Physics}, 46(6):652--657, 1978.

\bibitem[Masuki and Ashida(2025)]{masuki2025}
K.~Masuki and Y.~Ashida.
\newblock Generative diffusion model with inverse renormalization group flows.
\newblock \href{https://arxiv.org/abs/2501.09064}{arXiv:2501.09064}, 2025.

\bibitem[Masuki and Ashida(2026)]{masuki2026}
K.~Masuki and Y.~Ashida.
\newblock Renormalization group flow matching for scalable local generative modeling.
\newblock \href{https://arxiv.org/abs/2608.23696}{arXiv:2608.23696}, 2026.

\bibitem[Murphy(2022)]{murphy2022}
K.~P. Murphy.
\newblock \emph{\href{https://probml.github.io/pml-book/book1.html}{Probabilistic Machine Learning: An Introduction}}.
\newblock MIT Press, 2022.

\bibitem[Niedoba et~al.(2025)]{niedoba2025}
M.~Niedoba, B.~Zwartsenberg, K.~P.~Murphy, and F.~Wood.
\newblock \href{https://proceedings.mlr.press/v267/niedoba25a.html}{Towards a mechanistic explanation of diffusion model generalization}.
\newblock In \emph{International Conference on Machine Learning (ICML)}, PMLR 267:46389--46411, 2025.

\bibitem[Norris(1997)]{norris1997}
J.~R. Norris.
\newblock \emph{Markov Chains}.
\newblock Cambridge University Press, 1997.
\newblock \href{https://doi.org/10.1017/CBO9780511810633}{doi:10.1017/CBO9780511810633}.

\bibitem[Polyanskiy and Wu(2025)]{polyanskiywu2025}
Y.~Polyanskiy and Y.~Wu.
\newblock \emph{\href{https://www.cambridge.org/highereducation/books/information-theory/CFF2F02ED54398148B7D8AA26E55B2BC}{Information Theory: From Coding to Learning}}.
\newblock Cambridge University Press, 2025.

\bibitem[Rissanen et~al.(2023)]{rissanen2023}
S.~Rissanen, M.~Heinonen, and A.~Solin.
\newblock \href{https://openreview.net/forum?id=4PJUBT9f2Ol}{Generative modelling with inverse heat dissipation}.
\newblock In \emph{International Conference on Learning Representations (ICLR)}, 2023.

\bibitem[Ronneberger et~al.(2015)]{ronneberger2015}
O.~Ronneberger, P.~Fischer, and T.~Brox.
\newblock U-Net: convolutional networks for biomedical image segmentation.
\newblock In \emph{Medical Image Computing and Computer-Assisted Intervention (MICCAI)},
volume~9351 of \emph{Lecture Notes in Computer Science}, pages 234--241.
Springer, 2015.
\newblock \href{https://doi.org/10.1007/978-3-319-24574-4_28}{doi:10.1007/978-3-319-24574-4\_28}.

\bibitem[Sohl-Dickstein et~al.(2015)]{sohldickstein2015}
J.~Sohl-Dickstein, E.~Weiss, N.~Maheswaranathan, and S.~Ganguli.
\newblock \href{https://proceedings.mlr.press/v37/sohl-dickstein15.html}{Deep unsupervised learning using nonequilibrium thermodynamics}.
\newblock In \emph{International Conference on Machine Learning (ICML)}, PMLR 37:2256--2265, 2015.

\bibitem[Song and Ermon(2019)]{songermon2019}
Y.~Song and S.~Ermon.
\newblock \href{https://proceedings.neurips.cc/paper/2019/hash/3001ef257407d5a371a96dcd947c7d93-Abstract.html}{Generative modeling by estimating gradients of the data distribution}.
\newblock In \emph{Advances in Neural Information Processing Systems (NeurIPS)}, volume~32, 2019.

\bibitem[Song et~al.(2021)]{song2021}
Y.~Song, J.~Sohl-Dickstein, D.~P. Kingma, A.~Kumar, S.~Ermon, and B.~Poole.
\newblock \href{https://openreview.net/forum?id=PxTIG12RRHS}{Score-based generative modeling through stochastic differential equations}.
\newblock In \emph{International Conference on Learning Representations (ICLR)}, 2021.

\bibitem[van der Vaart(1998)]{vandervaart1998}
A.~W. van der Vaart.
\newblock \emph{Asymptotic Statistics}.
\newblock Cambridge University Press, 1998.

\bibitem[Varin et~al.(2011)]{varin2011}
C.~Varin, N.~Reid, and D.~Firth.
\newblock \href{https://www3.stat.sinica.edu.tw/sstest/j21n1/J21N11/J21N11.html}{An overview of composite likelihood methods}.
\newblock \emph{Statistica Sinica}, 21(1):5--42, 2011.

\bibitem[Wang et~al.(2023)]{wang2023patch}
Z.~Wang, Y.~Jiang, H.~Zheng, P.~Wang, P.~He, Z.~Wang, W.~Chen, and M.~Zhou.
\newblock \href{https://proceedings.neurips.cc/paper_files/paper/2023/hash/e4667dd0a5a54b74019b72b677ed8ec1-Abstract-Conference.html}{Patch diffusion: faster and more data-efficient training of diffusion models}.
\newblock In \emph{Advances in Neural Information Processing Systems (NeurIPS)}, volume~36, pages 72137--72154, 2023.

\bibitem[Wilson(1983)]{wilson1983}
K.~G. Wilson.
\newblock The renormalization group and critical phenomena.
\newblock \emph{Reviews of Modern Physics}, 55:583--600, 1983.
\newblock \href{https://doi.org/10.1103/RevModPhys.55.583}{doi:10.1103/RevModPhys.55.583}.


\bibitem[Wooldridge(2002)]{wooldridge2002}
J.~M. Wooldridge.
\newblock \emph{Econometric Analysis of Cross Section and Panel Data}.
\newblock MIT Press, 2002.

\bibitem[Zamir(1998)]{zamir1998}
R.~Zamir.
\newblock \href{https://doi.org/10.1109/18.669301}{A proof of the Fisher information inequality via a data processing argument}.
\newblock \emph{IEEE Transactions on Information Theory}, 44(3):1246--1250, 1998.

\end{thebibliography}
\end{document}